\documentclass[10pt,twocolumn,letterpaper]{article}
\ifdefined\pdfinfoomitdate \pdfinfoomitdate=1 \pdfsuppressptexinfo=-1 \pdftrailerid{} \fi

\usepackage[pagenumbers]{cvpr}

\usepackage{cuted}
\usepackage{currfile}
\usepackage{caption}
\usepackage{tikz}
\usetikzlibrary{arrows.meta}

\usepackage{multirow}
\usepackage{colortbl}
\usepackage{pifont}
\newcommand{\cmark}{\ding{51}}
\newcommand{\xmark}{\ding{55}}
\definecolor{groupgray}{gray}{0.93}
\definecolor{oursrow}{RGB}{232,241,250}
\newcommand{\groupheader}[2]{\rowcolor{groupgray}\multicolumn{#1}{l}{\textit{#2}}\\}
\newcommand{\best}[1]{\textbf{#1}}
\newcommand{\second}[1]{\underline{#1}}
\newcommand{\NA}{--}
\newcommand{\gaincell}[1]{{\scriptsize\color{ForestGreen}(+#1)}}

\newcommand{\method}{ChipSeer\xspace}

\newcommand{\qfam}[1]{\textsf{#1}}
\newcommand{\fdense}{\qfam{dense}\xspace}
\newcommand{\fwire}{\qfam{wire}\xspace}
\newcommand{\fslack}{\qfam{slack}\xspace}
\newcommand{\fpath}{\qfam{path}\xspace}
\newcommand{\fpairwl}{\qfam{pair-wl}\xspace}
\newcommand{\fpairwns}{\qfam{pair-wns}\xspace}

\usepackage[most]{tcolorbox}
\definecolor{promptframe}{RGB}{54,125,189}
\definecolor{promptback}{RGB}{245,248,252}
\newtcolorbox{promptboxenv}[1]{enhanced, breakable, colback=promptback, colframe=promptframe,
  colbacktitle=promptframe, coltitle=white, fonttitle=\bfseries\small, title={#1},
  boxrule=0.5pt, arc=1.5pt, left=5pt, right=5pt, top=4pt, bottom=4pt, toptitle=2pt, bottomtitle=2pt,
  before skip=8pt, after skip=10pt}
\newcommand{\fittable}[1]{\resizebox{\ifdim\width>\linewidth\linewidth\else\width\fi}{!}{#1}}

\definecolor{cvprblue}{rgb}{0.21,0.49,0.74}
\usepackage[pagebackref,breaklinks,colorlinks,allcolors=cvprblue]{hyperref}

\title{ChipSeer: Bringing Visual Intelligence to Chip Physical Design}

\author{Shuo Ren$^{1}$ \quad Zhiyuan He$^{1}$ \quad Libo Shen$^{1}$ \quad Yaohui Han$^{2}$ \quad Rongliang Fu$^{1}$ \quad Tsung-Yi Ho$^{1}$\\
{\small $^{1}$Department of Computer Science and Engineering, The Chinese University of Hong Kong}\\
{\small $^{2}$The Chinese University of Hong Kong}}

\newcommand{\decRunsOk}{1\,122}
\newcommand{\decTrainQ}{5\,859}
\newcommand{\decNoiseRelLo}{2}
\newcommand{\decNoiseRelHi}{4}
\newcommand{\decTestQ}{1\,903}
\newcommand{\decTestDesigns}{13}
\newcommand{\decTestA}{0.784}
\newcommand{\decTestB}{0.710}
\newcommand{\decTestC}{0.720}
\newcommand{\decTestWNS}{0.786}
\newcommand{\decTestGainCB}{$+$0.010 [$-$0.059, $+$0.097]}
\newcommand{\decTestGainBA}{$-$0.074}
\newcommand{\decTestGainBALo}{$-$0.172}
\newcommand{\decTestGainBAHi}{$-$0.004}
\newcommand{\decTestAMis}{0.588}
\newcommand{\decTestBMis}{0.309}
\newcommand{\decTestCMis}{0.347}
\newcommand{\decTestARight}{0.843}
\newcommand{\decTestBRight}{0.820}
\newcommand{\decTestCRight}{0.824}
\newcommand{\decTestMisleadPct}{20}
\newcommand{\decTestLogregOpt}{0.724}
\newcommand{\decTestGBMRep}{0.684}
\newcommand{\decReplayKeepPct}{25}
\newcommand{\decReplayRegretA}{0.10}
\newcommand{\decReplayRegretRule}{0.27}
\newcommand{\decReplayRegretRandom}{0.70}
\newcommand{\decTestD}{0.678}
\newcommand{\decTestDP}{0.693}
\newcommand{\decTestGainDA}{$-$0.109}
\newcommand{\decTestGainDALo}{$-$0.168}
\newcommand{\decTestGainDAHi}{$-$0.063}
\newcommand{\decTestGainDPD}{$+$0.014}
\newcommand{\decTestGainDPDLo}{$-$0.045}
\newcommand{\decTestGainDPDHi}{$+$0.074}
\newcommand{\decTestDRight}{0.725}
\newcommand{\decTestDMis}{0.506}
\newcommand{\decReplayBestKept}{9--10 of 12}
\newcommand{\decTestPlacements}{195}
\newcommand{\decSwapRepQwenC}{46}
\newcommand{\decSwapImgQwenC}{31}
\newcommand{\extNQ}{626}
\newcommand{\extNQNew}{358}
\newcommand{\extNQOld}{268}
\newcommand{\extNDesigns}{13}
\newcommand{\extNDesignsNew}{7}
\newcommand{\extOursAll}{0.394}
\newcommand{\extOursNew}{0.408}
\newcommand{\extOursSlack}{0.162}
\newcommand{\extOursPath}{0.119}
\newcommand{\extOursPairWl}{0.810}
\newcommand{\extZsAll}{0.275}
\newcommand{\extZsNew}{0.293}
\newcommand{\extZsGemmaAll}{0.207}
\newcommand{\extGemmaAll}{0.312}
\newcommand{\extBlankAll}{0.238}
\newcommand{\extGemmaBlankAll}{0.219}
\newcommand{\extBasePairWl}{0.552}
\newcommand{\extConstAll}{0.279}
\newcommand{\extPixelAll}{0.401}
\newcommand{\extOursMinusZsAll}{$+$0.119}
\newcommand{\extOursMinusZsAllLo}{$+$0.087}
\newcommand{\extOursMinusZsAllHi}{$+$0.152}
\newcommand{\extOursMinusZsNew}{$+$0.115}
\newcommand{\extOursMinusZsNewLo}{$+$0.072}
\newcommand{\extOursMinusZsNewHi}{$+$0.157}
\newcommand{\extOursMinusBlankAll}{$+$0.156}
\newcommand{\extOursMinusBlankAllLo}{$+$0.121}
\newcommand{\extOursMinusBlankAllHi}{$+$0.190}
\newcommand{\extGemmaMinusZsAll}{$+$0.106}
\newcommand{\extGemmaMinusZsAllLo}{$+$0.068}
\newcommand{\extGemmaMinusZsAllHi}{$+$0.143}
\newcommand{\extOursMinusBaseAll}{$+$0.038}
\newcommand{\extOursMinusBaseAllLo}{$+$0.004}
\newcommand{\extOursMinusBaseAllHi}{$+$0.073}
\newcommand{\extGainDense}{$+$0.162}
\newcommand{\extGainDenseLo}{$+$0.114}
\newcommand{\extGainDenseHi}{$+$0.210}
\newcommand{\extGainWire}{$+$0.308}
\newcommand{\extGainWireLo}{$+$0.244}
\newcommand{\extGainWireHi}{$+$0.371}
\newcommand{\extGainSlack}{$+$0.006}
\newcommand{\extGainSlackLo}{$-$0.048}
\newcommand{\extGainSlackHi}{$+$0.060}
\newcommand{\extGainPath}{$+$0.036}
\newcommand{\extGainPathLo}{$+$0.019}
\newcommand{\extGainPathHi}{$+$0.053}
\newcommand{\extGainPairWl}{$+$0.238}
\newcommand{\extGainPairWlLo}{$+$0.114}
\newcommand{\extGainPairWlHi}{$+$0.362}
\newcommand{\extGainPairWns}{$-$0.040}
\newcommand{\extGainPairWnsLo}{$-$0.139}
\newcommand{\extGainPairWnsHi}{$+$0.059}
\newcommand{\extDesignsWon}{12}
\newcommand{\extFracQuarterAll}{0.322}
\newcommand{\extFracHalfAll}{0.372}
\newcommand{\extBigAll}{0.437}
\newcommand{\extBigNew}{0.458}
\newcommand{\extBigDense}{0.400}
\newcommand{\extBigWire}{0.632}
\newcommand{\extBigDesignsWon}{13}
\newcommand{\extBigMinusOurs}{$+$0.043}
\newcommand{\extBigMinusOursLo}{$+$0.014}
\newcommand{\extBigMinusOursHi}{$+$0.071}
\newcommand{\extGemmaBigAll}{0.340}
\newcommand{\extTerraAll}{0.437}
\newcommand{\extTerraStrictAll}{0.437}
\newcommand{\extBigMinusTerra}{$+$0.000}
\newcommand{\extBigMinusTerraLo}{$-$0.029}
\newcommand{\extBigMinusTerraHi}{$+$0.029}
\newcommand{\extSolAll}{0.453}
\newcommand{\extSolStrictAll}{0.453}
\newcommand{\extSolDense}{0.425}
\newcommand{\extOursMinusSol}{$-$0.059}
\newcommand{\extOursMinusSolLo}{$-$0.090}
\newcommand{\extOursMinusSolHi}{$-$0.027}
\newcommand{\extBigMinusSol}{$-$0.016}
\newcommand{\extBigMinusSolLo}{$-$0.045}
\newcommand{\extBigMinusSolHi}{$+$0.014}
\newcommand{\extSixSolAll}{0.413}
\newcommand{\extSixSolStrictAll}{0.413}
\newcommand{\extLunaAll}{0.322}
\newcommand{\extLunaStrictAll}{0.287}
\newcommand{\extBigMinusLuna}{$+$0.115}
\newcommand{\extBigMinusLunaLo}{$+$0.082}
\newcommand{\extBigMinusLunaHi}{$+$0.149}
\newcommand{\extEightAll}{0.363}
\newcommand{\extEightBigAll}{0.415}
\newcommand{\extArgonAll}{0.382}
\newcommand{\extArgonNew}{0.368}
\newcommand{\extOursMinusArgon}{$+$0.012}
\newcommand{\extOursMinusArgonLo}{$-$0.019}
\newcommand{\extOursMinusArgonHi}{$+$0.043}
\newcommand{\extBigMinusArgon}{$+$0.055}
\newcommand{\extBigMinusArgonLo}{$+$0.024}
\newcommand{\extBigMinusArgonHi}{$+$0.087}
\newcommand{\extGlmFlashAll}{0.322}
\newcommand{\extGlmFlashNew}{0.327}
\newcommand{\extOursMinusGlmFlash}{$+$0.072}
\newcommand{\extOursMinusGlmFlashLo}{$+$0.040}
\newcommand{\extOursMinusGlmFlashHi}{$+$0.104}
\newcommand{\extBigMinusGlmFlash}{$+$0.115}
\newcommand{\extBigMinusGlmFlashLo}{$+$0.081}
\newcommand{\extBigMinusGlmFlashHi}{$+$0.148}
\newcommand{\extMiniMaxAll}{0.318}
\newcommand{\extMiniMaxNew}{0.304}
\newcommand{\extOursMinusMiniMax}{$+$0.076}
\newcommand{\extOursMinusMiniMaxLo}{$+$0.044}
\newcommand{\extOursMinusMiniMaxHi}{$+$0.108}
\newcommand{\extBigMinusMiniMax}{$+$0.119}
\newcommand{\extBigMinusMiniMaxLo}{$+$0.084}
\newcommand{\extBigMinusMiniMaxHi}{$+$0.153}
\newcommand{\extMiMoAll}{0.311}
\newcommand{\extMiMoNew}{0.327}
\newcommand{\extOursMinusMiMo}{$+$0.083}
\newcommand{\extOursMinusMiMoLo}{$+$0.051}
\newcommand{\extOursMinusMiMoHi}{$+$0.115}
\newcommand{\extBigMinusMiMo}{$+$0.126}
\newcommand{\extBigMinusMiMoLo}{$+$0.093}
\newcommand{\extBigMinusMiMoHi}{$+$0.158}
\newcommand{\extQwenPlusAll}{0.309}
\newcommand{\extQwenPlusNew}{0.318}
\newcommand{\extOursMinusQwenPlus}{$+$0.085}
\newcommand{\extOursMinusQwenPlusLo}{$+$0.053}
\newcommand{\extOursMinusQwenPlusHi}{$+$0.117}
\newcommand{\extBigMinusQwenPlus}{$+$0.128}
\newcommand{\extBigMinusQwenPlusLo}{$+$0.092}
\newcommand{\extBigMinusQwenPlusHi}{$+$0.163}
\newcommand{\extDeepSeekFlashAll}{0.302}
\newcommand{\extDeepSeekFlashNew}{0.322}
\newcommand{\extOursMinusDeepSeekFlash}{$+$0.092}
\newcommand{\extOursMinusDeepSeekFlashLo}{$+$0.060}
\newcommand{\extOursMinusDeepSeekFlashHi}{$+$0.123}
\newcommand{\extBigMinusDeepSeekFlash}{$+$0.135}
\newcommand{\extBigMinusDeepSeekFlashLo}{$+$0.102}
\newcommand{\extBigMinusDeepSeekFlashHi}{$+$0.167}
\newcommand{\extGrokAll}{0.302}
\newcommand{\extGrokNew}{0.306}
\newcommand{\extOursMinusGrok}{$+$0.093}
\newcommand{\extOursMinusGrokLo}{$+$0.060}
\newcommand{\extOursMinusGrokHi}{$+$0.124}
\newcommand{\extBigMinusGrok}{$+$0.136}
\newcommand{\extBigMinusGrokLo}{$+$0.101}
\newcommand{\extBigMinusGrokHi}{$+$0.170}
\newcommand{\extKimiAll}{0.298}
\newcommand{\extKimiNew}{0.305}
\newcommand{\extOursMinusKimi}{$+$0.096}
\newcommand{\extOursMinusKimiLo}{$+$0.063}
\newcommand{\extOursMinusKimiHi}{$+$0.129}
\newcommand{\extBigMinusKimi}{$+$0.139}
\newcommand{\extBigMinusKimiLo}{$+$0.107}
\newcommand{\extBigMinusKimiHi}{$+$0.171}
\newcommand{\extHostedShownNote}{}
\newcommand{\extHostedNWord}{eight}
\newcommand{\extAllHostedNWord}{Twelve}
\newcommand{\extHostedVendorsWord}{nine}
\newcommand{\extHostedPairs}{5{,}008}
\newcommand{\extHostedReasked}{623}
\newcommand{\extHostedNoAnswer}{86}
\newcommand{\extAllHostedMin}{0.30}
\newcommand{\extAllHostedMax}{0.45}
\newcommand{\extHostedSlackMax}{0.184}
\newcommand{\extHostedList}{Gemini-4-argon, GLM-5.3-flash, MiniMax-M3.1-flash, MiMo-V2.6-pro, Qwen3-VL-plus, DeepSeek-V4.1-flash, Grok-4.7 and Kimi-K3.1-pro}
\newcommand{\extHostedNWordCap}{Eight}
\newcommand{\extHostedAheadWord}{seven}
\newcommand{\evidNSlack}{105}
\newcommand{\evidDenseRule}{0.22}
\newcommand{\evidSpan}{6}
\newcommand{\evidCaseClock}{3.5}
\newcommand{\evidCaseGap}{7}
\newcommand{\evidCaseCellsWorst}{12}
\newcommand{\evidCaseCellsSecond}{14}

\begin{document}
\maketitle
\begin{strip}
\centering
\includegraphics[width=\linewidth]{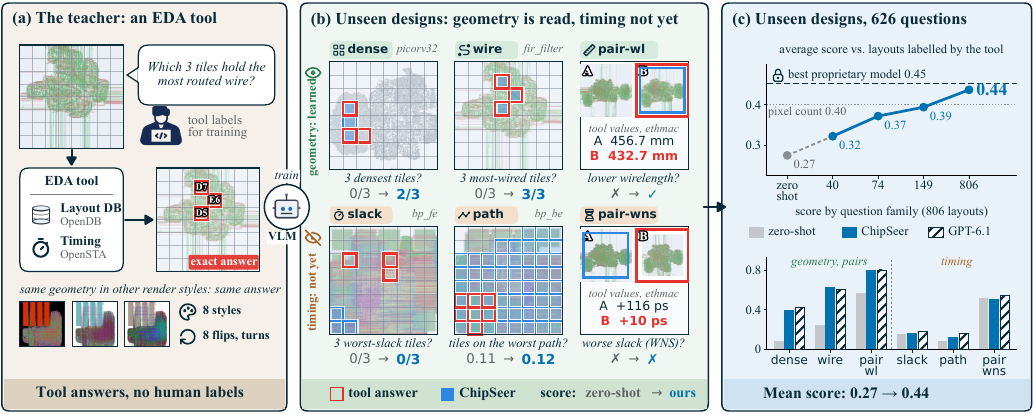}
\captionsetup{hypcap=false}
\captionof{figure}{\textbf{The EDA tool teaches a VLM to read chip layouts.} (a) The tool supplies reference labels across rendering styles. (b) One question per family on unseen designs: red is the tool's answer, blue \method's; scores are before $\rightarrow$ after training. (c) The mean score increases as more training layouts are labelled. Layouts are recoloured.}
\captionsetup{hypcap=true}
\label{fig:teaser}%
\end{strip}
\begin{abstract}
Engineers inspect chip layouts alongside electronic design automation (EDA) reports to assess placement, routing and timing.
Can a vision-language model (VLM) learn to answer questions about a layout from its image?
We present \method, a framework that pairs images of OpenROAD checkpoints with answers derived from the layout database and static timing analysis.
The same checkpoint can be rendered in multiple styles without recomputing labels, and the tool outputs provide a common reference for training and evaluation.
We evaluate six question families on 626 questions covering 13 held-out design--technology combinations.
On the 358 questions from seven previously unused combinations, fine-tuning Qwen3-VL-4B on 149 layouts raises the mean score from 0.293 to 0.408.
Across all 626 questions, the corresponding means are 0.275 and 0.394.
Training on 806 layouts with more optimization steps yields 0.437 overall, compared with 0.453 for the highest-scoring hosted model tested.
The largest gains come from locating dense or heavily wired regions and comparing wirelengths.
Timing results vary by task, and adding layout images to placement reports changes final-slack comparison accuracy from 71\% to 72\%, with an interval for the difference that includes zero.
\end{abstract}
\section{Introduction}
\label{sec:intro}

Physical design turns a logic netlist into the geometry that is manufactured, and it largely decides whether a chip
meets its power, performance and area targets. Closing a design is
an iterative process in which engineers look at the placed and routed layout, see where cells crowd and where
wires pile up, and decide what to change. Language-model agents now drive place-and-route flows
and repair timing or rule violations~\cite{li2026pdagentbench,liu2026postedabench,xu2026waveleteco}. These systems rely heavily on text reports and logs. Layout images offer a complementary view of spatial patterns, such as clusters of cells and concentrations of routed wire.

\begin{figure}[t]
\centering
\begingroup
\definecolor{fwink}{HTML}{222222}\definecolor{fwmuted}{HTML}{5F6A74}
\definecolor{fwedge}{HTML}{777777}
\definecolor{fwneutral}{HTML}{F3F3F3}\definecolor{fwneutrale}{HTML}{89939C}
\definecolor{fwtool}{HTML}{E5EEF6}\definecolor{fwtoole}{HTML}{426E98}
\definecolor{fwtask}{HTML}{FFF2D8}\definecolor{fwtaske}{HTML}{C88A2E}
\definecolor{fwllm}{HTML}{EEE8F5}\definecolor{fwllme}{HTML}{7E62A8}
\definecolor{fwred}{HTML}{C8302B}\definecolor{fwgreen}{HTML}{2C8F83}
\def\fws{\fontfamily{phv}\fontsize{6.3}{7.3}\selectfont}
\def\fwb#1{{\fontseries{b}\selectfont #1}}
\begin{tikzpicture}[x=1mm,y=1mm,text=fwink,font=\fws,
  nb/.style={draw=fwedge,fill=white,line width=.4pt,rounded corners=.5mm,align=center,inner sep=.3mm},
  src/.style={nb,minimum width=29.5mm,minimum height=4.5mm},
  pair/.style={nb,minimum width=16.5mm,minimum height=8mm},
  vlm/.style={nb,fill=fwllm,draw=fwllme,minimum width=17.6mm,minimum height=8mm},
  arrow/.style={-{Latex[length=1.1mm,width=.85mm]},draw=fwink,line width=.45pt},
  flow/.style={draw=fwink,line width=.45pt},
  ptitle/.style={anchor=west,inner sep=0pt,font=\fontfamily{phv}\fontsize{6.9}{8}\fontseries{b}\selectfont}]
\def\fwpanel#1#2#3#4{%
  \draw[rounded corners=.9mm,line width=.45pt,fill=fwneutral,draw=fwneutrale,#4] (3,#1) rectangle (83,#2);
  \node[ptitle] at (4.4,{#2-2.2}) {#3};}
\def\fwyes#1#2{\draw[fwgreen,line width=1pt,line cap=round,line join=round] (#1-1.0,#2) -- (#1-.3,#2-.75) -- (#1+1.1,#2+.95);}
\def\fwno#1#2{\draw[fwred,line width=.95pt,line cap=round] (#1-.8,#2-.8) -- (#1+.8,#2+.8) (#1-.8,#2+.8) -- (#1+.8,#2-.8);}

\fwpanel{37.2}{51.6}{(a) General VLMs}{}
\node[src] (a1) at (19.5,45.2) {\fwb{Images}: public photos, charts};
\node[src] (a2) at (19.5,40.1) {\fwb{Labels}: human annotators};
\node[pair] (a3) at (49.6,42.65) {\fwb{Training}\\\fwb{pairs}};
\node[vlm] (a4) at (72.6,42.65) {\fwb{VLM}\\reads them};
\draw[flow] (a1.east) -- (37.6,45.2) -- (37.6,40.1) -- (a2.east);
\draw[arrow] (37.6,42.65) -- (a3.west);
\draw[arrow] (a3.east) -- (a4.west);
\fwyes{79.6}{45.2}

\fwpanel{21}{35.4}{(b) Chip layouts}{}
\node[src] (b1) at (19.5,29) {\fwb{Images}: layouts stay on site};
\node[src] (b2) at (19.5,23.9) {\fwb{Labels}: need tool outputs};
\node[pair,dash pattern=on 1.3pt off .9pt,text=fwmuted] (b3) at (49.6,26.45) {limited\\pairs};
\node[vlm] (b4) at (72.6,26.45) {\fwb{VLM}\\zero-shot};
\draw[flow,draw=fwmuted,dash pattern=on 1.3pt off .9pt] (b1.east) -- (37.6,29) -- (37.6,23.9) -- (b2.east);
\draw[arrow,draw=fwmuted,dash pattern=on 1.3pt off .9pt] (37.6,26.45) -- (b3.west);
\draw[arrow,draw=fwmuted,dash pattern=on 1.3pt off .9pt] (b3.east) -- (b4.west);
\fwno{36.3}{29}\fwno{36.3}{23.9}
\fwno{79.6}{29}

\fwpanel{4.4}{19.2}{(c) ChipSeer: the EDA tool makes the pairs}{fill=fwtool,draw=fwtoole,line width=.7pt}
\node[nb,minimum width=14mm,minimum height=8mm] (c1) at (11.8,9.8) {\fwb{Open}\\\fwb{designs}};
\node[nb,fill=white,draw=fwtoole,line width=.55pt,minimum width=16.5mm,minimum height=8mm] (c2) at (30.3,9.8) {\fwb{EDA tool}\\image, answer};
\node[pair,fill=fwtask,draw=fwtaske] (c3) at (49.6,9.8) {\fwb{Tool labels}\\no annotator};
\node[vlm] (c4) at (72.6,9.8) {\fwb{Open VLM}\\reads layouts};
\draw[arrow] (c1.east) -- (c2.west);
\draw[arrow] (c2.east) -- (c3.west);
\draw[arrow] (c3.east) -- (c4.west);
\fwyes{79.6}{12.4}
\draw[-{Latex[length=1.7mm,width=1.7mm]},draw=fwllme,line width=1.1pt,rounded corners=1mm] (72.6,5.8) -- (72.6,1.6) -- (1.2,1.6) -- (1.2,29) -- (4.6,29);
\node[inner sep=.6mm,fill=white] at (41,1.6) {\fwb{runs on site}: the model goes to the layouts, not the layouts to the model};
\end{tikzpicture}
\endgroup
\caption{\textbf{Sources of supervision.} (a) VLMs learn from public images and human labels. (b) Private layouts can be difficult to share, and timing labels require analysis. (c) The EDA tool supplies both.}
\label{fig:why}
\end{figure}
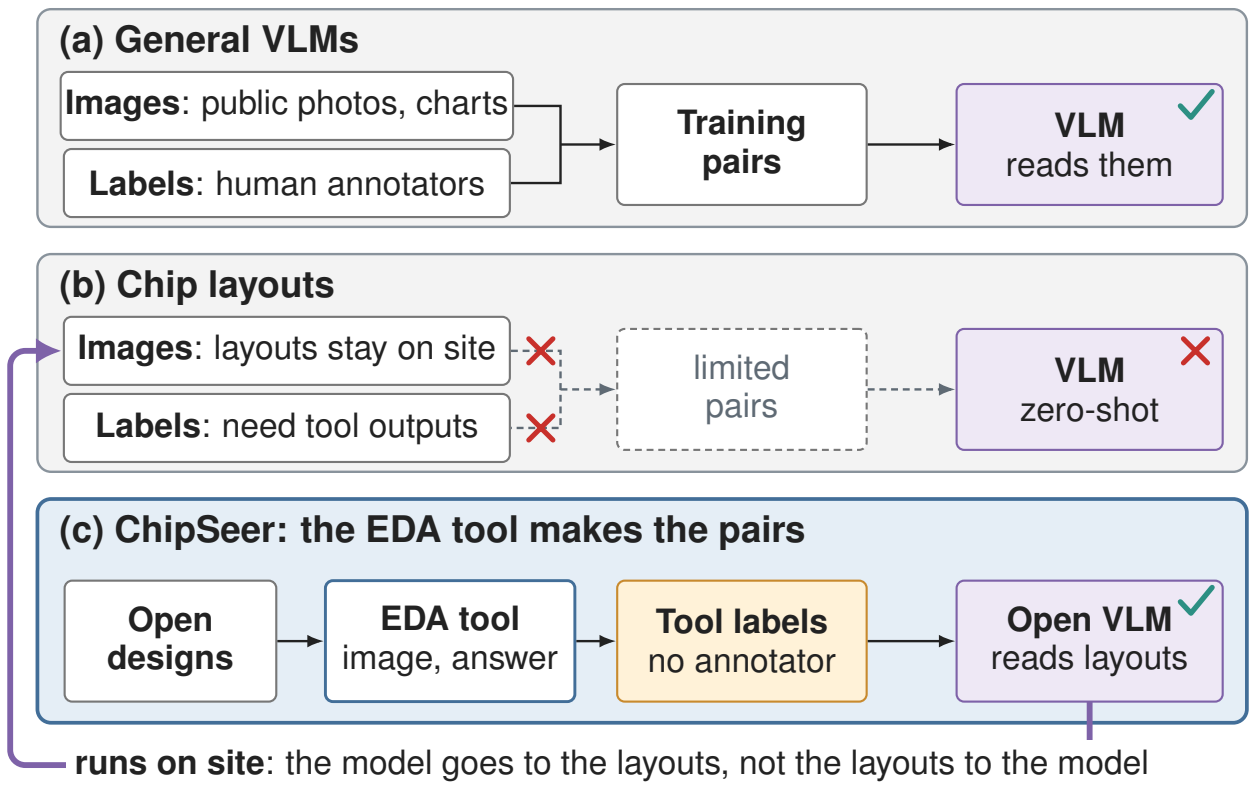

Training a vision-language model (VLM) to interpret these patterns requires images paired with reliable answers.
An engineer can often identify a crowded region by inspection, but ranking regions by routed wirelength requires measurements, and setup slack depends on timing constraints and delays that are absent from the rendering.
For proprietary layouts, keeping data on site can also be important.
We therefore study whether an open VLM can learn from images and labels generated together within a physical-design flow (\cref{fig:why}).

One line of work, machine learning for EDA, does train on tool-computed labels: CNNs and GNNs estimate routing
congestion, routability or timing from hand-designed feature maps and graphs~\cite{xie2018routenet,
chai2023circuitnet,jiang2024circuitnet2,guo2022timinggnn,zhong2024preroutgnn}. These predictors typically use task-specific outputs, whereas we seek a common language interface for questions about several quantities. Multimodal models have begun to look at
layouts~\cite{ryou2026chiplayoutbench,chiari2026theia,ho2026scale,tsai2025mllma,uchendu2026veoplace}. We focus on questions that combine spatial reasoning with quantities derived from the underlying design database.

A second line of work adapts general VLMs to technical images with instruction data, either
annotated by humans or produced by synthetic renderers for charts, diagrams and geometry~\cite{yang2025cosyn,
zhang2025mavis,gao2025gllava}, and with verifiable rewards such as box IoU or exact match~\cite{liu2025visualrft,shen2025vlmr1,yu2025perceptionr1,zhou2025guig1}. In these examples the training signal often comes from visible objects or known rendering parameters. For timing questions we can instead use the analysis that engineers already run as part of the flow.

We render images from OpenROAD checkpoints and use OpenDB and OpenSTA to generate reference answers.
Rendering the same geometry in different styles lets us vary visual appearance while holding the design fixed.
We remap tile labels under flips and rotations and draw paired layouts at a common physical scale.
We compare model predictions with constant answers and pixel counts, and replace images with blank canvases to measure how much the predictions depend on visual input. \Cref{fig:teaser} illustrates the tasks.

We also study a prospective decision. Given two placements, can a model identify which will have better final slack? We run both candidates through the remaining stages to obtain the outcome for each pair.

Our contributions are summarized as follows:
\begin{itemize}[leftmargin=*,itemsep=1pt,topsep=2pt]
  \item We introduce \method, a framework for training and evaluating VLMs on questions about place-and-route layouts.
  \item Our data engine derives labels for six question families from a layout database and static timing analysis.
  \item We use multiple rendering styles, spatial transformations with corresponding label remapping, and a common scale for layout comparisons.
  \item On the seven new design--PDK combinations, Qwen3-VL-4B improves from \extZsNew{} to \extOursNew{} with 149 training layouts. We examine which tasks account for the gains.
\end{itemize}
\section{Related Work}
\label{sec:related}

\paragraph{VLMs for specialized and technical images.}
Chart, scientific-figure, diagram, geometry and document benchmarks read answers from the underlying data or the
drawn structure~\cite{johnson2017clevr,masry2022chartqa,wang2024charxiv,lu2024mathvista,zhang2024mathverse,mathew2021docvqa};
GUI grounding and remote-sensing VQA score against element boxes and map
layers~\cite{cheng2024seeclick,li2025screenspotpro,lobry2020rsvqa,kuckreja2024geochat}; and VLMs fail at low-level
perception such as line crossings and counting~\cite{rahmanzadehgervi2024blind,paiss2023countbench}. Many of these tasks target visible features. In ours, the slack and
path answers are computed by a timing engine from information the image encodes only indirectly, so we use the tool,
not a human or a renderer, as the annotator.

\paragraph{Training VLMs with programmatic supervision and verifiable rewards.}
Programmatic data engines synthesize instruction data with exact answers for charts, diagrams and
geometry~\cite{yang2025cosyn,yang2025ecd,zhang2025mavis,gao2025gllava}. Rule-checked rewards, popularized by
GRPO~\cite{shao2024deepseekmath} and DeepSeek-R1~\cite{guo2025deepseekr1} and named RL with verifiable
rewards~\cite{lambert2025tulu3}, have been transferred to VLMs with IoU and exact-match rewards for detection,
grounding and GUI agents~\cite{liu2025visualrft,shen2025vlmr1,yu2025perceptionr1,lu2026uir1,zhou2025guig1}, and to
models that zoom or crop while reasoning~\cite{zheng2026deepeyes,su2025pixelreasoner}. We use the same SFT and
GRPO machinery, but our labels and rewards come from physical-design tools on real checkpoints.

\paragraph{Machine learning and language models for physical design.}
CNNs and GNNs predict routability, congestion and pre-routing slack from feature maps and
graphs~\cite{xie2018routenet,wang2022lhnn,guo2022timinggnn,zhong2024preroutgnn}, supported by open datasets such as
CircuitNet~\cite{chai2022circuitnet,chai2023circuitnet,jiang2024circuitnet2} and EDA-Schema~\cite{shrestha2026edaschemav2}
built on OpenROAD~\cite{ajayi2019openroad}. Language models entered EDA as copilots and as agents evaluated on tool-checkable
outcomes~\cite{liu2023chipnemo,zhong2023llm4eda,pan2025llmedasurvey,li2026pdagentbench,liu2026postedabench,xu2026waveleteco}.
Multimodal work uses frozen VLMs as proposers scored by a placer~\cite{uchendu2026veoplace,li2026placereasoner}, pairs
an MLLM with congestion maps~\cite{tsai2025mllma}, or evaluates schematic
understanding~\cite{zhao2025mmcircuiteval,li2025eeebench,deng2026circuitmllm}. Closest
to us, ChipLayoutBench~\cite{ryou2026chiplayoutbench} asks zero-shot VLMs code-verified geometric questions about
OpenROAD layout clips, THEIA~\cite{chiari2026theia} fine-tunes a VLM on template-generated analog layouts, and
SCALE~\cite{ho2026scale} fine-tunes a VLM to find design-rule violations. These
works either keep the VLM frozen or supervise it on answers visible in the drawn geometry; \method instead trains a VLM on
timing and whole-layout questions, with supervision from the tool.
\section{Preliminaries}
\label{sec:prelim}

\paragraph{Physical design.}
Placement assigns each standard cell of a synthesized netlist to a legal position on the die, and routing connects
the cell pins with wires on stacked metal layers. We use checkpoints from the open-source OpenROAD
flow~\cite{ajayi2019openroad}: its layout database OpenDB stores every cell and wire, so density and wirelength can be
computed exactly, and its static timing analyzer OpenSTA propagates arrival times through the netlist with library cell
delays and extracted wire parasitics. The \emph{setup slack} of an endpoint is its required time minus its arrival
time; the worst negative slack (WNS) is the smallest slack over all endpoints, the standard single number for timing
closure.

\paragraph{The task: reading a layout.}
Every iteration of design closure starts with the same act: an engineer opens the layout and judges where routing is
congested, where cells are packed too tightly, where timing fails, and whether this run is better than the last one.
Our task asks a model for these judgments. Let $D$ be a routed checkpoint, comprising its layout, netlist, timing
constraints and extracted parasitics, and let $I=\mathcal{R}(D)$ be its rendered image. Given $I$ and a question $q$
in plain language, the model returns an answer $\hat{y}=\pi(I,q)$. The questions range from geometry (``Which three
tiles of the $8{\times}8$ grid have the highest routed wire density?'') to timing (``Which tiles does the worst setup
path traverse?'') and to comparing two layouts of one design (``Which has the worse worst negative slack?''). The correct
answer is $y=T(D,q)$, what the EDA tool computes on $D$. A model is scored by how closely $\hat{y}$ matches $y$ on
designs held out from fine-tuning.

The two sides of this definition do not see the same thing: the tool reads all of $D$, the model only $I$. Two
consequences follow, and they organize the paper. First, we derive labels from the checkpoint so that they reflect the same analysis settings as the design flow (\cref{sec:engine}). Second, $\mathcal{R}$ drops information: cells and wires are drawn, but the netlist, the
constraints and the parasitics that decide slack are not. Geometry questions can in principle be answered from $I$
alone, while timing questions may not be. We ask both, so the results show how well a model reads a layout
under these rendering and evaluation conditions (\cref{sec:exp}).

\section{Tool-Grounded Data Engine}
\label{sec:engine}

\begin{figure}[t]
\centering
\begingroup
\definecolor{fwink}{HTML}{222222}\definecolor{fwmuted}{HTML}{5F6A74}
\definecolor{fwedge}{HTML}{777777}
\definecolor{fwneutral}{HTML}{F3F3F3}\definecolor{fwneutrale}{HTML}{89939C}
\definecolor{fwtool}{HTML}{E5EEF6}\definecolor{fwtoole}{HTML}{426E98}
\definecolor{fwtask}{HTML}{FFF2D8}\definecolor{fwtaske}{HTML}{C88A2E}
\definecolor{fwllm}{HTML}{EEE8F5}\definecolor{fwllme}{HTML}{7E62A8}
\definecolor{fwcheck}{HTML}{E6F0EB}\definecolor{fwchecke}{HTML}{2C8F83}
\definecolor{fwred}{HTML}{E5322D}
\def\fws{\fontfamily{phv}\fontsize{6}{7.1}\selectfont}
\def\fwb#1{{\fontseries{b}\selectfont #1}}
\def\fwm#1{{\color{fwmuted}#1}}
\begin{tikzpicture}[x=1mm,y=1mm,text=fwink,font=\fws,
  head/.style={rounded corners=.5mm,line width=.4pt,align=center,inner sep=0pt,minimum height=4.1mm,
               font=\fontfamily{phv}\fontsize{6.6}{7.5}\fontseries{b}\selectfont},
  act/.style={draw=fwedge,fill=white,rounded corners=.5mm,line width=.4pt,align=center,inner sep=0pt,minimum height=4.1mm},
  chip/.style={rounded corners=.45mm,line width=.4pt,align=center,inner sep=.2mm,minimum height=6.3mm},
  arrow/.style={-{Latex[length=1.1mm,width=.85mm]},draw=fwink,line width=.45pt},
  lft/.style={anchor=west,inner sep=0pt},
  ctr/.style={inner sep=0pt}]

\draw[rounded corners=.7mm,line width=.45pt,fill=fwneutral,draw=fwneutrale] (0,43.4) rectangle (83,48);
\node[ctr,font=\fontfamily{phv}\fontsize{6.6}{7.5}\selectfont] at (41.5,45.7)
  {\fwb{Input:} routed checkpoints of real designs \fwm{(OpenROAD flow, three PDKs)}};

\draw[rounded corners=.9mm,line width=.7pt,fill=fwtool!45,draw=fwtoole] (0,0) rectangle (83,41.8);
\draw[arrow] (13,43.4) -- (13,40.35);
\node[head,fill=fwtool,draw=fwtoole,minimum width=23mm]   at (13,38.2)   {Tool query};
\node[head,fill=fwtask,draw=fwtaske,minimum width=17mm]   at (34.6,38.2) {Exact answer};
\node[head,fill=fwneutral,draw=fwneutrale,minimum width=18mm] at (53.7,38.2) {Re-rendering};
\node[head,fill=fwllm,draw=fwllme,minimum width=17.2mm]   at (72.9,38.2) {Training};

\draw[rounded corners=.5mm,line width=.4pt,fill=white,draw=fwtoole] (1.5,11.9) rectangle (24.5,35.4);
\fill[fwtool] (1.9,31.6) rectangle (24.1,35);
\node[lft] at (2.6,33.3) {\fwb{Layout DB}\enspace\fwm{OpenDB}};
\foreach \y/\f/\q in {29.8/dense/cell area,27.2/wire/wire length,24.6/pair-wl/total length} {
  \node[lft] at (2.6,\y) {\fwb{\f}}; \node[lft] at (12.5,\y) {\q};}
\fill[fwtool] (1.9,20.3) rectangle (24.1,23.1);
\node[lft] at (2.6,21.7) {\fwb{Timing}\enspace\fwm{OpenSTA}};
\foreach \y/\f/\q in {18.4/slack/cell slack,15.8/path/worst path,13.2/pair-wns/design WNS} {
  \node[lft] at (2.6,\y) {\fwb{\f}}; \node[lft] at (12.5,\y) {\q};}

\draw[rounded corners=.5mm,line width=.4pt,fill=white,draw=fwtaske] (26.1,11.9) rectangle (43.1,35.4);
  \pgfmathsetmacro{\tw}{10.5/8}\pgfmathsetmacro{\th}{10.5*1.125/8}
  \node[anchor=south west,inner sep=0pt] at (29.35,22.6) {\includegraphics[width=10.5mm]{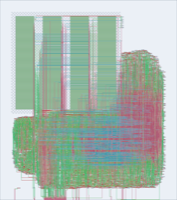}};
  \foreach \k in {1,...,7} {
    \draw[white,line width=.2pt,opacity=.8] (29.35+\k*\tw,22.6) -- (29.35+\k*\tw,22.6+8*\th);
    \draw[white,line width=.2pt,opacity=.8] (29.35,22.6+\k*\th) -- (29.35+8*\tw,22.6+\k*\th);}
  \foreach \i/\j in {5/2,6/2,6/3} {\draw[fwred,line width=.55pt,fill=fwred,fill opacity=.28] (29.35+\i*\tw,22.6+\j*\th) rectangle ++(\tw,\th);}
  \draw[fwedge,line width=.35pt] (29.35,22.6) rectangle ++(8*\tw,8*\th);
\node[ctr] at (34.6,20.6) {\fwb{wire}: top-3 tiles};
\node[ctr,font=\fontfamily{phv}\fontsize{6.8}{7.5}\fontseries{b}\selectfont,text=fwred] at (34.6,17.7) {F3\enspace G3\enspace G4};
\node[ctr] at (34.6,14.6) {\fwm{no human label}};

\draw[rounded corners=.5mm,line width=.4pt,fill=white,draw=fwneutrale] (44.7,11.9) rectangle (62.7,35.4);
  \pgfmathsetmacro{\tw}{8.2/8}\pgfmathsetmacro{\th}{8.2*1.125/8}
  \node[anchor=south west,inner sep=0pt] at (45.3,25.3) {\includegraphics[width=8.2mm]{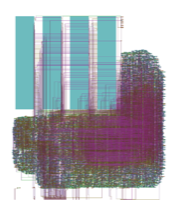}};
  \foreach \k in {1,...,7} {
    \draw[white,line width=.2pt,opacity=.8] (45.3+\k*\tw,25.3) -- (45.3+\k*\tw,25.3+8*\th);
    \draw[white,line width=.2pt,opacity=.8] (45.3,25.3+\k*\th) -- (45.3+8*\tw,25.3+\k*\th);}
  \foreach \i/\j in {5/2,6/2,6/3} {\draw[fwred,line width=.55pt,fill=fwred,fill opacity=.28] (45.3+\i*\tw,25.3+\j*\th) rectangle ++(\tw,\th);}
  \draw[fwedge,line width=.35pt] (45.3,25.3) rectangle ++(8*\tw,8*\th);
  \pgfmathsetmacro{\tw}{8.2/8}\pgfmathsetmacro{\th}{8.2*1.125/8}
  \node[anchor=south west,inner sep=0pt] at (53.9,25.3) {\includegraphics[width=8.2mm]{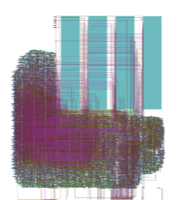}};
  \foreach \k in {1,...,7} {
    \draw[white,line width=.2pt,opacity=.8] (53.9+\k*\tw,25.3) -- (53.9+\k*\tw,25.3+8*\th);
    \draw[white,line width=.2pt,opacity=.8] (53.9,25.3+\k*\th) -- (53.9+8*\tw,25.3+\k*\th);}
  \foreach \i/\j in {2/2,1/2,1/3} {\draw[fwred,line width=.55pt,fill=fwred,fill opacity=.28] (53.9+\i*\tw,25.3+\j*\th) rectangle ++(\tw,\th);}
  \draw[fwedge,line width=.35pt] (53.9,25.3) rectangle ++(8*\tw,8*\th);
\node[ctr] at (49.4,23.3) {new style};
\node[ctr] at (58,23.3) {flipped};
\node[ctr,text=fwred,font=\fontfamily{phv}\fontsize{5.5}{6.5}\selectfont] at (49.4,20.5) {\fwb{F3\,G3\,G4}};
\node[ctr,text=fwred,font=\fontfamily{phv}\fontsize{5.5}{6.5}\selectfont] at (58,20.5) {\fwb{C3\,B3\,B4}};
\draw[fwneutrale,line width=.3pt] (45.6,18.6) -- (61.8,18.6);
\node[ctr] at (53.7,16.5) {8 styles $\times$ 8 flips};
\node[ctr] at (53.7,13.8) {\fwm{answer remapped}};

\draw[rounded corners=.5mm,line width=.4pt,fill=white,draw=fwllme] (64.3,11.9) rectangle (81.5,35.4);
\node[ctr] at (72.9,33.2) {\fwb{Open VLM}};
\node[ctr] at (72.9,30.6) {\fwm{open weights}};
\node[chip,fill=fwllm,draw=fwllme,minimum width=16.2mm] (sft) at (72.9,25.2) {\fwb{SFT}\\on tool answers};
\node[chip,fill=white,draw=fwllme,dash pattern=on 1.3pt off .9pt,minimum width=16.2mm] (grpo) at (72.9,16.2) {\fwb{GRPO}\\optional};
\draw[arrow,dash pattern=on 1.3pt off .9pt] (sft.south) -- (grpo.north);

\node[act,draw=fwtoole,minimum width=23mm]     (q1) at (13,7.6)   {Query once, cache};
\node[act,draw=fwtaske,minimum width=17mm]     (q2) at (34.6,7.6) {Keep answer};
\node[act,draw=fwneutrale,minimum width=18mm]  (q3) at (53.7,7.6) {Remap answer};
\node[act,draw=fwllme,minimum width=17.2mm]    (q4) at (72.9,7.6) {Fine-tune};
\foreach \x in {13,34.6,53.7,72.9} {\draw[arrow] (\x,11.9) -- (\x,9.65);}
\draw[arrow] (q1.east) -- (q2.west);
\draw[arrow] (q2.east) -- (q3.west);
\draw[arrow] (q3.east) -- (q4.west);
\draw[-{Latex[length=1.8mm,width=1.8mm]},draw=fwchecke,line width=1.2pt,rounded corners=1mm] (34.6,5.55) -- (34.6,1.3) -- (72.9,1.3) -- (72.9,5.35);
\node[ctr] at (53.75,3.5) {\fwb{Tool-exact score}: metric and reward};
\end{tikzpicture}
\endgroup
\caption{\textbf{\method framework.} EDA tools provide reference answers for all six families (\cref{sec:engine}); the geometry is re-rendered with its answer remapped; a VLM is fine-tuned on the answers (\cref{sec:method}).}
\label{fig:framework}
\end{figure}

The data engine produces (image, question, exact answer, score) tuples from real chip designs without a human label.
Each checkpoint is queried once with the layout database and the static timing analyzer; the cached results drive both
the questions and the score (\cref{fig:framework}).

\paragraph{Admission criteria.}
Any quantity a tool reports could be turned into a question, so the difficulty is deciding which questions to admit.
A question family enters the engine only if it meets three criteria:
\begin{itemize}[leftmargin=*,itemsep=1pt,topsep=2pt]
  \item \textbf{Tool-computable.} The answer is a deterministic query on the checkpoint under specified analysis settings.
  \item \textbf{Decision-relevant.} It asks for what an engineer already inspects in the tool: the placement-density
  map, the routing-congestion map, the worst timing path, or the metrics of two runs side by side.
  \item \textbf{Shortcut-audited.} Before admission we measure how far a blank image, a constant answer and simple pixel
  or length rules get. A rule that reads the intended quantity from the image, such as counting wire pixels for
  \fwire, is kept as a reference for what the image contains; a rule that answers without that reading
  disqualifies the family.
\end{itemize}
The criteria also reject questions: those that ask for a fix fail the first, as we could not validate
their labels, and those on drawn timing paths fail the third, since the longest drawn path is usually the slowest
(supplementary material).

\subsection{Source checkpoints}
\label{sec:engine:source}
We use routed checkpoints from OpenROAD-flow-scripts (ORFS)~\cite{ajayi2019openroad}. The initial training and development data cover 12 designs from the ORFS design
suite (\eg aes, ibex, jpeg, riscv32i, ethmac, dynamic\_node) on three open technology libraries spanning 7\,nm to
130\,nm (ASAP7, Nangate45, SKY130HD). For each design we run several flow-parameter variants (placement density,
core utilization, and settings found by flow-tuning runs), so the same netlist appears as layouts of different
quality, which makes pairwise questions meaningful. Inputs are snapshotted and hash-checked; counts are in \cref{tab:setup}.

\subsection{Rendering}
\label{sec:engine:render}
Images are drawn by the OpenROAD layout viewer in headless mode, so they are what an engineer sees in the tool. We
render the whole die at 1024 pixels in three views (cells with signal routing, cells only, signal routing only; filler
cells and the power grid hidden) and draw an 8$\times$8 tile grid with names A1--H8 in the margin; the model encodes
the image at native resolution (about 1.1k visual tokens). The input has no answer overlay.

\subsection{Question families and tool-exact answers}
\label{sec:engine:families}
Six question families fall into three groups (\cref{fig:teaser}b).
\emph{Geometry}: \fdense asks for the 3 tiles with the highest standard-cell area density and \fwire for the 3 tiles
with the most routed wire length per unit area, both computed from the layout database (OpenDB), whose decoded wire
segments reproduce the flow's reported total wirelength.
\emph{Timing}: \fslack asks for the 3 tiles containing the cells with the worst setup slack and \fpath for every tile
the worst setup path traverses. Both come from static timing analysis (OpenSTA) with the extracted parasitics of the
routed design; we exclude clock-net pins when ranking cells by data-path slack.
\emph{Pairwise}: given two layouts of the same design, \fpairwl asks which has the lower total wirelength and
\fpairwns which has the worse worst negative slack (WNS), using the flow's signoff metrics; pairs are kept only
when the two values differ clearly (3\% and 15\%, respectively). Tiles tied with the third-ranked value are
accepted, the true answer of pairwise questions alternates between A and B, and answer formats use placeholders
(\eg \texttt{"<tile>"}) so that copying the format example cannot score.

\subsection{Verifiable rewards}
\label{sec:engine:reward}
For an answer $\hat{y}$ and tool answer $y$ of family $f$, the score is
\begin{equation}
  r_f(\hat{y},y)=\begin{cases}|\hat{y}_{1:3}\cap y|/3 & f\in\{\fdense,\fwire,\fslack\},\\
  |\hat{y}\cap y|\,/\,|\hat{y}\cup y| & f=\fpath,\\ \mathbf{1}[\hat{y}=y] & f\in\{\fpairwl,\fpairwns\}.\end{cases}
  \label{eq:reward}
\end{equation}
The same function is the evaluation metric and a verifiable training reward (\cref{sec:method:grpo}). It is
deterministic and compares parsed predictions with tool outputs directly.

\paragraph{Quality control.}
Across 216 audited checkpoints, slack differed from the flow report by at most 0.46\,ps and wirelength by at most 0.04\%. The reference answers scored 1.0 on all 394 development questions (\cref{sec:supp:audit}).
\section{Training from Tool-Computed Answers}
\label{sec:method}

\subsection{Formulation}
\label{sec:method:formulation}
Given a rendered layout $I$ (or a pair of layouts) and a question $q$ of family $f$, the policy $\pi_\theta$ produces
a short structured answer $\hat{y}$: a JSON list of tile names or a choice between A and B. We train the model to answer directly, following work on visual grounding~\cite{zhou2025guig1}. The policy is a small open VLM, Qwen3-VL~\cite{bai2025qwen3vl}. Training aims at a high
tool score $r_f(\hat{y},y)$ (\cref{eq:reward}) on held-out designs.

\subsection{Exact tool answers as supervision}
\label{sec:method:sft}
\emph{EDA property: the tool provides reference answers for the six question families.} We therefore use standard supervised
fine-tuning (SFT), with the tool's answers written in the answer format as targets and no human-written rationales.
Besides the evaluation format (8$\times$8 grid, top-3), the training mixture contains coarser and finer variants of
the same questions: a 4$\times$4 grid and top-1/top-5 versions of the tile families, which come from the same tool
queries. For pairwise questions, we compare tool metrics from runs of the same netlist under different flow settings. We fine-tune all parameters of the 4B model,
including the vision encoder, because layout images are far from the natural images the encoder was pretrained on.

\begin{figure}[t]
  \centering
  \includegraphics[width=\linewidth]{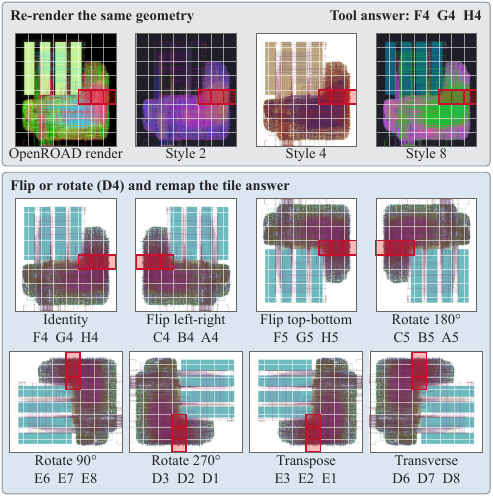}
  \caption{\textbf{Change the pixels, not the physics.} One real layout in several styles and all eight D4 transforms. Red marks the OpenSTA worst-slack tiles, remapped by the transform.}
  \label{fig:augment}
\end{figure}

\subsection{Label-preserving rendering}
\label{sec:method:aug}
\emph{Rendering styles.} We hold the underlying design fixed and vary the drawing parameters. We rasterize each training layout from its
OpenDB geometry in eight randomly drawn visual styles, in addition to the default OpenROAD render.

\emph{Spatial transformations.} We transform the image and its labels together, leaving the physical design unchanged. We apply the
dihedral group D4 of flips and rotations and remap every tile in the answer with the corresponding map on the
8$\times$8 grid, so that labels stay exact. Pairwise questions keep their answer. Each training question becomes three
rows, each drawing a distinct transform and a style (\cref{fig:augment}), for 10\,419 rows in total. Held-out images are
always the default render, which is what an engineer sees in the tool, so the eight styles are never seen at test time.

\paragraph{Tool-exact rewards.}
\label{sec:method:grpo}
Because the tool can score any candidate answer, \cref{eq:reward} is also a verifiable reward for reinforcement
learning. We tried GRPO~\cite{shao2024deepseekmath} with it and treat that stage as optional: the development-set comparison did not show a clear gain over supervised training (supplementary material).

\paragraph{Implementation.}
We use ms-swift~\cite{zhao2024swift} on NVIDIA A800 GPUs. SFT uses a learning rate of $10^{-5}$ and 24 sequences per
optimizer step for two passes over the 10\,419 rows; hyper-parameters are in the supplementary material.
\section{Experiments}
\label{sec:exp}
\newcommand{\freshNumbersLoaded}{}
\newcommand{\freshNQ}{268\xspace}
\newcommand{\freshPctJpeg}{47\%\xspace}
\newcommand{\freshOursAvg}{0.344\xspace}
\newcommand{\freshOursBlankAvg}{0.242\xspace}
\newcommand{\freshZsFourAvg}{0.252\xspace}
\newcommand{\freshZsEightAvg}{0.237\xspace}
\newcommand{\freshEightBAvg}{0.294\xspace}
\newcommand{\freshTerraAvg}{0.432\xspace}
\newcommand{\freshSolAvg}{0.435\xspace}
\newcommand{\freshSixSolAvg}{0.408\xspace}
\newcommand{\freshLunaAvg}{0.325\xspace}
\newcommand{\freshLunaStrictAvg}{0.278\xspace}
\newcommand{\freshNoaugAvg}{0.266\xspace}
\newcommand{\freshAugThreeAvg}{0.305\xspace}
\newcommand{\freshStyleOneAvg}{0.308\xspace}
\newcommand{\freshStyleThreeAvg}{0.335\xspace}
\newcommand{\freshOursDense}{0.178\xspace}
\newcommand{\freshOursWire}{0.644\xspace}
\newcommand{\freshOursSlack}{0.185\xspace}
\newcommand{\freshOursPath}{0.129\xspace}
\newcommand{\freshOursPairWl}{0.467\xspace}
\newcommand{\freshOursPairWns}{0.465\xspace}
\newcommand{\freshSolDense}{0.281\xspace}
\newcommand{\freshSolWire}{0.667\xspace}
\newcommand{\freshSolSlack}{0.237\xspace}
\newcommand{\freshSolPath}{0.164\xspace}
\newcommand{\freshSolPairWl}{0.711\xspace}
\newcommand{\freshSolPairWns}{0.558\xspace}
\newcommand{\freshConstantWire}{0.230\xspace}
\newcommand{\freshConstantSlack}{0.200\xspace}
\newcommand{\freshConstantPath}{0.164\xspace}
\newcommand{\freshPixelAvg}{0.437\xspace}
\newcommand{\freshPixelDense}{0.348\xspace}
\newcommand{\freshPixelWire}{0.622\xspace}
\newcommand{\freshPixelPairWl}{0.844\xspace}
\newcommand{\freshOursMinusZs}{+0.092\xspace}
\newcommand{\freshOursMinusZsLo}{+0.046}
\newcommand{\freshOursMinusZsHi}{+0.136}
\newcommand{\freshOursMinusBlankLo}{+0.051}
\newcommand{\freshOursMinusBlankHi}{+0.152}
\newcommand{\freshOursMinusSol}{$-$0.092\xspace}
\newcommand{\freshOursMinusSolLo}{$-$0.151}
\newcommand{\freshOursMinusSolHi}{$-$0.033}
\newcommand{\freshOursMinusTerra}{$-$0.089\xspace}
\newcommand{\freshOursMinusTerraLo}{$-$0.145}
\newcommand{\freshOursMinusTerraHi}{$-$0.032}
\newcommand{\freshOursMinusSixSol}{$-$0.064\xspace}
\newcommand{\freshOursMinusSixSolLo}{$-$0.123}
\newcommand{\freshOursMinusSixSolHi}{$-$0.005}
\newcommand{\freshOursMinusLunaLo}{$-$0.044}
\newcommand{\freshOursMinusLunaHi}{+0.081}
\newcommand{\freshGainDense}{+0.111\xspace}
\newcommand{\freshGainWire}{+0.444\xspace}
\newcommand{\freshGainWireLo}{+0.348}
\newcommand{\freshGainWireHi}{+0.541}
\newcommand{\freshOursMinusSolWireLo}{$-$0.096}
\newcommand{\freshOursMinusSolWireHi}{+0.059}
\newcommand{\freshGainSlack}{+0.052\xspace}
\newcommand{\freshGainPath}{+0.049\xspace}
\newcommand{\freshGainPairWl}{$-$0.067\xspace}
\newcommand{\freshGainPairWns}{$-$0.047\xspace}
\newcommand{\freshOursMinusConstantSlackLo}{$-$0.111}
\newcommand{\freshOursMinusConstantSlackHi}{+0.081}
\newcommand{\freshSolMinusConstantSlackLo}{$-$0.030}
\newcommand{\freshSolMinusConstantSlackHi}{+0.104}
\newcommand{\freshSolMinusConstantPathLo}{$-$0.046}
\newcommand{\freshSolMinusConstantPathHi}{+0.042}
\newcommand{\freshOursLooSlack}{0.185\xspace}
\newcommand{\freshOursMinusSolGeom}{$-$0.063\xspace}
\newcommand{\freshOursMinusTerraGeom}{$-$0.048\xspace}
\newcommand{\freshOursMinusSixSolGeom}{+0.011\xspace}
\newcommand{\freshOursMinusSixSolGeomLo}{$-$0.048}
\newcommand{\freshOursMinusSixSolGeomHi}{+0.074}
\newcommand{\freshStyleMinusNoaug}{+0.042\xspace}
\newcommand{\freshStyleMinusNoaugLo}{+0.004}
\newcommand{\freshStyleMinusNoaugHi}{+0.081}
\newcommand{\freshDfourMinusNoaug}{+0.039\xspace}
\newcommand{\freshDfourMinusNoaugLo}{$-$0.005}
\newcommand{\freshDfourMinusNoaugHi}{+0.083}
\newcommand{\freshStyleMinusDfour}{+0.003\xspace}
\newcommand{\freshStyleMinusDfourLo}{$-$0.044}
\newcommand{\freshStyleMinusDfourHi}{+0.049}
\newcommand{\freshSolPairWnsLo}{0.411}
\newcommand{\freshSolPairWnsHi}{0.696}
\newcommand{\freshSolPairWlLo}{0.566}
\newcommand{\freshSolPairWlHi}{0.823}
\newcommand{\freshOursPairWnsLo}{0.325}
\newcommand{\freshOursPairWnsHi}{0.611}
\newcommand{\freshOursPairWlLo}{0.329}
\newcommand{\freshOursPairWlHi}{0.609}
\newcommand{\freshDesignAsapethmacLo}{$-$0.070}
\newcommand{\freshDesignAsapethmacHi}{+0.111}
\newcommand{\freshDesignAsapethmacReal}{0.287\xspace}
\newcommand{\freshDesignAsapethmacBlank}{0.268\xspace}
\newcommand{\freshDesignsPos}{6\xspace}
\newcommand{\freshDesignsExcl}{2\xspace}
\newcommand{\freshNDesigns}{6\xspace}

We ask three questions: does tool supervision teach reading on unseen designs (\cref{sec:exp:main}), which parts of
the recipe carry the gain (\cref{sec:exp:ablation}), and does it extend to judging how a layout will end (\cref{sec:exp:judging})?

\subsection{Setup}
\label{sec:exp:setup}
\begin{table}[t]
  \centering
  \small
  \caption{\textbf{Question families.} Answers come from the EDA tool; chance: random answers. Train / development / test: 149 / 67 / 105 layouts of 15 / 6 / 13 designs (counted per PDK).}
  \label{tab:setup}
  \setlength{\tabcolsep}{3.5pt}
  \fittable{%
  \begin{tabular}{@{}llllc@{}}
    \toprule
    Family & Question (short) & Tool & Metric & Chance \\
    \midrule
    \multicolumn{5}{@{}l}{\textit{Geometry}} \\
    \fdense   & top-3 densest tiles            & OpenDB  & hits/3   & 0.04 \\
    \fwire    & top-3 tiles by wire            & OpenDB  & hits/3   & 0.05 \\
    \multicolumn{5}{@{}l}{\textit{Timing}} \\
    \fslack   & top-3 worst-slack tiles        & OpenSTA & hits/3   & 0.07 \\
    \fpath    & tiles on worst path            & OpenSTA & Jaccard  & 0.04 \\
    \multicolumn{5}{@{}l}{\textit{Pairwise (same design)}} \\
    \fpairwl  & lower wirelength, A/B          & ORFS    & 0/1      & 0.50 \\
    \fpairwns & worse WNS, A/B                & OpenSTA & 0/1      & 0.49 \\
    \bottomrule
  \end{tabular}}
\end{table}
\begin{table*}[t]
  \centering
  \footnotesize
  \renewcommand{\arraystretch}{0.95}
  \caption{\textbf{Results on the test set of \extNDesigns{} design--PDK combinations held out from training} (\extNQ{} questions; question-weighted mean, higher is better). ``New'': the \extNDesignsNew{} designs that no earlier experiment used (\extNQNew{} questions). Green: gain over the same model zero-shot. GPT scores allow final-message recovery (\cref{sec:supp:test13}).\extHostedShownNote}
  \label{tab:main}
  \setlength{\tabcolsep}{5pt}
  \begin{tabular}{@{}ll cc cc cc cc@{}}
    \toprule
    & & \multicolumn{2}{c}{Geometry} & \multicolumn{2}{c}{Timing} & \multicolumn{2}{c}{Pairwise} & & \\
    \cmidrule(lr){3-4}\cmidrule(lr){5-6}\cmidrule(lr){7-8}
    Model & Size & \fdense & \fwire & \fslack & \fpath & \fpairwl & \fpairwns & Avg. & New \\
    \midrule
    \groupheader{10}{Trivial baselines}
    Constant prior (center tiles, always-A) & -- & 0.11 & 0.26 & 0.17 & 0.13 & 0.50 & 0.50 & 0.28 & 0.28 \\
    Pixel heuristic (lit-pixel count) & -- & 0.43 & 0.66 & 0.13 & 0.10 & 0.52 & 0.56 & 0.40 & 0.38 \\
    \groupheader{10}{Hosted frontier models (zero-shot, image only; GPT at low reasoning effort, others at default settings)}
    GPT-6.1-terra & closed & 0.39 & 0.56 & 0.14 & 0.13 & 0.89 & 0.52 & 0.44 & 0.42 \\
    GPT-6.1-sol & closed & 0.43 & 0.61 & 0.18 & 0.16 & 0.80 & 0.54 & 0.45 & 0.44 \\
    GPT-6-sol & closed & 0.32 & 0.52 & 0.15 & 0.12 & 0.83 & 0.53 & 0.41 & 0.40 \\
    GPT-6-luna & closed & 0.15 & 0.36 & 0.18 & 0.09 & 0.64 & 0.51 & 0.32 & 0.32 \\
    Gemini-4-argon & closed & 0.34 & 0.49 & 0.13 & 0.11 & 0.78 & 0.45 & 0.38 & 0.37 \\
    GLM-5.3-flash & 320B & 0.15 & 0.32 & 0.13 & 0.09 & 0.78 & 0.48 & 0.32 & 0.33 \\
    MiniMax-M3.1-flash & 428B & 0.16 & 0.36 & 0.13 & 0.09 & 0.72 & 0.46 & 0.32 & 0.30 \\
    MiMo-V2.6-pro & 1.0T & 0.15 & 0.29 & 0.11 & 0.09 & 0.73 & 0.50 & 0.31 & 0.33 \\
    Qwen3-VL-plus & closed & 0.11 & 0.28 & 0.17 & 0.11 & 0.69 & 0.50 & 0.31 & 0.32 \\
    DeepSeek-V4.1-flash & 552B & 0.12 & 0.29 & 0.14 & 0.10 & 0.72 & 0.45 & 0.30 & 0.32 \\
    Grok-4.7 & closed & 0.14 & 0.21 & 0.08 & 0.09 & 0.72 & 0.57 & 0.30 & 0.31 \\
    Kimi-K3.1-pro & 2.8T & 0.19 & 0.25 & 0.05 & 0.06 & 0.77 & 0.48 & 0.30 & 0.31 \\
    \groupheader{10}{Open VLMs (zero-shot)}
    Qwen3-VL & 4B & 0.09 & 0.25 & 0.16 & 0.08 & 0.57 & 0.51 & 0.27 & 0.29 \\
    Qwen3-VL & 8B & 0.03 & 0.21 & 0.10 & 0.08 & 0.56 & 0.57 & 0.26 & 0.27 \\
    Gemma 3 & 4B & 0.04 & 0.11 & 0.10 & 0.08 & 0.50 & 0.42 & 0.21 & 0.22 \\
    \groupheader{10}{Ours (trained with tool-computed answers)}
    \rowcolor{oursrow} \method (Qwen3-VL) & 4B & 0.25 & 0.56 & 0.16 & 0.12 & 0.81 & 0.48 & 0.39 \gaincell{0.12} & 0.41 \\
    \rowcolor{oursrow} \method (Gemma 3) & 4B & 0.15 & 0.35 & 0.11 & 0.11 & 0.68 & 0.49 & 0.31 \gaincell{0.11} & 0.31 \\
    \rowcolor{oursrow} \method (Qwen3-VL, 18 text layers frozen) & 8B & 0.16 & 0.43 & 0.15 & 0.13 & 0.70 & 0.63 & 0.36 \gaincell{0.10} & 0.36 \\
    \groupheader{10}{\method with other numbers of tool-labelled layouts (Qwen3-VL 4B; the rows above use 149)}
    40 layouts (27\%) & 4B & 0.19 & 0.42 & 0.12 & 0.11 & 0.54 & 0.55 & 0.32 \gaincell{0.05} & 0.32 \\
    74 layouts (50\%) & 4B & 0.27 & 0.53 & 0.11 & 0.11 & 0.69 & 0.53 & 0.37 \gaincell{0.10} & 0.39 \\
    806 layouts (5.4$\times$) & 4B & 0.40 & 0.63 & 0.16 & 0.13 & 0.80 & 0.50 & 0.44 \gaincell{0.16} & 0.46 \\
    \bottomrule
  \end{tabular}
\end{table*}

\paragraph{Evaluation protocol.}
The reading test set covers ten circuits held out from fine-tuning. They form \extNDesigns{} design--PDK combinations with \extNQ{} questions.
The prespecified primary subset contains \extNQNew{} questions on 60 layouts from seven new combinations, including ethmac on a different PDK.
The pooled analysis adds \extNQOld{} questions from the earlier six combinations (45 layouts). Of these, 180 single-image questions are unchanged and 88 pairs were redrawn at a common scale.
We fixed the 149-layout configuration before evaluating the combined set. Earlier scores were available for the six combinations, and we reused GPT scores for the unchanged questions (\cref{sec:supp:test13}).
A \emph{development set} of 394 questions on four of these circuits was used to choose the training configuration, so
scores on it carry selection bias. For GPT models we report scores with final-message recovery in \cref{tab:main} and the planned strict file scores in \cref{sec:supp:test13}. We report both the primary subset and the pooled set. Unqualified means refer to the pooled set. All models share the same questions and scoring rule (\cref{eq:reward}) across models. Input and response protocols are detailed in the supplement. We report paired score differences and 95\% bootstrap intervals over questions for the main reading comparisons (\cref{tab:supp:intervals}).

\paragraph{Baselines.}
\emph{Trivial priors}: random answers, a constant answer (center tiles D4/D5/E4, or always ``A''), and a pixel
heuristic that picks the tiles (or the image) with the most lit pixels. \emph{Open models zero-shot}:
Qwen3-VL-4B/8B~\cite{bai2025qwen3vl} and Gemma~3 4B, greedy decoding. \emph{Blank-image control}: the trained model
on a white canvas. \emph{Hosted models}: four GPT tiers and \extHostedNWord{} models of other vendors, each given
only the image(s) and the question (November 2026; settings in the supplementary material).

\newcommand{\expNumbersLoaded}{}
\newcommand{\expPctJpeg}{82\%\xspace}
\newcommand{\expTrainRows}{3{,}473\xspace}
\newcommand{\expAblRows}{1{,}507\xspace}
\newcommand{\expLrThree}{$10^{-6}$\xspace}
\newcommand{\expStepThree}{300\xspace}
\newcommand{\expLrFour}{$10^{-5}$\xspace}
\newcommand{\expStepFour}{150\xspace}
\newcommand{\expPlannedFour}{300\xspace}
\newcommand{\expLrFive}{$3{\cdot}10^{-6}$\xspace}
\newcommand{\expStepNosft}{300\xspace}
\newcommand{\expPlannedNosft}{434\xspace}
\newcommand{\expOursAvg}{0.357\xspace}
\newcommand{\expZsFourAvg}{0.250\xspace}
\newcommand{\expZsEightAvg}{0.257\xspace}
\newcommand{\expGrpoExactMinusStart}{+0.011\xspace}
\newcommand{\expGrpoExactMinusStartLo}{$-$0.005}
\newcommand{\expGrpoExactMinusStartHi}{+0.026}
\newcommand{\expGrpoTwoMinusStart}{$-$0.005\xspace}
\newcommand{\expGrpoAvg}{0.343\xspace}
\newcommand{\expGrpoStartAvg}{0.343\xspace}
\newcommand{\expGrpoMinusStart}{$-$0.001\xspace}
\newcommand{\expGrpoMinusStartLo}{$-$0.020}
\newcommand{\expGrpoMinusStartHi}{+0.019}
\newcommand{\expGrpoFourAvg}{0.339\xspace}
\newcommand{\expGrpoFiveAvg}{0.333\xspace}
\newcommand{\expGrpoTwoAvg}{0.336\xspace}
\newcommand{\expGrpoExactAvg}{0.303\xspace}
\newcommand{\expGrpoNosftAvg}{0.252\xspace}
\newcommand{\expAllEightAvg}{0.341\xspace}
\newcommand{\expAesAvg}{0.275\xspace}
\newcommand{\expNoaugAvg}{0.289\xspace}
\newcommand{\expAugThreeAvg}{0.327\xspace}
\newcommand{\expStyleAvg}{0.343\xspace}
\newcommand{\expStyleMinusNoaug}{+0.054\xspace}
\newcommand{\expStyleMinusNoaugLo}{+0.027}
\newcommand{\expStyleMinusNoaugHi}{+0.080}
\newcommand{\expDfourMinusNoaug}{+0.037\xspace}
\newcommand{\expDfourMinusNoaugLo}{+0.005}
\newcommand{\expDfourMinusNoaugHi}{+0.069}
\newcommand{\expNoaugBlank}{0.229\xspace}
\newcommand{\expNoaugTrain}{0.542\xspace}
\newcommand{\expEpochOne}{0.343\xspace}
\newcommand{\expEpochTwo}{0.357\xspace}
\newcommand{\expEpochThree}{0.352\xspace}
\newcommand{\expEpochOneBlank}{0.273\xspace}
\newcommand{\expEpochTwoBlank}{0.223\xspace}
\newcommand{\expEpochThreeBlank}{0.224\xspace}
\newcommand{\expEpochOneTrain}{0.364\xspace}
\newcommand{\expEpochThreeTrain}{0.444\xspace}
\newcommand{\expSftOldAvg}{0.292\xspace}
\newcommand{\expEightBSftAvg}{0.337\xspace}
\newcommand{\expEightBBlank}{0.263\xspace}
\newcommand{\expEightBTrain}{0.358\xspace}
\newcommand{\expEightBStep}{434\xspace}
\newcommand{\expEightBPlanned}{434\xspace}
\newcommand{\expEightBFrozen}{18\xspace}
\newcommand{\expEightBRealMinusBlank}{+0.074\xspace}
\newcommand{\expEightBRealMinusBlankLo}{+0.026}
\newcommand{\expEightBRealMinusBlankHi}{+0.122}
\newcommand{\expOursMinusEightBLo}{$-$0.013}
\newcommand{\expOursMinusEightBHi}{+0.053}

\begin{figure*}[t]
  \centering
  \includegraphics[width=\linewidth]{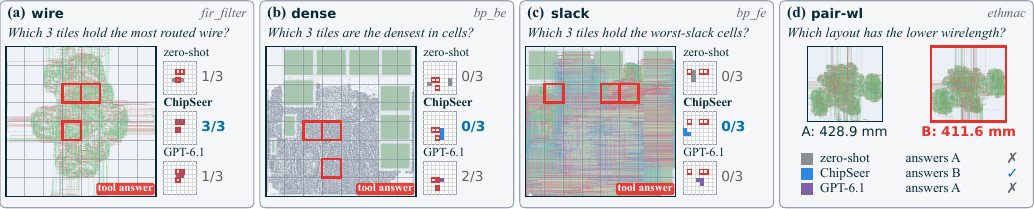}
  \caption{\textbf{Case study on designs unseen in training.} Red: the tool answer. Small maps: the tiles named by the zero-shot 4B model, by \method{} and by GPT-6.1-sol. (a) \fwire: only \method{} finds all three tiles. (b) \fdense: a failure of \method{}; GPT-6.1 finds two. (c) \fslack: all three miss. (d) \fpairwl: only \method{} picks the layout with less wire. Cases are chosen by score margin, one design each.}
  \label{fig:case}
\end{figure*}
\subsection{Main results}
\label{sec:exp:main}

\paragraph{Fine-tuning improves mean scores on held-out designs.}
On the seven new design--PDK combinations, the 4B model improves from \extZsNew{} to \extOursNew{} (paired difference \extOursMinusZsNew{}, 95\% interval [\extOursMinusZsNewLo, \extOursMinusZsNewHi]).
Across all \extNQ{} questions the mean rises from \extZsAll{} to \extOursAll{} (\cref{tab:main}). The trained model outscores its zero-shot version on \extDesignsWon{} of \extNDesigns{} designs (\cref{tab:perdesign}). Zero-shot, the two 4B models
are at or below the constant answer (\extConstAll). The same recipe lifts Gemma~3 from \extZsGemmaAll{} to
\extGemmaAll{}.

\paragraph{Sensitivity to visual input.}
On a white canvas the trained model scores \extBlankAll{} (Gemma~3: \extGemmaBlankAll{}), below its score with
layouts (\extOursAll) and below the constant prior, suggesting that the model uses visual information.

\paragraph{Training-set size and optimization budget.}
The engine generates labels without manual annotation, so we vary how many layouts it covers
(\cref{tab:main}, bottom). With approximately matched training budgets, 40, 74 and all 149 training layouts give
\extFracQuarterAll{}, \extFracHalfAll{} and \extOursAll{}. Adding 657 further layouts of the training designs, finished flows
run for \cref{sec:exp:judging} and labelled by the same engine, raises the test average to \extBigAll{}
(\extBigMinusOurs{} over the reported configuration; \extBigNew{} on the
new designs): above the pixel heuristic (\extPixelAll{}) and ahead of the zero-shot model on all \extBigDesignsWon{}
designs; Gemma~3 moves from \extGemmaAll{} to \extGemmaBigAll{} and the 8B model from \extEightAll{} to
\extEightBigAll{}. The 806-layout run uses more optimization steps and the extra layouts have only the original render style. This comparison therefore does not isolate the effect of layout count.

\paragraph{The largest gains are on geometry and wirelength comparison.}
Training adds \extGainWire{} on \fwire, \extGainDense{} on \fdense and \extGainPairWl{} on \fpairwl,
where the trained model answers \extOursPairWl{} of the pairs correctly. A lit-pixel count with no training averages
\extPixelAll: it is ahead on \fdense and \fwire (with 806 layouts the model reaches \extBigDense{} and \extBigWire{}
there) and behind on \fpairwl. The timing tasks differ. On \fpath the gain is \extGainPath{} (95\% interval [\extGainPathLo, \extGainPathHi]), although the resulting score is only \extOursPath{}. On \fslack and \fpairwns the differences are \extGainSlack{} and \extGainPairWns{}, respectively. Both intervals include zero (\cref{tab:supp:intervals}).

\begin{table}[t]
  \centering
  \footnotesize
  \caption{\textbf{Per design} (question-weighted mean). $\dagger$: used by no earlier experiment; ZS: zero-shot; bold: higher of the two.}
  \label{tab:perdesign}
  \setlength{\tabcolsep}{3.2pt}
  \fittable{%
  \begin{tabular}{@{}llr c cc cc@{}}
    \toprule
    & & & & \multicolumn{2}{c}{Qwen3-VL 4B} & \multicolumn{2}{c}{Gemma 3 4B} \\
    \cmidrule(lr){5-6}\cmidrule(lr){7-8}
    PDK & Design & \#Q & Const. & ZS & \method & ZS & \method \\
    \midrule
    ASAP7 & ethmac & 65 & 0.18 & 0.20 & \textbf{0.35} & 0.15 & \textbf{0.27} \\
    ASAP7 & jpeg & 54 & 0.39 & 0.30 & \textbf{0.45} & 0.20 & \textbf{0.44} \\
    ASAP7 & uart & 35 & 0.21 & 0.19 & \textbf{0.50} & 0.27 & \textbf{0.33} \\
    NanGate45 & bp\_be$^\dagger$ & 29 & 0.26 & 0.16 & \textbf{0.37} & 0.17 & \textbf{0.20} \\
    NanGate45 & bp\_fe$^\dagger$ & 24 & 0.22 & 0.25 & \textbf{0.40} & 0.21 & \textbf{0.25} \\
    NanGate45 & jpeg & 36 & 0.38 & \textbf{0.33} & 0.30 & 0.20 & \textbf{0.32} \\
    NanGate45 & tinyRocket & 42 & 0.32 & 0.25 & \textbf{0.34} & 0.18 & \textbf{0.26} \\
    SKY130HD & ethmac$^\dagger$ & 78 & 0.24 & 0.28 & \textbf{0.38} & 0.18 & \textbf{0.34} \\
    SKY130HD & fir\_filter$^\dagger$ & 78 & 0.36 & 0.36 & \textbf{0.51} & 0.27 & \textbf{0.34} \\
    SKY130HD & jpeg & 36 & 0.24 & 0.23 & \textbf{0.32} & 0.19 & \textbf{0.27} \\
    SKY130HD & mac\_array$^\dagger$ & 78 & 0.29 & 0.32 & \textbf{0.42} & 0.24 & \textbf{0.32} \\
    SKY130HD & picorv32$^\dagger$ & 42 & 0.24 & 0.27 & \textbf{0.32} & 0.18 & \textbf{0.22} \\
    SKY130HD & sha256\_pipe$^\dagger$ & 29 & 0.21 & 0.26 & \textbf{0.39} & 0.22 & \textbf{0.37} \\
    \midrule
    \multicolumn{2}{@{}l}{All 13 designs} & 626 & 0.28 & 0.27 & \textbf{0.39} & 0.21 & \textbf{0.31} \\
    \bottomrule
  \end{tabular}}
\end{table}

\begin{figure*}[t]
  \centering
  \includegraphics[width=\linewidth]{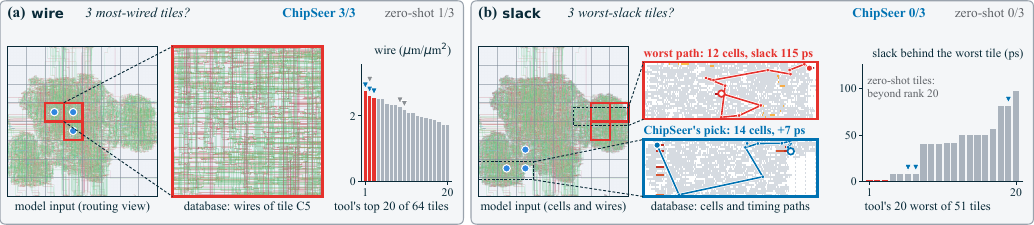}
  \caption{\textbf{What the layout database shows where the model points} (ethmac, SKY130HD; unseen design, chosen by rule). Red: the tool; blue: \method; grey marks: zero-shot. (a) \fwire: \method{} names the tool's top three tiles. (b) \fslack: two of its tiles hold a second critical path, \evidCaseGap\,ps behind the worst one on a \evidCaseClock\,ns clock; the top-3 score is 0/3.}
  \label{fig:evidence}
\end{figure*}

\paragraph{What the cases and the database show.}
\newcommand{\caseCenToolSlack}{16}
\newcommand{\caseCenZsSlack}{64}
On \fwire and \fpairwl only the trained model is right (\cref{fig:case}a,d); its \fdense failure in (b) is a near miss,
on tiles adjacent to the tool's. \Cref{fig:evidence} opens one test checkpoint in the layout database.
On \fwire the three tiles the model names are the tool's top three of 64: the routed wire that decides the answer is
drawn in the pixels. On \fslack two of its tiles lie on a path \evidCaseGap\,ps behind the worst one on a
\evidCaseClock\,ns clock, and it scores zero; which path is worst is decided by the delays of \evidCaseCellsWorst{} and
\evidCaseCellsSecond{} cells, which no pixel shows. The test set agrees: over its \evidNSlack{} \fslack questions the
worst path crosses a median of \evidSpan{} tiles, and the three densest tiles would score
\evidDenseRule, against \extOursSlack{} for the trained model. The zero-shot model favors the center. It
puts \caseCenZsSlack\% of its \fslack tiles on the new designs in the central $2{\times}2$ block, the tool \caseCenToolSlack\%.

\paragraph{Comparison with hosted models.}
\extAllHostedNWord{} hosted models of \extHostedVendorsWord{} vendors average \extAllHostedMin{} to \extAllHostedMax{} (\cref{tab:main}). None of the \extHostedNWord{}
non-GPT models, Gemini-4-argon included (\extArgonAll), scores above the reported configuration, which is
behind the strongest, GPT-6.1-sol (\extOursMinusSol). With 806 layouts, the 4B model scores \extBigAll{} compared with \extSolAll{} for GPT-6.1-sol. The paired difference is \extBigMinusSol{} (95\% bootstrap interval [\extBigMinusSolLo, \extBigMinusSolHi]). The interval includes zero and does not establish equivalence. GPT-6.1-sol leads on \fdense
(\extSolDense{} vs.\ \extBigDense{}), and on \fslack{} no model clearly beats the constant prior (at most \extHostedSlackMax{}).

\subsection{Ablations}
\label{sec:exp:ablation}
\begin{table}[t]
  \centering
  \footnotesize
  \caption{\textbf{Ablations} (4B, development set; family-group averages; shaded: earlier reported setting; $a/b$: partial, step $a$ of $b$; Fresh: average on the fresh test set, for the checkpoints evaluated there).}
  \label{tab:ablation}
  \setlength{\tabcolsep}{2.2pt}
  \begin{tabular}{@{}cl ccccc@{}}
    \toprule
    & Setting & Geom. & Timing & Pair. & Avg. & Fresh \\
    \midrule
    \multirow{3}{*}{(a)} & None & 0.28 & 0.11 & 0.49 & 0.29 & 0.27 \\
     & D4 flips and rotations & 0.33 & 0.18 & 0.48 & 0.33 & 0.31 \\
     & \cellcolor{oursrow}D4 + 8 render styles & \cellcolor{oursrow}0.37 & \cellcolor{oursrow}0.18 & \cellcolor{oursrow}0.49 & \cellcolor{oursrow}0.34 & \cellcolor{oursrow}0.31 \\
    \midrule
    \multirow{3}{*}{(b)} & Epoch 1 & 0.37 & 0.18 & 0.49 & 0.34 & 0.31 \\
     & \cellcolor{oursrow}Epoch 2 & \cellcolor{oursrow}0.38 & \cellcolor{oursrow}0.19 & \cellcolor{oursrow}0.52 & \cellcolor{oursrow}0.36 & \cellcolor{oursrow}0.34 \\
     & Epoch 3 & 0.36 & 0.17 & 0.54 & 0.35 & 0.33 \\
    \midrule
    \multirow{2}{*}{(c)} & aes only & 0.18 & 0.07 & 0.59 & 0.27 & -- \\
     & \cellcolor{oursrow}All 8 training designs & \cellcolor{oursrow}0.29 & \cellcolor{oursrow}0.14 & \cellcolor{oursrow}0.61 & \cellcolor{oursrow}0.34 & \cellcolor{oursrow}-- \\
    \bottomrule
  \end{tabular}
\end{table}

\paragraph{Label-preserving augmentation raises the score at equal training steps.}
\Cref{tab:ablation}(a) trains the same number of optimizer steps. On the development set the model averages \expNoaugAvg without
augmentation, \expAugThreeAvg with D4 flips and rotations and \expStyleAvg with D4 and eight render styles. The fresh test set
agrees: \freshNoaugAvg, \freshAugThreeAvg and \freshStyleOneAvg. The combination gains \freshStyleMinusNoaug{}. The intervals for adding D4 alone and for adding styles on top of D4 both include zero.

\paragraph{Drawing a pair at one physical scale makes die size visible.}
A renderer fits every die to the frame, which hides its size. The reported configuration draws both layouts of a pair at the same micrometres per pixel. Against the same recipe
with frame-fitted pairs it gains \extOursMinusBaseAll{} on the test set,
with \fpairwl rising from \extBasePairWl{} to \extOursPairWl.

\paragraph{Design diversity, epochs and reinforcement learning.}
At the same \expAblRows training rows, data from the eight training designs averages \expAllEightAvg and from aes
alone \expAesAvg (\cref{tab:ablation}(c)). A third epoch raises the training-subset score, not the test score, and
the ranked-reward GRPO comparison showed no clear gain over the SFT starting point on the development set.

\subsection{Comparing placements by final slack}
\label{sec:exp:judging}

We also ask which of two placements will yield better final slack. We run both candidates through the remaining stages to label each pair.

\paragraph{Setup.}
We sample placement settings for each design, run every
placement to the end of the flow, and ask which of two placements of one design ends with the better final worst
slack. A perturbation that should change nothing moves the final slack by \decNoiseRelLo--\decNoiseRelHi\% of its
magnitude, so we filter pairs by both relative and clock-period thresholds (\cref{sec:supp:judging}). Training uses \decTrainQ{} questions from
\decRunsOk{} finished flows; the test set has \decTestQ{} questions over \decTestPlacements{} placements of
\decTestDesigns{} designs absent from training, with the test questions frozen before scoring. The supplement distinguishes the initial comparisons from later additions. We fine-tune the same 4B model on four inputs: the settings alone, plus the placement-stage report, plus rendered
layouts of that stage, with or without the report. Differences are tested by resampling the designs.

\begin{table}[t]
  \centering
  \caption{\textbf{Judging which placement ends better} (\decTestQ{} questions, \decTestDesigns{} unseen designs; chance 0.5). Right / mislead.: placement-stage slack favors the better / worse run. (a)--(c): 3-seed means.}
  \label{tab:judging}
  \footnotesize
  \setlength{\tabcolsep}{4pt}
  \fittable{%
  \begin{tabular}{lccc}
    \toprule
    Decision rule or model input & all & right & mislead. \\
    \midrule
    Better placement-stage slack (needs placement) & \decTestWNS{} & 1.000 & 0.000 \\
    Logistic regression on settings      & \decTestLogregOpt{} & 0.787 & 0.501 \\
    Boosted trees on report numbers      & \decTestGBMRep{} & 0.812 & 0.224 \\
    \midrule
    (a) settings (before placement)      & \textbf{\decTestA} & \decTestARight{} & \textbf{\decTestAMis} \\
    (b) settings + report                & \decTestB{} & \decTestBRight{} & \decTestBMis{} \\
    (c) settings + report + layout       & \decTestC{} & \decTestCRight{} & \decTestCMis{} \\
    (d) settings + layout                & \decTestD{} & \decTestDRight{} & \decTestDMis{} \\
    (d) from the reading-trained model   & \decTestDP{} & 0.725 & 0.573 \\
    \bottomrule
  \end{tabular}}
\end{table}

\paragraph{Predicting final slack rankings from settings alone.}
Given only the two settings, the fine-tuned model is right on \decTestA{} of the test questions (\cref{tab:judging}),
close to the accuracy of running both placements and keeping the one with better placement slack
(\decTestWNS). Used to rank the candidates of a design before any placement is run, the model keeps the best one among its top
\decReplayKeepPct\% in \decReplayBestKept{} designs; discarding the rest loses \decReplayRegretA\% of the clock period
in final slack on average, against \decReplayRegretRandom\% for a random quarter and \decReplayRegretRule\% for the
slack rule.

\paragraph{Effect of placement reports and images.}
The estimated accuracy change after adding the placement report is \decTestGainBA{}. On the \decTestMisleadPct\% of questions where the report prefers the worse run its accuracy falls from
\decTestAMis{} to \decTestBMis. Adding layouts to the report changes accuracy by \decTestGainCB{} (\decTestC{} against \decTestB), and layouts without
the report are worse than the settings alone (\decTestGainDA).
For the models trained with input (c), exchanging the two reports in the prompt changes \decSwapRepQwenC\% of the choices and
exchanging the layouts \decSwapImgQwenC\%: the report moves the choice more than the picture does (Gemma~3 agrees; supplementary material).

\paragraph{Implication.}
In this experiment, placement settings alone were informative about final slack. The lower accuracy with reports and the swap results suggest that reliance on intermediate slack can hurt decisions when placement and final rankings disagree.
\section{Conclusion}
\label{sec:conclusion}
We presented \method, which uses OpenROAD checkpoints to pair layout images with tool-derived answers.
Fine-tuning improved the 4B model's ability to locate dense and heavily wired regions and to compare wirelengths.
A simple pixel count remained competitive on the localization tasks.
The timing results were less consistent, and the placement study found little benefit from adding images to reports on held-out designs.
Our evaluation covers a single open-source flow and three technology platforms. Whether these gains transfer to other flows or industrial layouts remains open.
\section*{LLM Usage Statement}
We used Claude Code, OpenAI Codex, and Cursor to assist with writing under the authors' direction; the
authors made the research decisions, checked the outputs, and take full responsibility for the paper.
The experiments also involve LLMs: the models listed in \cref{tab:main} are evaluated or fine-tuned as part of the study.
Task labels come from EDA tool outputs, and a deterministic scorer computes the rewards.
{
    \small
    \bibliographystyle{ieeenat_fullname}
    \bibliography{references}
}

\providecommand{\mcref}[1]{\cref{#1}}
\clearpage
\renewcommand{\theHsection}{S.\arabic{section}}
\renewcommand{\theHtable}{S.\arabic{table}}
\renewcommand{\theHfigure}{S.\arabic{figure}}
\onecolumn
\renewcommand{\thesection}{S\arabic{section}}
\renewcommand{\thetable}{S\arabic{table}}
\renewcommand{\thefigure}{S\arabic{figure}}
\renewcommand{\thesubsection}{\thesection.\arabic{subsection}}
\setcounter{section}{0}\setcounter{table}{0}\setcounter{figure}{0}
\newcommand{\promptbox}[2]{\begin{promptboxenv}{#1}\footnotesize\ttfamily\raggedright #2\end{promptboxenv}}

\begin{center}
  {\Large\textbf{ChipSeer: Bringing Visual Intelligence to Chip Physical Design}}\\[0.5em]
  {\large Supplementary Material}
\end{center}

\section*{Outline}
\label{sec:supp:outline}
In this supplementary material, we provide:
\begin{itemize}[leftmargin=1.4em,itemsep=2pt,topsep=3pt]
  \item \textbf{Data engine} (\cref{sec:supp:engine,sec:supp:audit}): designs, PDKs and flow variants; the snapshot and
  hash procedure; the exact tool queries; rendering layers; the eight render styles and the D4 label remapping; tie
  handling; and the audit of the data. \emph{Extends \mcref{sec:engine} of the paper.}
  \item \textbf{Prompts and training} (\cref{sec:supp:prompts,sec:supp:hparams}): the verbatim prompt and answer format
  of every question family, and the hyper-parameters, hardware and wall-clock of every run. \emph{Extends \mcref{sec:method}.}
  \item \textbf{The 13-design test set} (\cref{sec:supp:test13}): its composition and freeze record, the data-scaling
  rows, and how the hosted models were run. \emph{Extends \mcref{sec:exp:setup,sec:exp:main}.}
  \item \textbf{The judging study} (\cref{sec:supp:judging,sec:supp:stagepanels}): executions and label rule, what was
  fixed in advance, per-design results, the input-swap diagnostic, and the stage panels shown to the model.
  \emph{Extends \mcref{sec:exp:judging}.}
  \item \textbf{Development-set and earlier fresh-set results} (\cref{sec:supp:fresh6,sec:supp:results,sec:supp:controls}):
  per-family and per-design tables with intervals; blank-image, duplicate and selection-bias controls; proprietary
  tiers, ablation details and case studies on the six-design set. \emph{Extends \mcref{sec:exp:main,sec:exp:ablation}.}
  \item \textbf{Qualitative examples and additional figures} (\cref{sec:supp:qualitative,sec:supp:moved}), including
  the GRPO objective.
  \item \textbf{Release, licenses and responsible use} (\cref{sec:supp:release}).
\end{itemize}
Tables and figures in this document carry the prefix S. ``Fresh test set'' denotes the earlier six-design set (268 questions) on which the
proprietary models and the ablations were first run; ``the test set'' is the 13-design set of the paper
(\cref{sec:supp:test13}). The question set is the evaluation protocol of the paper, not a stand-alone dataset contribution.

\paragraph{How to read this document.}
The paper can be read without it, and each section below starts by saying which part of the paper it supports.
\Cref{sec:supp:engine,sec:supp:audit,sec:supp:prompts,sec:supp:hparams} are for a reader who wants to re-implement the
data engine and the training. \Cref{sec:supp:test13,sec:supp:judging,sec:supp:stagepanels} document the two experiments
of the paper, the 13-design test set and the judging study.
\Cref{sec:supp:fresh6,sec:supp:results,sec:supp:controls} report the two earlier question sets, the development set on
which the configuration was chosen and the six-design fresh test set, together with the controls run on them.
\Cref{sec:supp:qualitative,sec:supp:moved,sec:supp:release} hold examples, further figures and the release statement.

\section{Data engine details}
\label{sec:supp:engine}

This section gives everything needed to re-implement the tool-grounded data engine of \mcref{sec:engine} of the paper.
It covers, in turn, where the checkpoints come from (\cref{sec:supp:engine:ckpts}), what the tool is asked
(\cref{sec:supp:engine:queries}), how the images are drawn (\cref{sec:supp:engine:render}), how the training images
are re-rendered without changing the answer (\cref{sec:supp:engine:style}), and how ties and missing values are
handled (\cref{sec:supp:engine:ties}).

\subsection{Checkpoints, variants and snapshot}
\label{sec:supp:engine:ckpts}
\paragraph{Designs and PDKs.}
Version 1 of the data contains 216 routed checkpoints produced by OpenROAD-flow-scripts on 12 designs and three open
PDKs (\cref{tab:supp:data}). The split is by design: the eight designs aes, dynamic\_node, gcd, ibex, mock-alu, mock-cpu,
riscv32i and swerv form the training pool (149 layouts) and the four designs jpeg, ethmac, tinyRocket and uart are held out (they form the development set)
(67 layouts). Variants of a design (flow settings such as placement density and core utilization, plus settings found
by flow-tuning runs) are always on the same side of the split, so a question about a held-out design never appears
in training, even with another flow setting.

\begin{table}[h]
  \centering\small
  \caption{\textbf{Designs, PDKs and variants} (checkpoint data version 1). ``Default'': variants named \texttt{base}, \texttt{default} or \texttt{*orfs\_default*} (the ORFS reference configuration). ``Die side'': the longer die edge. WNS: setup slack of the worst path over the layouts of a design (OpenSTA, routed parasitics). Duplicates: \cref{sec:supp:audit}.}
  \label{tab:supp:data}
  \fittable{\begin{tabular}{@{}llrrrrrr@{}}
\toprule
Design & PDK & Layouts & Default & Std.\ cells (min--max) & Die side ($\mu$m) & WNS range (ns) & Dup.\ extra\\
\midrule
\multicolumn{8}{@{}l}{\textit{Training designs}}\\
aes & asap7 & 33 & 2 & 17,316--17,823 & 62--86 & $[-0.060,\ -0.032]$ & 1\\
aes & nangate45 & 2 & 2 & 16,871--16,971 & 251--251 & $[-0.091,\ -0.085]$ & 0\\
aes & sky130hd & 25 & 2 & 17,397--22,509 & 605--854 & $[-1.138,\ 0.280]$ & 1\\
dynamic\_node & nangate45 & 3 & 1 & 12,289--12,609 & 221--282 & $[-0.210,\ -0.198]$ & 0\\
gcd & asap7 & 6 & 4 & 500--759 & 16--16 & $[-0.069,\ -0.047]$ & 0\\
gcd & nangate45 & 5 & 3 & 636--662 & 34--40 & $[-0.055,\ -0.046]$ & 0\\
gcd & sky130hd & 12 & 8 & 426--607 & 75--121 & $[-1.920,\ -0.940]$ & 0\\
ibex & asap7 & 20 & 2 & 21,170--21,608 & 74--88 & $[-0.099,\ -0.054]$ & 3\\
ibex & nangate45 & 4 & 2 & 17,102--17,369 & 221--270 & $[-0.144,\ -0.104]$ & 1\\
ibex & sky130hd & 24 & 2 & 19,723--22,081 & 526--679 & $[-1.126,\ -0.434]$ & 2\\
mock-alu & asap7 & 4 & 1 & 13,226--13,522 & 53--64 & $[-0.521,\ -0.507]$ & 0\\
mock-cpu & asap7 & 6 & 1 & 40,528--41,200 & 117--150 & $[-0.098,\ -0.085]$ & 0\\
riscv32i & asap7 & 1 & 1 & 11,071--11,071 & 90--90 & $[-0.046,\ -0.046]$ & 0\\
riscv32i & sky130hd & 2 & 1 & 7,164--7,681 & 372--421 & $[-1.052,\ -1.030]$ & 0\\
swerv & nangate45 & 2 & 1 & 95,463--96,294 & 635--731 & $[-0.287,\ -0.274]$ & 0\\
\multicolumn{8}{@{}l}{\textit{Development-set designs (held out of training)}}\\
ethmac & asap7 & 5 & 1 & 62,264--63,421 & 126--162 & $[-0.151,\ -0.137]$ & 0\\
jpeg & asap7 & 25 & 2 & 56,412--57,778 & 120--160 & $[-0.160,\ 0.057]$ & 3\\
jpeg & nangate45 & 3 & 1 & 63,290--64,140 & 406--508 & $[-0.040,\ -0.002]$ & 0\\
jpeg & sky130hd & 26 & 2 & 51,238--59,709 & 861--1165 & $[-0.506,\ -0.128]$ & 2\\
tinyRocket & nangate45 & 4 & 1 & 30,110--30,717 & 499--499 & $[-0.173,\ -0.099]$ & 0\\
uart & asap7 & 4 & 1 & 757--759 & 17--17 & $[-0.019,\ -0.014]$ & 0\\
\midrule
\multicolumn{2}{@{}l}{Total: 216 layouts} & 216 & & & & & 13\\
\bottomrule
\end{tabular}
}
\end{table}

\paragraph{Snapshot and hash procedure.}
Every input is copied into the project before use, and the build reads only the copy. For each checkpoint we copy
\texttt{6\_final.odb}, \texttt{6\_final.sdc}, \texttt{6\_final.spef}, \texttt{clock\_period.txt} and the flow reports \texttt{6\_report.json}, \texttt{5\_2\_route.json}, plus the liberty files of the platform (asap7: RVT FF corner, as in the flow; nangate45: typical; sky130hd: \texttt{tt\_025C\_1v80}) and any design-specific libraries, resolved once from the flow configuration. The tool computes a SHA-256 hash of every source before
and after the copy and refuses to continue if they differ, and records (source path, copy path, size, hash) in a
snapshot manifest (1{,}356 file records for the 216 checkpoints plus the shared libraries). The per-checkpoint
provenance file \texttt{meta.json} stores the hashes of the inputs the labels were extracted from, the OpenROAD version
(v2.0-21737), the liberty list and the build time. Nothing is computed from the original location, so a later change of
those files cannot alter the labels of this version.

\subsection{Exact tool queries}
\label{sec:supp:engine:queries}
\mcref{sec:engine:families} of the paper names the quantity behind each question family; the box below states how
the tool computes it.
All queries run inside OpenROAD's Python interpreter, reading the snapshot with OpenDB and timing with OpenSTA on the
routed SPEF. The eight tiles per side are equal divisions of the die, and $tile(x,y)=(\min(7,\lfloor (x-x_0)/t_w \rfloor),\min(7,\lfloor (y-y_0)/t_h \rfloor))$
with tile width $t_w$ and height $t_h$ in micrometers.

\begin{tcolorbox}[enhanced, colback=promptback, colframe=promptframe, boxrule=.4pt, arc=1pt, left=4pt, right=4pt, top=1pt, bottom=1pt,
  title={Tool queries behind the six question families (pseudo-code of the engine)}, fonttitle=\footnotesize\bfseries, coltitle=black, colbacktitle=promptback, titlerule=.3pt]
\footnotesize
\begin{verbatim}
# dense: standard-cell area density of every tile (OpenDB)
for inst in block.getInsts():      # skip filler / tap / endcap / non-core masters, unplaced cells
    bbox = inst.getBBox(); (cx, cy) = center(bbox) in um
    area[tile(cx, cy)] += bbox area in um^2       # the cell is charged to the tile of its center
dense[t] = area[t] / (tile_w * tile_h)

# wire: routed wire length per unit area of every tile, per routing layer (OpenDB wire decoder)
for net in block.getNets():        # skip POWER and GROUND nets, skip unrouted nets
    for straight wire segment (a, b, layer) from dbWireDecoder(net.getWire()):
        L = |ax - bx| + |ay - by| in um;  n = ceil(L / (0.25 * min(tile_w, tile_h)))
        for each of the n pieces of length L/n with midpoint m:  wire[layer][tile(m)] += L/n
wire_density[t] = sum over routing layers of wire[layer][t] / (tile_w * tile_h)

# slack: worst setup slack per tile (OpenSTA with the routed SPEF)
for inst in placed standard cells:
    pins = signal pins of inst that are not POWER/GROUND and whose net is not of signal type CLOCK
    s = min over pins of min(sta.pinSlack(pin, rise, max), sta.pinSlack(pin, fall, max))   # in ns
    worst[tile(center of inst)] = min(worst[...], s)      # clock-net pins are excluded (see below)
# path: the worst setup path, data part only
report = sta.report_checks(path_delay=max, group_path_count=20, endpoint_path_count=1, format=json)
paths sorted globally by slack; p = paths[0]         # paths[0] is the WNS path over all path groups
keep the pins of p from the launching register (or input port) onward
path tiles = sorted set of tile(x, y) of those pins

# pair-wl, pair-wns: verbatim flow signoff metrics of each checkpoint
wirelength = 6_report.json: detailedroute__route__wirelength                          # um
wns        = 6_report.json: finish__timing__setup__ws  (asap7 flows report ps; converted to ns)
\end{verbatim}
\end{tcolorbox}

We exclude clock-net pins to focus on data-path slack. Across 216 checkpoints the largest relative difference between decoded and reported wirelength was 0.04\% (\cref{sec:supp:audit:acceptance}).

\subsection{Rendering layers and colors}
\label{sec:supp:engine:render}
Images are produced by the OpenROAD GUI renderer in headless mode (Qt offscreen platform, \texttt{save\_image}) at a
width of 1024 pixels; the area of the image is exactly the die. The three views differ only in which display items
are enabled:
\begin{itemize}[leftmargin=*,itemsep=1pt,topsep=2pt]
  \item Common to all views, turned off: fill cells, well taps, end caps, power and ground nets, special routing
  (segments and vias), the scale bar, instance names and rulers.
  \item \texttt{all} (\fslack, \fpath, \fpairwns): standard cells and signal routing.
  \item \texttt{place} (\fdense): all standard cell classes on (combinational, sequential, buffers and inverters, clock tree,
  tie cells); routing segments and vias off.
  \item \texttt{route} (\fwire, \fpairwl): routing segments and vias on; all instance classes and macros off.
\end{itemize}
Colors are the OpenROAD GUI defaults: a black background, gray cell outlines (for example RGB (160,160,164) for most
standard cells) and one fixed color per routing layer (for example RGB (35,213,251), (222,34,96) and (188,243,80) in the
asap7 renders); we do not recolor the evaluation images. Dies are drawn at their true aspect ratio, so the saved image is
1024$\times$1024 for 203 of the 216 checkpoints, and 1023$\times$1023 (5), 1023$\times$1027 (2), 1024$\times$1152 (1),
1024$\times$1203 (4) and 1024$\times$1498 (1) for the others; tiles are equal divisions of the die, so non-square dies
have non-square tiles. The grid (\texttt{build\_tasks.py}, \texttt{grid\_image}) pastes the image into a 28-pixel white
margin, giving 1080-pixel-wide images for square dies, and draws 1-pixel white tile lines and bold letters A--H (left to
right) and digits 1--8 (bottom to top) in the margin. Pairwise questions show two images without a grid, because they
never refer to a tile. At 32 pixels per visual token a gridded 1080$\times$1080 image is about 1.1k visual tokens.

\subsection{Eight render styles and D4 label remapping}
\label{sec:supp:engine:style}
\begin{figure*}[t]
  \centering
  \includegraphics[width=\linewidth]{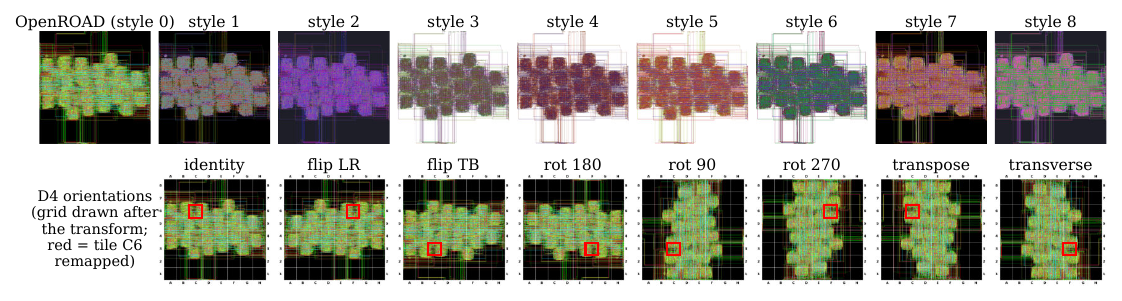}
  \caption{\textbf{Augmentation of one training layout} (sky130hd aes). Top: the original OpenROAD render (style 0) and the eight rasterized styles of \cref{tab:supp:styles}. Bottom: the eight D4 orientations of the original render; the grid is drawn after the transform so tile names stay upright, and the highlighted tile moves according to the remapping of \cref{tab:supp:d4}.}
  \label{fig:supp:augmentation}
\end{figure*}

This subsection gives the details of the label-preserving re-rendering of \mcref{sec:method:aug}: the render styles
change the pixels and keep the answer, and the D4 orientations move the answer tiles together with the image.
\paragraph{Render styles (training images only).}
Evaluation images always use the default OpenROAD render above. For training, a separate rasterizer re-draws each layout
from the exact geometry in OpenDB: the extractor (\texttt{extract\_geom.tcl}) writes the die box, a kind for every
non-physical cell (sequential, combinational, buffer or inverter, macro) with its bounding box, and for every routing layer
the rectangles of its wires (center line expanded by half the layer width); \texttt{compose\_style.py} then
rasterizes the three views with style parameters that are a deterministic function of the style index $n$
(\texttt{random.Random(1000+n)}; \cref{tab:supp:styles}). A style fixes the background, one of three cell modes
(filled, outlined, or filled with an outline), per-kind or monochrome cell colors (random hue, saturation and value within
a light or dark band chosen from the background), opacities, line width, and one color per routing layer, always in
bottom-up layer order. The cell density rendered from the rasterized cell maps matched the tool's density labels (correlation 0.9995), which confirms that the restyled images keep the geometry. Because the label is a function of the checkpoint only, it is unchanged by construction.
\Cref{fig:supp:augmentation} shows one training layout in all styles and the eight orientations.

\begin{table}[h]
  \centering\small
  \caption{\textbf{The eight render styles} of the training rasterizer, plus style 0 (the original OpenROAD render). The last column
  counts the images in the style8 training data (each pairwise row contains two images).}
  \label{tab:supp:styles}
  \fittable{\begin{tabular}{@{}clcccccr@{}}
\toprule
$n$ & Background (RGB) & Cell mode & Cell colors & Cell $\alpha$ & Wire $\alpha$ & Line (px) & Images\\
\midrule
0 & OpenROAD GUI (black) & GUI default & GUI default & -- & -- & -- & 1,553\\
1 & (0,\allowbreak 0,\allowbreak 0) & fill & per kind & 0.95 & 0.56 & 1 & 1,499\\
2 & (30,\allowbreak 30,\allowbreak 40) & outline & per kind & 0.71 & 0.59 & 1 & 1,495\\
3 & (255,\allowbreak 255,\allowbreak 255) & fill & per kind & 0.63 & 0.61 & 1 & 1,542\\
4 & (255,\allowbreak 255,\allowbreak 255) & fill & monochrome & 0.53 & 0.61 & 1 & 1,408\\
5 & (255,\allowbreak 255,\allowbreak 255) & fill & monochrome & 0.64 & 0.67 & 1 & 1,510\\
6 & (255,\allowbreak 255,\allowbreak 255) & fill & monochrome & 0.47 & 1.00 & 1 & 1,436\\
7 & (0,\allowbreak 0,\allowbreak 0) & fill & per kind & 0.52 & 0.95 & 1 & 1,384\\
8 & (30,\allowbreak 30,\allowbreak 40) & fill & per kind & 0.57 & 0.99 & 1 & 1,412\\
\bottomrule
\end{tabular}
}
\end{table}

\paragraph{D4 orientation and label remapping.}
\Cref{tab:supp:d4} lists the eight dihedral transforms of the square and the matching maps of tile indices. The image is
transformed first and the grid is drawn after, so that the tile names remain upright and in place, as in the evaluation
images. Each base training row is expanded into three rows with three distinct transforms (sampled without replacement);
each new row also draws one style index uniformly from $\{0,\ldots,8\}$ (0 keeps the original render) and uses the same
style and transform for both images of a pairwise row. Tile answers, the accepted set, and the tool rank table are all
remapped with the map of \cref{tab:supp:d4}. Pairwise answers are unchanged. The maps were tested: \texttt{check\_maps}
paints a tile of a blank image, applies the image operation, and asserts that the coordinate map lands on the painted
tile, for every transform and five test tiles.

\begin{table}[h]
  \centering\small
  \caption{\textbf{D4 transforms and tile remapping} with $i$ the column from the left and $j$ the row from the bottom
  on a $G{\times}G$ grid.}
  \label{tab:supp:d4}
  \begin{tabular}{@{}llc@{}}
    \toprule
    Name & Image operation (PIL) & $(i,j)\mapsto$ \\
    \midrule
    id & none & $(i,j)$ \\
    lr & \texttt{FLIP\_LEFT\_RIGHT} & $(G{-}1{-}i,j)$ \\
    tb & \texttt{FLIP\_TOP\_BOTTOM} & $(i,G{-}1{-}j)$ \\
    r180 & \texttt{ROTATE\_180} & $(G{-}1{-}i,G{-}1{-}j)$ \\
    r90 & \texttt{ROTATE\_90} (counter-clockwise) & $(G{-}1{-}j,i)$ \\
    r270 & \texttt{ROTATE\_270} & $(j,G{-}1{-}i)$ \\
    tp & \texttt{TRANSPOSE} & $(G{-}1{-}j,G{-}1{-}i)$ \\
    tv & \texttt{TRANSVERSE} & $(j,i)$ \\
    \bottomrule
  \end{tabular}
\end{table}

\paragraph{Training data.} \Cref{tab:supp:trainmix} gives the composition of the training set. The base set (3{,}473
rows from the 149 training layouts) contains, per layout, five 8$\times$8 and 4$\times$4 grid variants of each
of the three top-$k$ tile families and two grid variants of \fpath, plus the pairs of each (PDK, design) group.
Pairs are drawn from the same candidates as in the development set (Sec.~\ref{sec:supp:engine:ties}) up to at most 150 per (PDK, design) group; the true answer alternates between A and B. The style8 and D4 sets each have 10{,}419 rows, three orientations per
base row. \texttt{v1\_abl} holds the two 1{,}507-row subsets of the diversity ablation: 1{,}507 rows drawn only from
aes (60 layouts) and 1{,}507 rows drawn from all eight training designs.

\begin{table}[h]
  \centering\small
  \caption{\textbf{Training set composition}: rows per family, grid and $k$ in the base set, and in the augmented sets
  (three orientations per base row).}
  \label{tab:supp:trainmix}
  \begin{tabular}{@{}lccrr@{}}
\toprule
Family & Grid & $k$ & \#Rows v1 (base) & \#Rows style8/D4\\
\midrule
\fdense & 8 & 1 & 149 & 447\\
\fdense & 8 & 3 & 149 & 447\\
\fdense & 8 & 5 & 149 & 447\\
\fdense & 4 & 1 & 149 & 447\\
\fdense & 4 & 3 & 149 & 447\\
\fwire & 8 & 1 & 149 & 447\\
\fwire & 8 & 3 & 149 & 447\\
\fwire & 8 & 5 & 149 & 447\\
\fwire & 4 & 1 & 149 & 447\\
\fwire & 4 & 3 & 149 & 447\\
\fslack & 8 & 1 & 149 & 447\\
\fslack & 8 & 3 & 149 & 447\\
\fslack & 8 & 5 & 149 & 447\\
\fslack & 4 & 1 & 149 & 447\\
\fslack & 4 & 3 & 149 & 447\\
\fpath & 8 & all & 149 & 447\\
\fpath & 4 & all & 149 & 447\\
\fpairwl & -- & -- & 372 & 1116\\
\fpairwns & -- & -- & 568 & 1704\\
\midrule
\multicolumn{3}{@{}l}{Total} & 3473 & 10419\\
\bottomrule
\end{tabular}
\end{table}

\subsection{Ties and missing values}
\label{sec:supp:engine:ties}
A tool value becomes a scored answer through a few fixed rules, listed here: what happens when tiles have equal
values, how a model answer is parsed, what happens when a tile has no value, and which pairs of layouts form a question.
\begin{itemize}[leftmargin=*,itemsep=1pt,topsep=2pt]
  \item \textbf{Ties (top-$k$ families).} The accepted set contains every tile whose value is at least as extreme as the $k$-th
  ranked tile, up to a tolerance of $10^{-12}$ (\texttt{topk\_gt}). A predicted tile scores if it is in this set. Ties occur
  almost only for \fslack, where several tiles can hold cells of the same critical path: 42 of the 201 development top-$k$
  questions have more than three accepted tiles.
  \item \textbf{Ranking for the dense reward.} Tiles are sorted by the tool value (ties broken by the deterministic order of the
  sort); the rank is the 1-based position in that order.
  \item \textbf{Parsing.} A model answer scores on the first three distinct tile names (\fdense, \fwire, \fslack) or on all
  distinct tile names (\fpath) that it contains, matched by the regular expression \verb|"[A-Ha-h][1-8]"|, or on the first
  \verb|"choice"| value. Unparsable answers score 0. There is no penalty for extra text.
  \item \textbf{Missing tool values.} Tiles without any cell having a data pin slack have no \fslack value (1{,}780 of the
  13{,}824 tiles of the 216 layouts, typically empty corners) and are not ranked; a question can never have such a tile as
  its answer. Unplaced instances are ignored. The timing report is parsed as JSON; a parse failure would be written as
  \texttt{NA} with the reason and the layout would be excluded rather than estimated; this occurred for 0 of 216 layouts. The
  SPEF from the routed design exists for all 216 checkpoints, so the placement-based parasitics estimate implemented as a
  fallback was never used.
  \item \textbf{Pairs.} Two layouts of the same design and PDK form a candidate pair if their flow metric differs by at
  least 3\% (wirelength) or 15\% (WNS), relative to the larger magnitude. This explains the absence of \fpairwns questions
  for asap7 ethmac (\cref{tab:supp:questions}), whose five layouts differ by at most 9\% in WNS. From the candidates,
  questions are sampled per (PDK, design) group with one question per group member at most, in random order with a fixed
  seed, and the true answer alternates between A and B across questions of a family.
\end{itemize}

\section{Data audit}
\label{sec:supp:audit}

\Cref{sec:supp:engine} described how the data is produced; this section audits the result: what the first version of
the data contains, where layouts repeat, what we left out on purpose, and the checks that every task passed.
It concerns the 216 layouts of that version, whose held-out part is the 394-question development set; the 13-design
test set of the paper is described in \cref{sec:supp:test13}.

\paragraph{Population.} The 216 layouts come from 12 designs on three PDKs (\cref{tab:supp:data}). The development set has
394 questions (\cref{tab:supp:questions}): 67 questions of each tile family (one per layout), and 66 and 60 pairwise
questions, whose counts vary per design (Sec.~\ref{sec:supp:engine:ties}). The design mix is uneven: jpeg contributes
324 of the 394 questions (150 from asap7, 156 from sky130hd, 18 from nangate45), so we report per-design numbers
(\cref{sec:supp:results:design}).

\begin{table}[h]
  \centering\small
  \caption{\textbf{Development-set questions} per design and family.}
  \label{tab:supp:questions}
  \begin{tabular}{@{}lrrrrrrr@{}}
\toprule
Development design & \fdense & \fwire & \fslack & \fpath & \fpairwl & \fpairwns & Total\\
\midrule
asap7\_ethmac & 5 & 5 & 5 & 5 & 5 & 0 & 25\\
asap7\_jpeg & 25 & 25 & 25 & 25 & 25 & 25 & 150\\
asap7\_uart & 4 & 4 & 4 & 4 & 3 & 2 & 21\\
nangate45\_jpeg & 3 & 3 & 3 & 3 & 3 & 3 & 18\\
nangate45\_tinyRocket & 4 & 4 & 4 & 4 & 4 & 4 & 24\\
sky130hd\_jpeg & 26 & 26 & 26 & 26 & 26 & 26 & 156\\
\midrule
Total & 67 & 67 & 67 & 67 & 66 & 60 & 394\\
\bottomrule
\end{tabular}
\end{table}

\paragraph{Duplicates.}
At collection time, we hash the database file of every candidate checkpoint and keep one copy of each byte-identical
file, which removed 198 reference runs that different projects had produced from the same flow settings. After the
build we also compare the checkpoints by content: for each layout we hash the complete worst-path report (20 worst paths)
and the bytes of the rendered images. This audit finds 9 content groups with 13 extra samples among the 216 layouts
(\cref{tab:supp:data}), although their database files and SPEF files differ byte-wise (only metadata differs, not
the content). Every group lies inside one (PDK, design), so none of these detected duplicates crossed the split. Seven
development-set layouts are members of a group, and five of them are extra copies under the convention that the first sorted
member is the original; the training pool has 15 members and 8 extra copies. We report this rather than silently
removing it: 32 of the 394 development questions touch an extra copy (5 for each tile family, 7 for \fpairwl and 5 for \fpairwns; 44 questions if any member of a group is counted instead of only the extra copies). We quantify the effect on the scores in
\cref{sec:supp:controls:dups}.

\paragraph{Deliberate exclusions.}
The following are excluded on purpose.
\begin{itemize}[leftmargin=*,itemsep=1pt,topsep=2pt]
  \item \textbf{Other technologies and flows.} Only 2D checkpoints from the OpenROAD flow on asap7, nangate45 and sky130hd are used.
  Trees that hold 3D-IC or ECO experiments (and their intermediate checkpoints) are not part of this data, and no commercial
  place-and-route data is used.
  \item \textbf{Checkpoints without complete inputs.} A checkpoint needs its routed database, constraints and the flow's
  report; none of the 216 lacked them, and no checkpoint failed extraction.
  \item \textbf{Quantities outside the six families.} Hold timing, power, DRC markers and congestion maps are not asked about.
  \item \textbf{Geometry outside the questions.} Filler, tap and end-cap cells, the power grid and clock-net pin slacks are removed
  from the views and from the labels as described in \cref{sec:supp:engine:render,sec:supp:engine:queries}.
  \item \textbf{Small sizes of the development set.} Designs ethmac, uart and tinyRocket have 5, 4 and 4 layouts and yield only
  25, 21 and 24 questions each, so per-design results for them are noisy and are not used to claim a win or loss.
\end{itemize}

\paragraph{Acceptance checks of the tasks.}
\label{sec:supp:audit:acceptance}
The development task set passes the following checks. The oracle run of check 2 preceded the first model run on this set.
\begin{enumerate}[leftmargin=*,itemsep=1pt,topsep=2pt]
  \item \textbf{Labels match the flow.} On all 216 checkpoints, the slack of the first extracted path agrees with the flow's reported
  setup WNS (largest absolute difference 0.46\,ps) and the decoded wirelength agrees with the flow's reported wirelength (largest
  relative difference 0.04\%).
  \item \textbf{Scorer soundness.} Submitting the hidden answer scores 1.0 on all 394 tasks through the same
  verifier (the scoring function is the same code for every model).
  \item \textbf{Tile names in the prompts.} A scan of all 394 prompts finds no tile name other than A1 and H8 (the
  grid description), and the answer-format example uses placeholders (\cref{sec:supp:prompts:artifact}).
  \item \textbf{Balanced pairs.} The pairwise families have exact A/B balance (33/33 on \fpairwl and 30/30 on \fpairwns).
  \item \textbf{Trivial priors documented.} Random answers, a constant center answer and a lit-pixel heuristic are scored with
  the same scorer and reported in \cref{tab:supp:perfamily}.
  \item \textbf{Provenance.} Every question stores the sample identifiers that produced it, each answer file has the hidden
  ground truth under \texttt{tests/}, and the frontier-model runs finished with no harness error (394 of 394 trials per run).
\end{enumerate}

\section{Prompts and answer formats}
\label{sec:supp:prompts}

The paper describes the six question families in words (\mcref{sec:engine:families}). This section gives the exact
text that every model receives, explains how the same question is posed to the open and the proprietary models, and
reports one flaw of an early prompt that we found and removed (\cref{sec:supp:prompts:artifact}).

\paragraph{Verbatim evaluation prompts.}
Every model receives the same image and question text, listed verbatim below for each family. Training rows use the
same wording, except that the 4$\times$4 grid and top-1 or top-5 variants replace the corresponding phrases (``An
8x8 grid'' to ``A 4x4 grid'', ``Which 3 tiles'' to ``Which $k$ tile(s)'', and the matching answer format). The answer
is requested as a single JSON object, and the placeholders avoid real tile names (\cref{sec:supp:prompts:artifact}).

\promptbox{\fdense (image-only prompt, as sent to the VLMs; 1 image)}{%
You are looking at a rendered physical layout (place-and-route result) of a digital chip, produced by OpenROAD. Image: the image shows the whole die, standard cells only (routing hidden). An 8x8 grid is drawn over it: columns A-H from left to right, rows 1-8 from bottom to top, so the bottom-left tile is A1 and the top-right tile is H8.\par\medskip Which 3 tiles have the highest standard-cell area density (fraction of the tile area covered by placed standard cells)? Answer with `\{"tiles": ["<tile>", "<tile>", "<tile>"]\}` where each <tile> is a tile name such as the ones defined above (exactly 3 distinct tiles, most likely first).\par\medskip Respond with only the JSON object, nothing else.
}
\promptbox{\fwire (image-only prompt, as sent to the VLMs; 1 image)}{%
You are looking at a rendered physical layout (place-and-route result) of a digital chip, produced by OpenROAD. Image: the image shows the whole die, signal wires only (cells hidden); each colour is one metal layer. An 8x8 grid is drawn over it: columns A-H from left to right, rows 1-8 from bottom to top, so the bottom-left tile is A1 and the top-right tile is H8.\par\medskip Which 3 tiles contain the most routed signal wire length per unit area (summed over all metal layers)? Answer with `\{"tiles": ["<tile>", "<tile>", "<tile>"]\}` where each <tile> is a tile name such as the ones defined above (exactly 3 distinct tiles, most likely first).\par\medskip Respond with only the JSON object, nothing else.
}
\promptbox{\fslack (image-only prompt, as sent to the VLMs; 1 image)}{%
You are looking at a rendered physical layout (place-and-route result) of a digital chip, produced by OpenROAD. Image: the image shows the whole die, standard cells and signal wires together. An 8x8 grid is drawn over it: columns A-H from left to right, rows 1-8 from bottom to top, so the bottom-left tile is A1 and the top-right tile is H8.\par\medskip Static timing analysis was run on this design. Which 3 tiles contain the cells with the worst (most negative) setup slack, i.e. where are the timing-critical cells? Answer with `\{"tiles": ["<tile>", "<tile>", "<tile>"]\}` where each <tile> is a tile name such as the ones defined above (exactly 3 distinct tiles, most likely first).\par\medskip Respond with only the JSON object, nothing else.
}
\promptbox{\fpath (image-only prompt, as sent to the VLMs; 1 image)}{%
You are looking at a rendered physical layout (place-and-route result) of a digital chip, produced by OpenROAD. Image: the image shows the whole die, standard cells and signal wires together. An 8x8 grid is drawn over it: columns A-H from left to right, rows 1-8 from bottom to top, so the bottom-left tile is A1 and the top-right tile is H8.\par\medskip Static timing analysis was run on this design. Consider the single worst setup timing path (from its launching register or input port to its capturing register or output port). List every tile this path passes through (tiles containing at least one cell of the path). Answer with `\{"tiles": ["<tile>", "<tile>", ...]\}` (as many tiles as the path touches).\par\medskip Respond with only the JSON object, nothing else.
}
\promptbox{\fpairwl (image-only prompt, as sent to the VLMs; 2 images)}{%
You are looking at a rendered physical layout (place-and-route result) of a digital chip, produced by OpenROAD. Images: the first image (A) and the second image (B) are two different place-and-route results of the SAME design (same netlist, same technology, different tool settings), both drawn at the same scale convention: signal wires only (cells hidden); each colour is one metal layer.\par\medskip Which of the two has the LOWER total routed wirelength? Answer with `\{"choice": "<letter>"\}` where <letter> is A or B.\par\medskip Respond with only the JSON object, nothing else.
}
\promptbox{\fpairwns (image-only prompt, as sent to the VLMs; 2 images)}{%
You are looking at a rendered physical layout (place-and-route result) of a digital chip, produced by OpenROAD. Images: the first image (A) and the second image (B) are two different place-and-route results of the SAME design (same netlist, same technology, different tool settings), both drawn at the same scale convention: standard cells and signal wires together.\par\medskip Static timing analysis was run on both with the same clock. Which of the two has the WORSE (more negative) worst setup slack (WNS)? Answer with `\{"choice": "<letter>"\}` where <letter> is A or B.\par\medskip Respond with only the JSON object, nothing else.
}
\promptbox{Frontier-model answer protocol, image-only track (appended to the same question; the agent has a sandbox with the images and no interpreter)}{Answer by LOOKING at the image(s) yourself (open them with your image-viewing tool). Do not write or run programs that read or analyse the image files. There is no other information about the design in the container. Do not ask questions; nobody will answer. Always write the answer file, even if you are unsure.}
\promptbox{Frontier-model answer protocol, tool track (gray row of \cref{tab:dev}; python3 with Pillow and numpy available in the sandbox)}{You may inspect the image(s) in any way you like with the tools in this container (python3 with Pillow and numpy is installed). There is no other information about the design in the container. Do not ask questions; nobody will answer. Always write the answer file, even if you are unsure.}

\paragraph{Prompt construction.}
Each question is first written as a task with the file-based protocol of the frontier-model harness (the task
instruction, the sandbox, and a verifier under \texttt{tests/} that scores \texttt{/work/submit/answer.json}), and the
VLM prompt is derived from that instruction by replacing the file protocol with ``Respond with only the JSON object'' (\texttt{export\_vlm\_eval.py}), so
that the two tracks ask the same question. The GPT runs use low reasoning effort and one trial per question. Other hosted models receive the VLM prompt and images in a single request (\cref{sec:supp:test13}).

\subsection{The prompt artifact we found and fixed}
\label{sec:supp:prompts:artifact}
Our first pilot prompt (35 tasks) showed an answer format with real tile names: \texttt{\{"tiles": ["C5", "D5", "E4"]\}}.
Those three tiles lie near the die center, and the \fslack tool answer often does too. On that pilot, a constant answer equal
to the format example scored 0.444 on \fslack (and 0.20 on \fpath), and always answering A scored 0.6 on \fpairwl (5 questions) because the
pilot's true answers were not balanced. Zero-shot Qwen3-VL-4B and 8B simply copied the example, which gave them an average of
0.290 and 0.334 on the pilot, a meaningless number. We replaced the example with placeholders
(\texttt{"<tile>"}, \texttt{"<letter>"}) as shown above, and made the pairwise answers alternate exactly between A and B.
After the fix the constant answer D4, D5, E4 has an expected \fslack score of 0.263 over the 143 samples of that pilot data, and
0.244 on the development set of this paper (\cref{tab:supp:perfamily}); the check above that no answer tile appears in any prompt is part of the acceptance checks.

\section{Training hyper-parameters}
\label{sec:supp:hparams}

This section lists the settings behind every trained run of the paper and of this document, so that a run can be
repeated, and then reports the GRPO runs, which the paper treats as an optional stage (\mcref{sec:method:grpo}).

Training ran with ms-swift 4.6.0 (SFT and GRPO), torch 2.9.0, transformers 4.57.6 and vLLM 0.11.2 for the GRPO
rollouts, on NVIDIA A800 cards with 80\,GB of memory, shared with other users. The values below come from the job scripts and from the arguments logged by each training run.

\paragraph{Supervised fine-tuning.}
Base model Qwen3-VL-4B-Instruct, 4.44B parameters (all trainable), bf16 weights, gradient checkpointing. SFT trains every parameter including the vision
encoder and the vision-to-text aligner (\texttt{freeze\_vit false}, \texttt{freeze\_aligner false}). Learning rate $10^{-5}$, cosine schedule with 5\% linear warmup, weight decay 0.1, gradient clipping 1.0, maximum sequence length 4096 tokens, seed
42; per-device batch size 2. \texttt{MAX\_PIXELS} is set to 1{,}254{,}400 (1120$^2$), so a 1080$\times$1080 gridded image is
not downscaled. Sequences per optimizer step are the number of GPUs times the batch size times the accumulation
steps, and are 24 for the main style8+D4 line and 32 for the first runs on the base data and the 1{,}507-row subsets.

\paragraph{GRPO.}
$G{=}8$ samples per prompt, temperature 1.0, nucleus and top-$k$ sampling off, at most 160 completion tokens, $\epsilon{=}0.2$
clipping, no KL penalty ($\beta{=}0$), reward function ``dense'' or ``exact'' plus the format term with weights 1.0 and 0.2, and a learning rate of $10^{-6}$
unless noted in \cref{tab:supp:hparams}. A batch of 64 sequences (8 prompts times 8 samples) is accumulated per optimizer step with a per-device batch of 2. The rollouts use vLLM in colocate mode on the same GPUs (a fixed 8\,GB KV-cache), and the vision encoder is trained; the vision-to-text aligner stays frozen, so that 97.5\% of the 4.44B parameters are trainable in GRPO. Each run starts from the SFT checkpoint named in \cref{tab:supp:hparams}, or from the zero-shot weights in the ablation without SFT.

\paragraph{8B model.}
The 8B training run on the style8+D4 data uses the same settings, but full training of the 8.77B model did not fit in the memory of the 80\,GB cards at batch size 2 or 1 (out-of-memory errors in the training jobs, in the Adam state and gradients). We therefore froze the text layers 0--17 of 36 (\texttt{freeze\_parameters\_regex}
\verb|model\.language_model\.layers\.([0-9]|\verb+|+\verb|1[0-7])\.|), keeping the vision encoder trainable (5.29B of the 8.77B parameters trainable, 60.4\%), with 4 GPUs at 24 sequences per step. Results are reported in (\cref{sec:supp:results}).
After a storage-quota interruption the run was resumed from step 217 and completed at step \expEightBStep of \expEightBPlanned. It averages \expEightBSftAvg on the development questions (zero-shot 8B: \expZsEightAvg; ours 4B: \expOursAvg, with the 4B minus 8B interval $[$\expOursMinusEightBLo, \expOursMinusEightBHi$]$). Its blank-image score is \expEightBBlank; the real-minus-blank difference \expEightBRealMinusBlank has an interval of $[$\expEightBRealMinusBlankLo, \expEightBRealMinusBlankHi$]$; and its training-subset score is \expEightBTrain. The 8B model differs from the 4B model in size, trainable layers (first \expEightBFrozen text layers frozen) and number of passes, so this comparison says nothing about model size.

\paragraph{Run list.}
\Cref{tab:supp:hparams} lists every trained run used in \cref{sec:supp:results,sec:supp:controls}. The GRPO runs at learning rates of $3\cdot10^{-6}$ and $10^{-5}$ were launched because the earlier GRPO runs at $10^{-6}$ show no training-reward trend.

\begin{table}[h]
  \centering\small
  \caption{\textbf{Hyper-parameters by run} (from the logged run arguments and job scripts). Bs$\times$acc.: per-device batch size times gradient-accumulation steps; Seq./step: cards$\times$bs$\times$acc. Time: training wall-clock in h:mm on shared GPUs ($^\dagger$: last logged time of a run stopped before its final step). 8B: see text.}
  \label{tab:supp:hparams}
  \fittable{\begin{tabular}{@{}llrrrrrrrl@{}}
\toprule
Run & Data & Rows & Steps & Cards & Bs$\times$acc. & Seq./step & LR & Time & Note\\
\midrule
SFT, base data & base & 3,473 & 327 & 4 & 2$\times$4 & 32 & 1e-05 & 1:55 & 3 ep.\ on the 3{,}473 base rows\\
SFT, aes only & 1 design (aes) & 1,507 & 144 & 2 & 2$\times$8 & 32 & 1e-05 & 1:14 & diversity ablation, 1{,}507 rows from aes\\
SFT, 8 designs & 8 designs & 1,507 & 144 & 1 & 2$\times$16 & 32 & 1e-05 & 1:45 & diversity ablation, 1{,}507 rows\\
SFT, style8+D4, ep.\ 1 & style8+D4 & 10,419 & 435 & 3 & 2$\times$4 & 24 & 1e-05 & 1:27 & from the zero-shot weights\\
SFT, D4, ep.\ 1 & D4 & 10,419 & 435 & 3 & 2$\times$4 & 24 & 1e-05 & 1:33 & from the zero-shot weights\\
SFT, style8+D4, ep.\ 2 & style8+D4 & 10,419 & 435 & 2 & 2$\times$6 & 24 & 1e-05 & 2:51 & continues ep.\ 1\\
SFT, style8+D4, ep.\ 3 & style8+D4 & 10,419 & 435 & 2 & 2$\times$6 & 24 & 1e-05 & 1:38$^\dagger$ & continues ep.\ 2; checkpoint at step 434 of 435\\
SFT, style8+D4, 8B & style8+D4 & 10,419 & 434 & 4 & 2$\times$3 & 24 & 1e-05 & 1:20$^\dagger$ & text layers 0--17 of 36 frozen (memory); stopped near step 430, only step 217 saved\\
GRPO exact & base & 3,473 & 434 & 4 & 2$\times$8 & 64 & 1e-06 & 3:21 & exact reward + format, from base SFT\\
GRPO dense (a) & D4 & 10,419 & 300 & 4 & 2$\times$8 & 64 & 1e-06 & 2:16 & dense reward + format, from 8-design SFT, D4 data\\
GRPO dense (b) & style8+D4 & 10,419 & 300 & 4 & 2$\times$8 & 64 & 1e-06 & 2:52 & dense reward + format, from style8 ep.\ 1\\
GRPO dense, lr $10^{-5}$ & style8+D4 & 10,419 & 300 & 4 & 2$\times$8 & 64 & 1e-05 & 1:30$^\dagger$ & learning-rate test; failed at about step 225 (only checkpoint 150 evaluated)\\
GRPO dense, lr $3{\cdot}10^{-6}$ & style8+D4 & 10,419 & 300 & 4 & 2$\times$8 & 64 & 3e-06 & 1:29$^\dagger$ & learning-rate test; failed at about step 205 (only checkpoint 150 evaluated)\\
GRPO no SFT & base & 3,473 & 434 & 2 & 2$\times$16 & 64 & 1e-06 & 5:25$^\dagger$ & start from zero-shot weights; stopped at step 400 of 434 (only step 300 evaluated)\\
\bottomrule
\end{tabular}
}
\end{table}

\paragraph{Training rewards.}
We computed the per-family training reward of every GRPO run from the rollouts logged every 5 steps.
At a learning rate of $10^{-6}$ the reward does not rise over 300 steps: the per-family values stay flat within the noise of the
batch composition (each logged step holds 64 rollouts of 8 prompts), consistent with the unchanged development-set scores of these runs.
\paragraph{GRPO results.} From the eight-style SFT at epoch 1 (\expGrpoStartAvg), GRPO with the ranked reward gives \expGrpoAvg at learning rate \expLrThree (step \expStepThree), a paired difference of \expGrpoMinusStart ($[$\expGrpoMinusStartLo, \expGrpoMinusStartHi$]$). The runs at learning rates \expLrFive and \expLrFour give \expGrpoFiveAvg and \expGrpoFourAvg; they stopped on a storage quota and are evaluated at step \expStepFour of \expPlannedFour, so learning rate and step count are confounded. The largest positive change over an SFT start is the exact-reward run from the \expTrainRows-row SFT (\expGrpoExactAvg against \expSftOldAvg; \expGrpoExactMinusStart, $[$\expGrpoExactMinusStartLo, \expGrpoExactMinusStartHi$]$), within noise. GRPO from the \expAblRows-row SFT gives \expGrpoTwoAvg (\expGrpoTwoMinusStart against its start), and GRPO without any SFT reaches \expGrpoNosftAvg, the level of the zero-shot model (\expZsFourAvg), evaluated at step \expStepNosft of \expPlannedNosft. The training reward was flat in the runs at \expLrThree. None of these runs supports a claim that GRPO helps on held-out designs.

\section{The 13-design test set and the data-scaling rows}
\label{sec:supp:test13}
The main results of the paper (\mcref{sec:exp:setup,sec:exp:main}) are on a test set of \extNDesigns{} designs unseen in
training. This section documents that set: what it contains and when it was frozen, how the data-scaling rows were
trained, the intervals behind the differences that the paper quotes as point values, and how the hosted models
were run.
\paragraph{Composition and freeze.}
The test set has two parts, both with the two layouts of a pair drawn at one physical scale. The new part has 358
questions on 60 routed layouts of seven designs (counted per PDK) that no earlier experiment used: bp\_be and bp\_fe
on NanGate45, and ethmac, fir\_filter, mac\_array, picorv32 and sha256\_pipe on SKY130HD. The old part has the 268
questions of the fresh test set (45 layouts, six designs); its 180 single-image questions are unchanged and its 88 pair
questions are redrawn at one scale. Images, questions and the reported configuration (Qwen3-VL-4B, two epochs on the
149 training layouts with D4 and eight render styles and one-scale pairs, chosen on the development set) were fixed
before evaluation on the combined set. The evaluation plan designated the seven new combinations as primary and the pooled mean as an additional summary. Some earlier results were already known for the other six combinations. The scaling rows, the second base model on the enlarged data, the 8B rows and the
hosted models were each written into the freeze record before they were scored.
\Cref{tab:supp:bigrows} gives the per-family scores of the two other base models trained on 806 layouts, whose averages the paper quotes.
\begin{table*}[t]
  \centering
  \footnotesize
  \caption{\textbf{The other base models trained on 806 layouts} (13-design test set; columns as in the main results table of the paper). The paper quotes the two averages; the rows of the same models zero-shot and on 149 layouts are repeated for reference.}
  \label{tab:supp:bigrows}
  \setlength{\tabcolsep}{5pt}
  \begin{tabular}{@{}ll cc cc cc cc@{}}
    \toprule
    & & \multicolumn{2}{c}{Geometry} & \multicolumn{2}{c}{Timing} & \multicolumn{2}{c}{Pairwise} & & \\
    \cmidrule(lr){3-4}\cmidrule(lr){5-6}\cmidrule(lr){7-8}
    Model & Size & \fdense & \fwire & \fslack & \fpath & \fpairwl & \fpairwns & Avg. & New \\
    \midrule
    Gemma 3, zero-shot & 4B & 0.04 & 0.11 & 0.10 & 0.08 & 0.50 & 0.42 & 0.21 & 0.22 \\
    Gemma 3, 149 layouts & 4B & 0.15 & 0.35 & 0.11 & 0.11 & 0.68 & 0.49 & 0.31 \gaincell{0.11} & 0.31 \\
    806 layouts, Gemma 3 & 4B & 0.27 & 0.46 & 0.08 & 0.09 & 0.68 & 0.48 & 0.34 \gaincell{0.13} & 0.34 \\
    \midrule
    Qwen3-VL, zero-shot & 8B & 0.03 & 0.21 & 0.10 & 0.08 & 0.56 & 0.57 & 0.26 & 0.27 \\
    Qwen3-VL, 149 layouts & 8B & 0.16 & 0.43 & 0.15 & 0.13 & 0.70 & 0.63 & 0.36 \gaincell{0.10} & 0.36 \\
    806 layouts, Qwen3-VL 8B & 8B & 0.33 & 0.55 & 0.12 & 0.14 & 0.80 & 0.55 & 0.42 \gaincell{0.16} & 0.43 \\
    \bottomrule
  \end{tabular}
\end{table*}

\paragraph{Data-scaling rows.}
The nominal 25\% and 50\% subsets contain 40 and 74 layouts (27\% and 50\% after per-design selection). We train on these subsets (fixed seed, 2{,}154
and 4{,}386 rows) for 10 and 5 epochs, to approximate the training budget of the 149-layout run. The enlarged
row adds 657 routed layouts of the training designs, at most 60 per design and PDK, taken from the flows that were run
for the judging study (\cref{sec:supp:judging}); none belongs to a held-out design. They contribute 15{,}136 rows with
D4 augmentation and one-scale pairs in the original render style, for 25{,}555 rows in total, trained for two epochs.

\begin{figure}[t]
  \centering
  \includegraphics[width=0.5\linewidth]{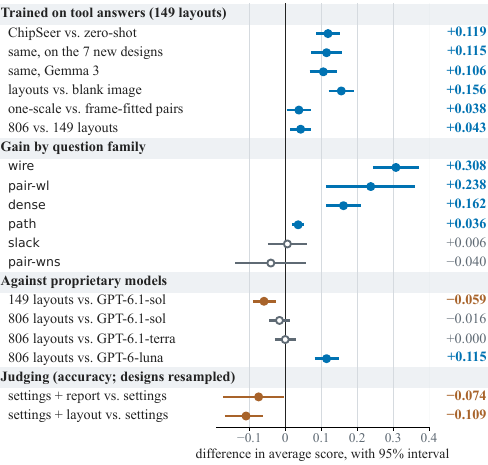}
  \caption{\textbf{The differences quoted in the paper, with their 95\% intervals} (the numbers of \cref{tab:supp:intervals}). Filled: the interval excludes zero; open: within noise. Reading rows resample the \extNQ{} test questions, judging rows the designs. Geometry and wirelength comparison are learned, \fslack and \fpairwns are not, and with 806 layouts the gap to GPT-6.1-sol closes.}
  \label{fig:intervals}
\end{figure}

\paragraph{Intervals.}
Question-level intervals describe variability over the sampled questions. Multiple questions can share a layout or circuit, so these intervals need not capture uncertainty across new circuits. \Cref{tab:supp:intervals} lists the 95\% interval of each of them and \cref{fig:intervals} draws them. The gains
that the paper calls ``within noise'' are the ones whose interval includes zero.
\begin{table}[t]
  \centering
  \footnotesize
  \caption{\textbf{Intervals of the differences quoted in the paper.} Reading: 95\% paired bootstrap over questions.
  Judging: 95\% bootstrap that resamples designs. ``Reported'': the configuration fixed before scoring (149 layouts).}
  \label{tab:supp:intervals}
  \setlength{\tabcolsep}{6pt}
  \begin{tabular}{@{}llc@{}}
    \toprule
    Set & Difference & Value [95\% interval] \\
    \midrule
    13-design test set & \method{} $-$ zero-shot, all designs & \extOursMinusZsAll{} [\extOursMinusZsAllLo, \extOursMinusZsAllHi] \\
     & \method{} $-$ zero-shot, the 7 new designs & \extOursMinusZsNew{} [\extOursMinusZsNewLo, \extOursMinusZsNewHi] \\
     & Gemma~3: trained $-$ zero-shot & \extGemmaMinusZsAll{} [\extGemmaMinusZsAllLo, \extGemmaMinusZsAllHi] \\
     & layouts $-$ blank image & \extOursMinusBlankAll{} [\extOursMinusBlankAllLo, \extOursMinusBlankAllHi] \\
     & 806 layouts $-$ reported & \extBigMinusOurs{} [\extBigMinusOursLo, \extBigMinusOursHi] \\
     & one-scale pairs $-$ frame-fitted pairs & \extOursMinusBaseAll{} [\extOursMinusBaseAllLo, \extOursMinusBaseAllHi] \\
    \midrule
    Gain per family & \fdense & \extGainDense{} [\extGainDenseLo, \extGainDenseHi] \\
    (reported $-$ zero-shot) & \fwire & \extGainWire{} [\extGainWireLo, \extGainWireHi] \\
     & \fpairwl & \extGainPairWl{} [\extGainPairWlLo, \extGainPairWlHi] \\
     & \fslack & \extGainSlack{} [\extGainSlackLo, \extGainSlackHi] \\
     & \fpath & \extGainPath{} [\extGainPathLo, \extGainPathHi] \\
     & \fpairwns & \extGainPairWns{} [\extGainPairWnsLo, \extGainPairWnsHi] \\
    \midrule
    Proprietary models & reported $-$ GPT-6.1-sol & \extOursMinusSol{} [\extOursMinusSolLo, \extOursMinusSolHi] \\
     & 806 layouts $-$ GPT-6.1-sol & \extBigMinusSol{} [\extBigMinusSolLo, \extBigMinusSolHi] \\
     & 806 layouts $-$ GPT-6.1-terra & \extBigMinusTerra{} [\extBigMinusTerraLo, \extBigMinusTerraHi] \\
     & 806 layouts $-$ GPT-6-luna & \extBigMinusLuna{} [\extBigMinusLunaLo, \extBigMinusLunaHi] \\
    \midrule
    Earlier six-design set & D4 + styles $-$ no augmentation & \freshStyleMinusNoaug{}[\freshStyleMinusNoaugLo, \freshStyleMinusNoaugHi] \\
     & D4 $-$ no augmentation & \freshDfourMinusNoaug{}[\freshDfourMinusNoaugLo, \freshDfourMinusNoaugHi] \\
     & D4 + styles $-$ D4 & \freshStyleMinusDfour{}[\freshStyleMinusDfourLo, \freshStyleMinusDfourHi] \\
    \midrule
    Judging & (b) settings + report $-$ (a) settings & \decTestGainBA{} [\decTestGainBALo, \decTestGainBAHi] \\
     & (c) + layout $-$ (b) & \decTestGainCB{} \\
     & (d) settings + layout $-$ (a) & \decTestGainDA{} [\decTestGainDALo, \decTestGainDAHi] \\
     & (d) from the reading-trained model $-$ (d) & \decTestGainDPD{} [\decTestGainDPDLo, \decTestGainDPDHi] \\
    \bottomrule
  \end{tabular}
\end{table}

\paragraph{GPT tiers on the test set.}
The four GPT tiers were run once each through the Codex agent at low reasoning effort, in a sandbox that holds only the
image(s) of the question and no interpreter, on 14 November 2026: the 358 questions of the new part and the 88 pair
questions of the old part, with the one-scale pair images. The 180 single-image questions of the old part are
byte-identical to the fresh test set, so their scores from the runs of 8--10 November are reused. The evaluation plan specified strict file scoring and a secondary final-message score. For consistency with the earlier set, \mcref{tab:main} uses the latter, recovering a parseable answer from the last message when the file is missing. Strict scoring assigns zero to a missing file and gives \extSolStrictAll{}, \extTerraStrictAll{}, \extSixSolStrictAll{} and
\extLunaStrictAll{} for GPT-6.1-sol, 6.1-terra, 6-sol and 6-luna, against \extSolAll{}, \extTerraAll{}, \extSixSolAll{}
and \extLunaAll{} in the paper.

\paragraph{Hosted models of other vendors.}
\extHostedNWordCap{} further models were run on 15 November 2026 through an OpenAI-compatible chat-completions gateway:
\extHostedList. Each model and its settings were written
into the freeze record before it was scored, and the rule for failed requests before any request was repeated. Each question is one request that carries the
same image file(s) and the same question text as for every other model; we send no system prompt and no tool and
keep the default settings of the model (a limit of 8{,}192 output tokens). The answer is the last JSON object of the
reply and is scored with the same function. A request that returned no answer, because the connection failed, the
reply was empty or the token limit was reached before any answer, was sent once more with a larger limit (16{,}384
tokens; 32{,}768 for the two models whose reasoning exhausted the first limit on most questions). If the content of
the second reply is empty and its reasoning field ends with a JSON object, that object is scored (26 answers of
DeepSeek-V4.1-flash); a question that still has no answer scores zero. This affected \extHostedReasked{} of the
\extHostedPairs{} (model, question) pairs, and \extHostedNoAnswer{} remained without an answer
(\cref{tab:supp:hosted} gives the count per model). A model was run only if its vendor documents image input and if,
through the same gateway, it reads a freshly drawn probe image (a random code and two coloured shapes) correctly. The
gateway chooses the upstream route of each request, which we cannot control: 88 replies of Grok-4.7 were billed about
1{,}000 more prompt tokens than the others for the same kind of question, but the billing data alone do not identify the cause. Five further candidates are not reported: two returned no usable replies on a
development-set check, one run was stopped before it finished, and two
returned answers although their vendors document them as text-only models, so the replies cannot be attributed to the
named model reading the image; the three averages that exist were below the reported configuration. The GPT tiers
were run differently (the Codex interface at low reasoning effort), as the group header of \mcref{tab:main} states. In the size
column of that table, ``closed'' marks a model whose weights are not released; otherwise it is the parameter count
stated for the released weights. \Cref{tab:supp:hosted} lists the differences to \method{} with their
intervals: the reported configuration scores above all \extHostedNWord{}, for \extHostedAheadWord{} of them with an
interval that excludes zero, and with 806 layouts it is ahead of all \extHostedNWord.
\begin{table}[t]
  \centering
  \footnotesize
  \caption{\textbf{Hosted models of other vendors against \method} (13-design test set). Differences are \method{} minus the model, with the 95\% paired bootstrap interval over questions. Size: released weights, or closed. ``No ans.'': questions without an answer after the second request (scored 0).}
  \label{tab:supp:hosted}
  \setlength{\tabcolsep}{4pt}
  \fittable{%
  \begin{tabular}{@{}ll ccc cc@{}}
    \toprule
    Model & Size & Avg. & New & No ans. & 149 layouts $-$ model & 806 layouts $-$ model \\
    \midrule
    Gemini-4-argon & closed & \extArgonAll{} & \extArgonNew{} & 0 & \extOursMinusArgon{} [\extOursMinusArgonLo, \extOursMinusArgonHi] & \extBigMinusArgon{} [\extBigMinusArgonLo, \extBigMinusArgonHi] \\
    GLM-5.3-flash & 320B & \extGlmFlashAll{} & \extGlmFlashNew{} & 6 & \extOursMinusGlmFlash{} [\extOursMinusGlmFlashLo, \extOursMinusGlmFlashHi] & \extBigMinusGlmFlash{} [\extBigMinusGlmFlashLo, \extBigMinusGlmFlashHi] \\
    MiniMax-M3.1-flash & 428B & \extMiniMaxAll{} & \extMiniMaxNew{} & 0 & \extOursMinusMiniMax{} [\extOursMinusMiniMaxLo, \extOursMinusMiniMaxHi] & \extBigMinusMiniMax{} [\extBigMinusMiniMaxLo, \extBigMinusMiniMaxHi] \\
    MiMo-V2.6-pro & 1.0T & \extMiMoAll{} & \extMiMoNew{} & 25 & \extOursMinusMiMo{} [\extOursMinusMiMoLo, \extOursMinusMiMoHi] & \extBigMinusMiMo{} [\extBigMinusMiMoLo, \extBigMinusMiMoHi] \\
    Qwen3-VL-plus & closed & \extQwenPlusAll{} & \extQwenPlusNew{} & 0 & \extOursMinusQwenPlus{} [\extOursMinusQwenPlusLo, \extOursMinusQwenPlusHi] & \extBigMinusQwenPlus{} [\extBigMinusQwenPlusLo, \extBigMinusQwenPlusHi] \\
    DeepSeek-V4.1-flash & 552B & \extDeepSeekFlashAll{} & \extDeepSeekFlashNew{} & 53 & \extOursMinusDeepSeekFlash{} [\extOursMinusDeepSeekFlashLo, \extOursMinusDeepSeekFlashHi] & \extBigMinusDeepSeekFlash{} [\extBigMinusDeepSeekFlashLo, \extBigMinusDeepSeekFlashHi] \\
    Grok-4.7 & closed & \extGrokAll{} & \extGrokNew{} & 2 & \extOursMinusGrok{} [\extOursMinusGrokLo, \extOursMinusGrokHi] & \extBigMinusGrok{} [\extBigMinusGrokLo, \extBigMinusGrokHi] \\
    Kimi-K3.1-pro & 2.8T & \extKimiAll{} & \extKimiNew{} & 0 & \extOursMinusKimi{} [\extOursMinusKimiLo, \extOursMinusKimiHi] & \extBigMinusKimi{} [\extBigMinusKimiLo, \extBigMinusKimiHi] \\
    \bottomrule
  \end{tabular}}
\end{table}

\section{Judging study: protocol and additional results}
\label{sec:supp:judging}
The previous section concerned reading a layout. \mcref{sec:exp:judging} of the paper asks a second question: can
the tool also teach a model to judge which of two placements ends better? This section gives the protocol behind
\mcref{tab:judging}, namely how the flows were executed and labelled and what was fixed before scoring, and then
three analyses that the paper only summarizes: results per design, an input-swap diagnostic and the ranking replay.
\paragraph{Executions and labels.}
For every design we sample placement settings (core utilization, placement density, cell padding, timing-driven
placement) and run each placement through clock-tree synthesis, routing and finishing with the default downstream
settings; 1{,}122 flows of the training designs and 252 of the held-out designs finished. A question shows two
placements of one design and asks which ends with the better final worst slack. Re-running a flow with a perturbation
that should not matter changes the final slack by 2--4\% of its magnitude, so a pair is kept only if the two final
slacks differ by at least 2\% of the clock period and by at least 10\% of the larger slack magnitude. Questions are
balanced so that each candidate position is correct half of the time. Inputs (c) and (d) show each candidate as a
four-view panel of the placement stage (\cref{sec:supp:stagepanels}).

\paragraph{What was fixed in advance.}
The test export (1{,}903 questions) was built after the last held-out flow finished and frozen before any model was
scored. The first record fixed the base model, the label rule, two epochs, the three inputs (a)--(c) with three seeds
and the comparison by bootstrap over the 13 designs; it also recorded that the development set did not show a stable
gain of the layout. Input (d), the runs started from the reading-trained model, the Gemma~3 runs and the input-swap
diagnostic were added to the record after the first results and before they were trained or scored. Each run was
scored once.

\begin{table*}[t]
  \centering
  \small
  \caption{\textbf{Judging study, per design} (frozen test). Mislead.: share of questions where the placement-stage slack prefers the worse run. Rule: keep the placement with the better placement-stage slack. Inputs: (a) settings, (b) + report, (c) + report + layout, (d) settings + layout. Qwen3-VL (a)--(c) are means of three seeds; bold: best of the model inputs per base model.}
  \label{tab:supp-judging}
  \setlength{\tabcolsep}{4pt}
  \begin{tabular}{@{}llrcc cccc cccc@{}}
    \toprule
    & & & & & \multicolumn{4}{c}{Qwen3-VL 4B} & \multicolumn{4}{c}{Gemma 3 4B} \\
    \cmidrule(lr){6-9}\cmidrule(lr){10-13}
    PDK & Design & \#Q & Mislead. & Rule & (a) & (b) & (c) & (d) & (a) & (b) & (c) & (d) \\
    \midrule
    ASAP7 & ethmac & 17 & 0.06 & 0.91 & 0.88 & \textbf{1.00} & 0.94 & 0.76 & 0.94 & 0.94 & \textbf{1.00} & 0.59 \\
    ASAP7 & jpeg & 172 & 0.19 & 0.79 & \textbf{0.77} & \textbf{0.77} & 0.72 & 0.58 & 0.73 & 0.69 & \textbf{0.76} & 0.66 \\
    ASAP7 & uart & 139 & 0.19 & 0.77 & 0.68 & \textbf{0.74} & 0.58 & 0.52 & \textbf{0.70} & 0.66 & 0.67 & 0.45 \\
    NanGate45 & bp\_be & 76 & 0.29 & 0.70 & 0.71 & \textbf{0.80} & 0.61 & 0.72 & 0.50 & 0.83 & \textbf{0.86} & 0.54 \\
    NanGate45 & bp\_fe & 40 & 0.00 & 1.00 & 0.92 & \textbf{0.99} & \textbf{0.99} & 0.75 & 0.82 & \textbf{1.00} & 0.95 & 0.62 \\
    NanGate45 & jpeg & 315 & 0.07 & 0.93 & 0.90 & \textbf{0.91} & 0.89 & 0.80 & 0.88 & 0.73 & \textbf{0.93} & 0.80 \\
    NanGate45 & tinyRocket & 249 & 0.25 & 0.73 & \textbf{0.72} & 0.70 & 0.71 & 0.68 & \textbf{0.78} & 0.74 & 0.78 & 0.63 \\
    SKY130HD & ethmac & 287 & 0.47 & 0.52 & \textbf{0.65} & 0.61 & 0.63 & 0.54 & \textbf{0.78} & 0.58 & 0.56 & 0.71 \\
    SKY130HD & fir\_filter & 262 & 0.06 & 0.93 & \textbf{0.87} & 0.79 & 0.75 & 0.78 & 0.76 & 0.73 & \textbf{0.87} & 0.74 \\
    SKY130HD & jpeg & 108 & 0.53 & 0.47 & \textbf{0.82} & 0.33 & 0.37 & 0.44 & 0.62 & 0.33 & 0.42 & \textbf{0.74} \\
    SKY130HD & mac\_array & 206 & 0.00 & 1.00 & 0.82 & 0.51 & 0.84 & \textbf{0.86} & 0.74 & 0.73 & \textbf{0.87} & 0.70 \\
    SKY130HD & picorv32 & 7 & 1.00 & 0.00 & \textbf{0.48} & 0.00 & 0.05 & 0.14 & \textbf{0.29} & 0.14 & 0.00 & \textbf{0.29} \\
    SKY130HD & sha256\_pipe & 25 & 0.12 & 0.84 & \textbf{0.92} & 0.59 & 0.65 & 0.56 & \textbf{0.84} & 0.68 & 0.64 & 0.76 \\
    \midrule
    \multicolumn{2}{@{}l}{All 13 designs}  & 1903 & 0.20 & 0.79 & \textbf{0.78} & 0.71 & 0.72 & 0.68 & 0.76 & 0.69 & \textbf{0.77} & 0.68 \\
    \bottomrule
  \end{tabular}
\end{table*}
\begin{table}[t]
  \centering
  \small
  \caption{\textbf{Input-swap diagnostic} (frozen test, 1\,903 questions). One input is exchanged between the two candidates while the settings and the question stay. Changed: share of questions on which the model changes its choice.}
  \label{tab:supp-swap}
  \begin{tabular}{@{}lllc@{}}
    \toprule
    Model & Trained input & Exchanged & Changed \\
    \midrule
    Qwen3-VL & (b) & reports & 0.72 \\
    Qwen3-VL & (c) & reports & 0.46 \\
    Qwen3-VL & (c) & layouts & 0.31 \\
    Gemma 3 & (b) & reports & 0.54 \\
    Gemma 3 & (c) & reports & 0.60 \\
    Gemma 3 & (c) & layouts & 0.12 \\
    \bottomrule
  \end{tabular}
\end{table}

\paragraph{Per design.}
\Cref{tab:supp-judging} shows that the report misleads on between none and all of the questions of a design, and that
the models given the report track the rule: they are strong where the rule is and weak where it is not
(SKY130HD jpeg, picorv32). The models given only the settings are less extreme in both directions.

\paragraph{Input swap.}
In \cref{tab:supp-swap} the two candidates' reports, or their two layout images, are exchanged in the prompt. The
model trained on settings and report changes its choice on most questions when the reports are exchanged; the models
trained with layouts change it more often for exchanged reports than for exchanged layouts.

\paragraph{Ranking before placement.}
For the replay in the paper, the candidates of a design are ranked by their wins minus losses over the test questions
under a model's choices, and the top quarter is kept. Over the 12 designs with at least six candidates, the
settings-only model keeps the best candidate in 9--10 designs (three seeds) and loses 0.08--0.11\% of the clock period
in final slack; a random quarter loses 0.70\% and the placement-slack rule 0.27\%.

In short, the three analyses agree with \mcref{tab:judging}: a model that is given the report follows the report,
exchanging the layouts changes fewer choices than exchanging the reports, and the ranking of the settings-only model
keeps the best candidate in most designs before placement is run.
\section{Stage panels shown to the model in the judging study}
\label{sec:supp:stagepanels}
Inputs (c) and (d) of the judging study (\cref{sec:supp:judging}) show each candidate placement to the model as one
image. This section shows what that image contains, so that the reader can judge what the model could have used.
Each panel is one checkpoint of one flow run at one stage, drawn only from what is known at that stage; nothing from
later stages is shown. Top left: cell classes (green sequential, grey-blue combinational, magenta timing-repair
buffers, cyan clock-tree buffers, which exist only after CTS). Top right: worst setup slack per region at this stage
(blue positive; red to yellow negative, yellow worst; grey no timed cells). Bottom left: routing-demand estimate
(brighter is more). Bottom right: the ten worst setup paths at this stage (red worst, orange the next nine).

\begin{figure}[!ht]
  \centering
    \begin{minipage}{0.32\textwidth}\centering
      \parbox[c][\linewidth][c]{\linewidth}{\includegraphics[width=\linewidth]{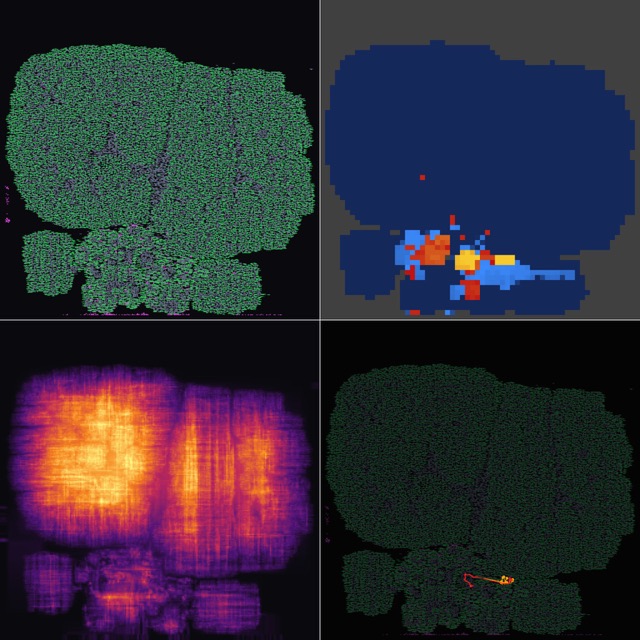}}\\[1pt]
      {\footnotesize ethmac, ASAP7, placement}
    \end{minipage}\hfill
    \begin{minipage}{0.32\textwidth}\centering
      \parbox[c][\linewidth][c]{\linewidth}{\includegraphics[width=\linewidth]{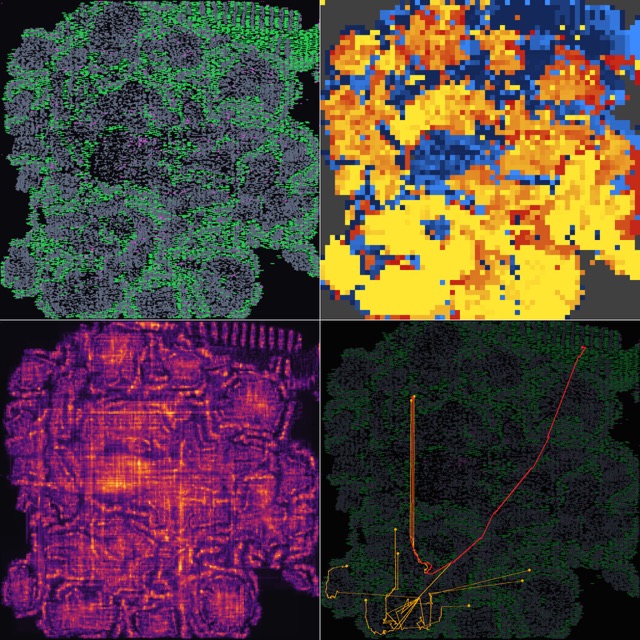}}\\[1pt]
      {\footnotesize jpeg, SKY130HD, placement}
    \end{minipage}\hfill
    \begin{minipage}{0.32\textwidth}\centering
      \parbox[c][\linewidth][c]{\linewidth}{\includegraphics[width=\linewidth]{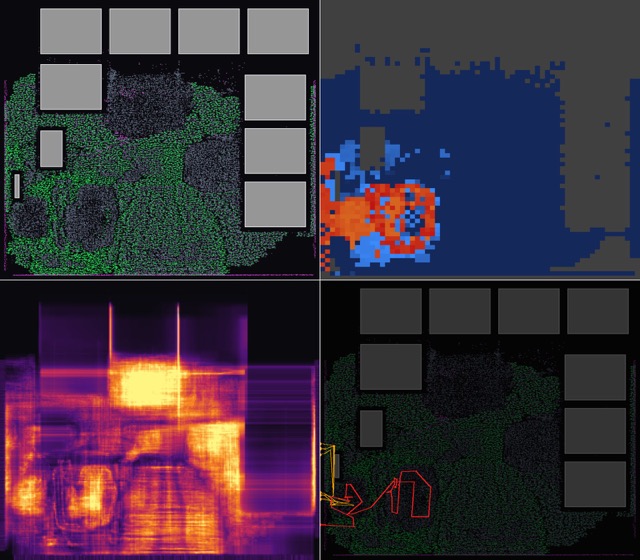}}\\[1pt]
      {\footnotesize bp\_be, Nangate45 (macros), placement}
    \end{minipage}\par\medskip
    \begin{minipage}{0.32\textwidth}\centering
      \parbox[c][\linewidth][c]{\linewidth}{\includegraphics[width=\linewidth]{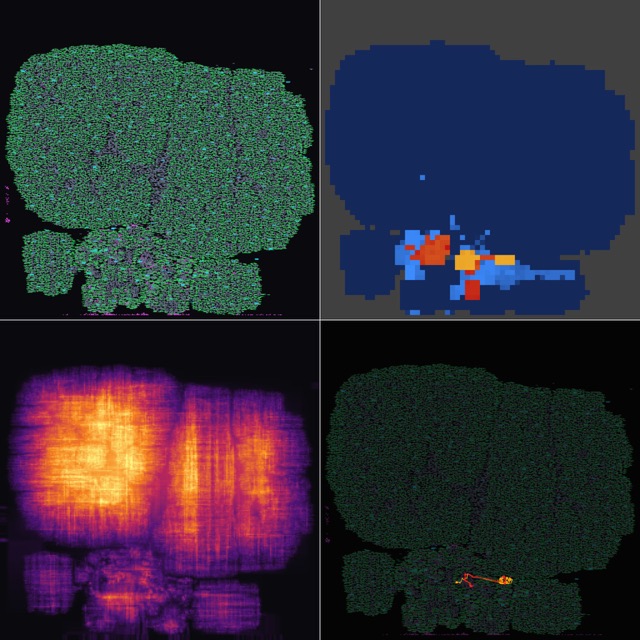}}\\[1pt]
      {\footnotesize ethmac, ASAP7, CTS}
    \end{minipage}\hfill
    \begin{minipage}{0.32\textwidth}\centering
      \parbox[c][\linewidth][c]{\linewidth}{\includegraphics[width=\linewidth]{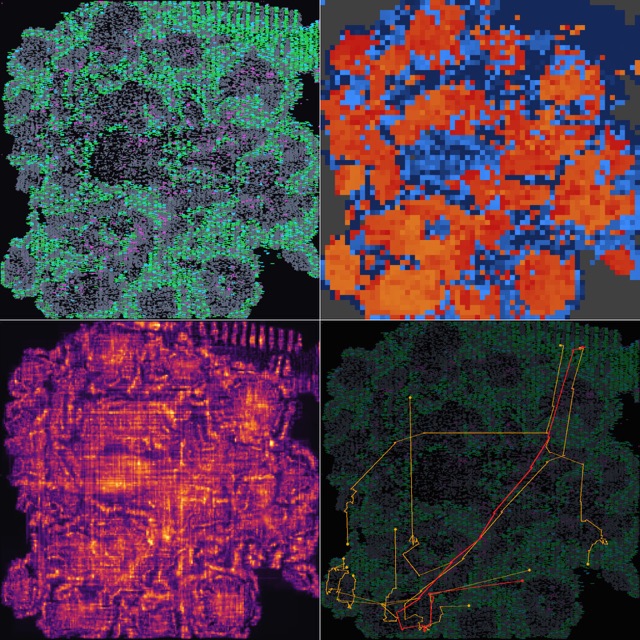}}\\[1pt]
      {\footnotesize jpeg, SKY130HD, CTS}
    \end{minipage}\hfill
    \begin{minipage}{0.32\textwidth}\centering
      \parbox[c][\linewidth][c]{\linewidth}{\includegraphics[width=\linewidth]{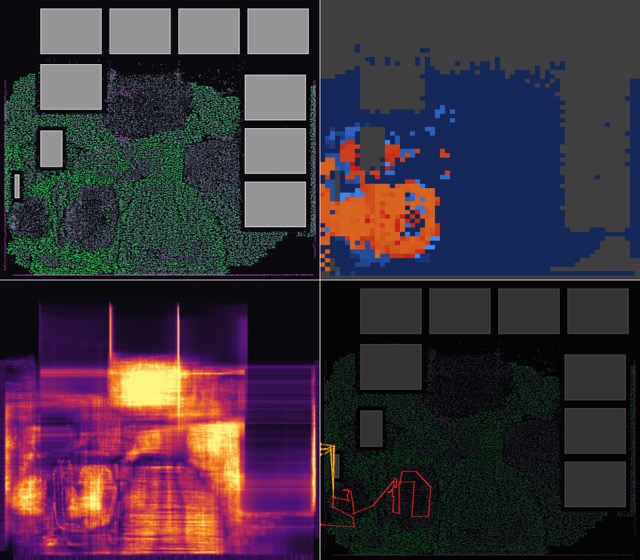}}\\[1pt]
      {\footnotesize bp\_be, Nangate45 (macros), CTS}
    \end{minipage}
  \caption{Stage panels of three held-out runs (columns) at the placement stage (top row) and the CTS stage (bottom row).}
  \label{fig:supp:stagepanels}
\end{figure}
\section{Results on the earlier six-design fresh set}
\label{sec:supp:fresh6}
Before the 13-design test set was built, the proprietary models and the ablations were run on a fresh test set of
\freshNQ questions on six designs (counted per PDK); these questions, with the pairs redrawn at one scale, are the old part of the test
set (\cref{sec:supp:test13}). This section keeps the earlier results in full: what frontier models read without
training (\cref{sec:supp:frontier}), the main comparison of the earlier configuration (\cref{sec:supp:main6}), the
details of the ablations of \mcref{sec:exp:ablation}, and a per-design analysis with case studies.
\begin{table*}[t]
  \centering
  \small
  \caption{\textbf{Results on the fresh test set, frozen before any model was run} (268 questions, Avg.\ over questions, higher is better). Best and second best image-only VLM are \best{bold} and \second{underlined}. Gray column: Avg.\ on the development set used to choose the configuration. Green: gain over the same-size zero-shot model.}
  \label{tab:frontier}
  \setlength{\tabcolsep}{5pt}
  \begin{tabular}{@{}llc cc cc cc cc@{}}
    \toprule
    & & & \multicolumn{2}{c}{Geometry} & \multicolumn{2}{c}{Timing} & \multicolumn{2}{c}{Pairwise} & & \\
    \cmidrule(lr){4-5}\cmidrule(lr){6-7}\cmidrule(lr){8-9}
    Model & Size & Tools & \fdense & \fwire & \fslack & \fpath & \fpairwl & \fpairwns & Avg. & {\color{gray}Dev.} \\
    \midrule
    \groupheader{11}{Trivial baselines}
    Random answer & -- & -- & 0.05 & 0.05 & 0.07 & 0.04 & 0.50 & 0.50 & 0.20 & {\color{gray}0.19} \\
    Constant prior (center tiles, always-A) & -- & -- & 0.10 & 0.23 & 0.20 & 0.16 & 0.51 & 0.51 & 0.28 & {\color{gray}0.29} \\
    Pixel heuristic (lit-pixel count) & -- & -- & 0.35 & 0.62 & 0.14 & 0.09 & 0.84 & 0.58 & 0.44 & {\color{gray}\NA{}} \\
    \groupheader{11}{Proprietary frontier models (zero-shot)}
    GPT-6.1-terra (image only) & -- & \xmark & \second{0.27} & \second{0.64} & 0.18 & \second{0.15} & \best{0.78} & \best{0.58} & \second{0.43} & {\color{gray}0.38} \\
    GPT-6.1-sol (image only) & -- & \xmark & \best{0.28} & \best{0.67} & \second{0.24} & \best{0.16} & \second{0.71} & \second{0.56} & \best{0.44} & {\color{gray}0.37} \\
    GPT-6-sol (image only) & -- & \xmark & 0.20 & 0.60 & 0.21 & 0.11 & \best{0.78} & \second{0.56} & 0.41 & {\color{gray}0.36} \\
    GPT-6-luna (image only) & -- & \xmark & 0.08 & 0.39 & \best{0.24} & 0.09 & 0.64 & 0.51 & 0.33 & {\color{gray}0.34} \\
    \groupheader{11}{Open VLMs (zero-shot)}
    Qwen3-VL & 4B & \xmark & 0.07 & 0.20 & 0.13 & 0.08 & 0.53 & 0.51 & 0.25 & {\color{gray}0.25} \\
    Qwen3-VL & 8B & \xmark & 0.00 & 0.15 & 0.11 & 0.08 & 0.58 & 0.51 & 0.24 & {\color{gray}0.26} \\
    \groupheader{11}{Ours (trained with tool-grounded supervision)}
    \rowcolor{oursrow} \method-SFT & 4B & \xmark & 0.18 & 0.64 & 0.19 & 0.13 & 0.47 & 0.47 & 0.34 \gaincell{0.09} & {\color{gray}0.36} \\
    \rowcolor{oursrow} \method-SFT & 8B & \xmark & 0.05 & 0.43 & 0.11 & 0.12 & 0.53 & 0.53 & 0.29 \gaincell{0.06} & {\color{gray}0.34} \\
    \bottomrule
  \end{tabular}
\end{table*}

\subsection{How frontier VLMs read layouts}
\label{sec:supp:frontier}
\paragraph{Geometry and timing relative to simple baselines.}
\Cref{tab:frontier} shows that GPT-6.1 reads some geometry: on \fwire it finds \freshSolWire of the top-3 tiles, about three times
the constant prior (\freshConstantWire) and about the same as counting lit pixels (\freshPixelWire), and on \fdense it is below
that heuristic (\freshSolDense vs.\ \freshPixelDense). For both timing tasks the interval for the difference from a center-tile baseline includes zero: \freshSolSlack on
\fslack against \freshConstantSlack for the constant D4/D5/E4 answer ($[$\freshSolMinusConstantSlackLo, \freshSolMinusConstantSlackHi$]$), and
\freshSolPath on \fpath against \freshConstantPath ($[$\freshSolMinusConstantPathLo, \freshSolMinusConstantPathHi$]$).

\paragraph{Wirelength and timing comparisons on the fresh set.}
Asked which of two checkpoints of one design has the lower wirelength, GPT-6.1 answers \freshSolPairWl correctly (95\% Wilson
interval $[$\freshSolPairWlLo, \freshSolPairWlHi$]$), and counting lit pixels reaches \freshPixelPairWl. Asked which has the worse
WNS, it answers \freshSolPairWns ($[$\freshSolPairWnsLo, \freshSolPairWnsHi$]$), an interval that contains chance.

\paragraph{Development scores with a Python sandbox.}
On the development set, a Python sandbox lets the same model score near the pixel heuristic on \fdense and \fwire (0.40 and 0.69),
while its timing scores change by at most 0.01 at the reported precision (0.23 on \fslack, 0.17 on \fpath, 0.42 on \fpairwns; \cref{sec:supp:results}).

\subsection{Main results of the earlier configuration}
\label{sec:supp:main6}

\paragraph{Tool-grounded training lifts the 4B model above its zero-shot score, but not to the strongest frontier tiers.}
Fine-tuned on tool-computed answers, the 4B model averages \freshOursAvg on the fresh test set, against \freshZsFourAvg zero-shot
(paired difference \freshOursMinusZs, 95\% bootstrap interval $[$\freshOursMinusZsLo, \freshOursMinusZsHi$]$; \cref{tab:frontier}). Three GPT
tiers remain ahead: 6.1-sol \freshSolAvg, 6.1-terra \freshTerraAvg and 6-sol \freshSixSolAvg (ours minus tier \freshOursMinusSol
$[$\freshOursMinusSolLo, \freshOursMinusSolHi$]$, \freshOursMinusTerra $[$\freshOursMinusTerraLo, \freshOursMinusTerraHi$]$ and
\freshOursMinusSixSol $[$\freshOursMinusSixSolLo, \freshOursMinusSixSolHi$]$). The interval for the difference from 6-luna includes zero (\freshLunaAvg; \freshLunaStrictAvg if a
missing answer file counts as zero; $[$\freshOursMinusLunaLo, \freshOursMinusLunaHi$]$). A lit-pixel count with no training scores
\freshPixelAvg, above our model; we use this heuristic as a geometric baseline.

\paragraph{The gain over zero-shot is concentrated on geometry.}
Training adds \freshGainWire on \fwire ($[$\freshGainWireLo, \freshGainWireHi$]$), reaching \freshOursWire against \freshSolWire for GPT-6.1
($[$\freshOursMinusSolWireLo, \freshOursMinusSolWireHi$]$), and \freshGainDense on \fdense, where GPT-6.1 stays ahead (\freshOursDense vs.\
\freshSolDense). On both geometry families together we are within noise of GPT-6-sol (\freshOursMinusSixSolGeom, $[$\freshOursMinusSixSolGeomLo,
\freshOursMinusSixSolGeomHi$]$) and 6.1-terra (\freshOursMinusTerraGeom), behind 6.1-sol (\freshOursMinusSolGeom). \fpath gains \freshGainPath from a low base.
\fslack (\freshGainSlack), \fpairwl (\freshGainPairWl) and \fpairwns (\freshGainPairWns) show no gain beyond noise; on \fpairwl our model is at
chance (\freshOursPairWl, $[$\freshOursPairWlLo, \freshOursPairWlHi$]$) where GPT-6.1 and the pixel count are well above it.

\paragraph{We do not claim that the model reads timing from layouts.}
On \fslack our model scores \freshOursSlack against \freshConstantSlack for the constant prior ($[$\freshOursMinusConstantSlackLo,
\freshOursMinusConstantSlackHi$]$). Replacing each of its \fslack answers by the same model's most frequent answer for that design scores
\freshOursLooSlack, providing little evidence of sensitivity to layout-specific slack. On \fpath it scores \freshOursPath against
\freshConstantPath for the constant, and on \fpairwns \freshOursPairWns ($[$\freshOursPairWnsLo, \freshOursPairWnsHi$]$). Explicit path overlays introduce a potential shortcut. Among four
drawn paths, the longest has the largest interconnect delay in 75\% of fresh-test cases and the one with most stages the largest
total delay in 98\% (\cref{sec:supp:controls}).

\paragraph{The development set overstated our standing.}
On the development set, where \expPctJpeg of the questions come from jpeg and the configuration was chosen, our model scored \expOursAvg and all four tiers
were within noise of it (gray column of \cref{tab:frontier}). On the fresh test set (\freshPctJpeg from jpeg) our score holds while the three higher tiers rise, mostly on \fpairwl.

The 8B row (\freshEightBAvg; \freshZsEightAvg zero-shot) is memory-limited, with \expEightBFrozen frozen text layers and one pass, so we draw no conclusion about model size.

\begin{figure*}[t]
  \centering
  \includegraphics[width=\textwidth]{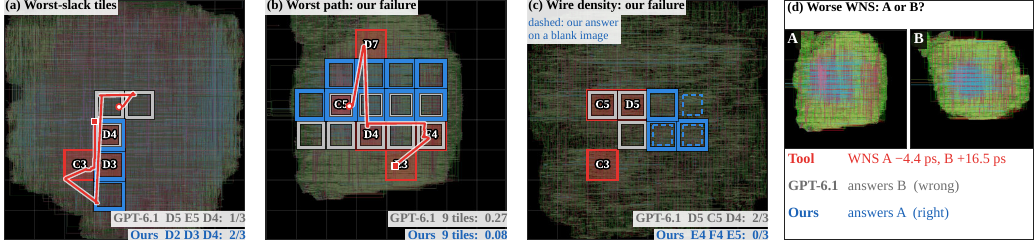}
  \caption{\textbf{Four development-set questions; not representative (counts in \cref{sec:exp:case}).} Red: tool answer and worst path; gray: GPT-6.1; blue: \method. (a) \method is closer to the tool on one \fslack question. (b) Failure: one repeated nine-tile block on \fpath. (c) Failure: \method answers near its blank-image answer (dashed) on \fwire. (d) \fpairwns: GPT-6.1 picks the wrong layout.}
  \label{fig:qualitative}
\end{figure*}

\subsection{Ablation details}
\label{sec:supp:fresh:ablation}
\Cref{tab:ablation-full} is the ablation table of the paper (\mcref{tab:ablation}) with all rows. The paragraphs below
give the details that the paper states in one sentence: the number of epochs, GRPO, and the blank-image control.
\begin{table}[t]
  \centering
  \footnotesize
  \caption{\textbf{Ablations} (4B, development set; family-group averages; shaded: earlier reported setting; $a/b$: partial, step $a$ of $b$; Fresh: average on the fresh test set, for the checkpoints evaluated there).}
  \label{tab:ablation-full}
  \setlength{\tabcolsep}{2.2pt}
  \begin{tabular}{@{}cl ccccc@{}}
    \toprule
    & Setting & Geom. & Timing & Pair. & Avg. & Fresh \\
    \midrule
    \multirow{3}{*}{(a)} & None & 0.28 & 0.11 & 0.49 & 0.29 & 0.27 \\
     & D4 flips and rotations & 0.33 & 0.18 & 0.48 & 0.33 & 0.31 \\
     & \cellcolor{oursrow}D4 + 8 render styles & \cellcolor{oursrow}0.37 & \cellcolor{oursrow}0.18 & \cellcolor{oursrow}0.49 & \cellcolor{oursrow}0.34 & \cellcolor{oursrow}0.31 \\
    \midrule
    \multirow{3}{*}{(b)} & Epoch 1 & 0.37 & 0.18 & 0.49 & 0.34 & 0.31 \\
     & \cellcolor{oursrow}Epoch 2 & \cellcolor{oursrow}0.38 & \cellcolor{oursrow}0.19 & \cellcolor{oursrow}0.52 & \cellcolor{oursrow}0.36 & \cellcolor{oursrow}0.34 \\
     & Epoch 3 & 0.36 & 0.17 & 0.54 & 0.35 & 0.33 \\
    \midrule
    \multirow{2}{*}{(c)} & aes only & 0.18 & 0.07 & 0.59 & 0.27 & -- \\
     & \cellcolor{oursrow}All 8 training designs & \cellcolor{oursrow}0.29 & \cellcolor{oursrow}0.14 & \cellcolor{oursrow}0.61 & \cellcolor{oursrow}0.34 & \cellcolor{oursrow}-- \\
    \midrule
    \multirow{4}{*}{(d)} & exact, $10^{-6}$, 434, 3473 rows & 0.28 & 0.13 & 0.52 & 0.30 & -- \\
     & rank, $10^{-6}$, 300, 1507 rows & 0.29 & 0.16 & 0.58 & 0.34 & -- \\
     & rank, $10^{-6}$, 300, 8 styles & 0.36 & 0.19 & 0.48 & 0.34 & -- \\
     & rank, $10^{-6}$, 300/434, no SFT & 0.17 & 0.13 & 0.47 & 0.25 & -- \\
    \midrule
    \multirow{3}{*}{(e)} & Real image, SFT & 0.38 & 0.19 & 0.52 & 0.36 & 0.34 \\
     & Blank image, SFT & 0.07 & 0.11 & 0.50 & 0.22 & 0.24 \\
     & Blank image, SFT$\rightarrow$GRPO & 0.09 & 0.12 & 0.50 & 0.23 & -- \\
    \midrule
    \multirow{2}{*}{(f)} & Gemma 3 4B, zero-shot & 0.07 & 0.13 & 0.50 & 0.23 & 0.22 \\
     & Gemma 3 4B + SFT & 0.29 & 0.13 & 0.52 & 0.31 & 0.30 \\
    \bottomrule
  \end{tabular}
\end{table}
\paragraph{A third epoch raises the training-subset score, not the test score.}
With the eight-style data (\cref{tab:ablation-full}(b)), the development-set average is \expEpochOne, \expEpochTwo and \expEpochThree
after one, two and three epochs, while the training-subset score rises from \expEpochOneTrain to \expEpochThreeTrain. On the
blank-image control the same checkpoints score \expEpochOneBlank, \expEpochTwoBlank and \expEpochThreeBlank, so the second epoch also
lowers what the model can answer without the image. We fixed epoch 2 on the
development set; the fresh test set gives \freshStyleOneAvg, \freshOursAvg and \freshStyleThreeAvg.

\paragraph{GRPO and its SFT starting point on the development set.}
We therefore treat it as an ablation (\cref{tab:ablation-full}(d)). From the eight-style SFT at epoch 1 (\expGrpoStartAvg), GRPO
with the ranked reward gives \expGrpoAvg, a paired difference of \expGrpoMinusStart
($[$\expGrpoMinusStartLo, \expGrpoMinusStartHi$]$). Without
SFT, GRPO reaches \expGrpoNosftAvg, the level of the zero-shot model (\expZsFourAvg).

\paragraph{Blank-image control on the earlier test set.}
Over a white canvas the SFT model scores \freshOursBlankAvg on the fresh test set, against \freshOursAvg with the layouts
($[$\freshOursMinusBlankLo, \freshOursMinusBlankHi$]$). The size of the difference varies by design (\cref{sec:exp:analysis}).

\subsection{Per-design analysis}
\label{sec:exp:analysis}

\begin{figure}[t]
\centering
\includegraphics[width=0.5\linewidth]{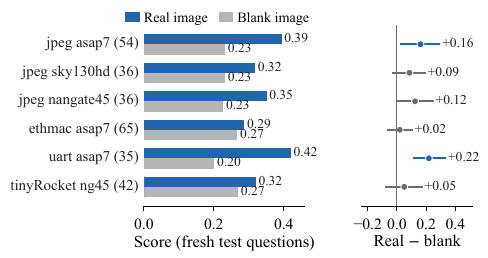}
\caption{Per-design score of the 4B SFT model on the fresh test set with the real layout and a blank canvas (questions in parentheses), with the paired difference and 95\% interval; ethmac shows no gain.}
\label{fig:exp-paired}
\end{figure}

\paragraph{Two of the six per-design intervals exclude zero.}
In \cref{fig:exp-paired} the point estimate is positive on \freshDesignsPos of \freshNDesigns designs, and the difference excludes zero only on
\freshDesignsExcl (asap7 jpeg and uart). On ethmac the model scores \freshDesignAsapethmacReal with the layout and \freshDesignAsapethmacBlank
without it ($[$\freshDesignAsapethmacLo, \freshDesignAsapethmacHi$]$): on this design it shows no evidence of reading the layout.

\paragraph{Limits of the evidence.}
The fresh layouts share their four netlists (six designs when counted per PDK) with the development set, so they test new layouts, not new designs. Resampling whole layouts instead of questions leaves every overall comparison unchanged.

\subsection{Case studies}
\label{sec:exp:case}

On the 394 development questions, GPT-6.1 predictions cluster near the die center: 97\% of its \fslack tiles lie in the central $4{\times}4$ block, against 49\% of the tool's worst-slack tiles and 77\% of ours. Our \fslack answers also show limited sensitivity to layout differences: 35\% of our tiles lie on the tool's worst path, as for GPT-6.1 (33\%) and the constant D4/D5/E4 (34\%), and each answer can be replaced by the model's most frequent answer for that design at no loss (0.23 vs.\ 0.22). Failures (\cref{fig:qualitative}): (b) it repeats one nine-tile block on 14 of the 25 asap7 jpeg \fpath questions, naming 17.9 tiles where the tool's path has 6.6; (c) on 9 of 67 \fwire questions its answer shares at least two tiles with its blank-image answer, and it scores 0.26 there against 0.65 elsewhere.
\section{Development-set results per family and per design}
\paragraph{Scope of this section.} Unless stated otherwise, the tables in this section are on the 394-question development set used to choose the configuration. \Cref{tab:dev} gives the development-set counterpart of \cref{tab:frontier}; the fresh test set is reported in \cref{sec:supp:controls:selection}.
We report these numbers in full so that the choice of the configuration can be checked. Because many runs were compared on
the same questions, they are development results and not test results (\cref{sec:supp:controls:selection}).

\begin{table*}[t]
  \centering
  \small
  \caption{\textbf{Results on the development set} (394 questions, Avg.\ over questions, higher is better). Best and second best image-only VLM are \best{bold} and \second{underlined}. The gray row may run Python on pixels and is not comparable. Green: gain over the same-size zero-shot model.}
  \label{tab:dev}
  \setlength{\tabcolsep}{5pt}
  \begin{tabular}{@{}llc cc cc cc c@{}}
    \toprule
    & & & \multicolumn{2}{c}{Geometry} & \multicolumn{2}{c}{Timing} & \multicolumn{2}{c}{Pairwise} & \\
    \cmidrule(lr){4-5}\cmidrule(lr){6-7}\cmidrule(lr){8-9}
    Model & Size & Tools & \fdense & \fwire & \fslack & \fpath & \fpairwl & \fpairwns & Avg. \\
    \midrule
    \groupheader{10}{Trivial baselines}
    Random answer & -- & -- & 0.04 & 0.05 & 0.07 & 0.04 & 0.50 & 0.49 & 0.19 \\
    Constant prior (center tiles, always-A) & -- & -- & 0.05 & 0.33 & 0.24 & 0.15 & 0.50 & 0.50 & 0.29 \\
    Pixel heuristic (lit-pixel count) & -- & -- & 0.37 & 0.74 & \NA{} & \NA{} & \NA{} & \NA{} & \NA{} \\
    \groupheader{10}{Proprietary frontier models (zero-shot)}
    GPT-6.1-terra (image only) & -- & \xmark & \second{0.26} & \best{0.75} & \second{0.23} & \best{0.17} & 0.48 & 0.38 & \best{0.38} \\
    GPT-6.1-sol (image only) & -- & \xmark & \best{0.28} & 0.68 & 0.23 & \second{0.16} & 0.44 & 0.42 & \second{0.37} \\
    GPT-6-sol (image only) & -- & \xmark & 0.21 & \second{0.73} & 0.22 & 0.14 & 0.47 & 0.40 & 0.36 \\
    GPT-6-luna (image only) & -- & \xmark & 0.09 & 0.54 & 0.18 & 0.14 & \second{0.58} & 0.53 & 0.34 \\
    \textcolor{gray}{GPT-6.1-sol (+ Python on pixels)} & \textcolor{gray}{--} & \textcolor{gray}{\cmark} & \textcolor{gray}{0.40} & \textcolor{gray}{0.69} & \textcolor{gray}{0.23} & \textcolor{gray}{0.17} & \textcolor{gray}{0.52} & \textcolor{gray}{0.42} & \textcolor{gray}{0.40} \\
    \groupheader{10}{Open VLMs (zero-shot)}
    Qwen3-VL & 4B & \xmark & 0.06 & 0.24 & 0.17 & 0.10 & 0.41 & \second{0.55} & 0.25 \\
    Qwen3-VL & 8B & \xmark & 0.01 & 0.10 & 0.18 & 0.10 & \best{0.67} & 0.50 & 0.26 \\
    \groupheader{10}{Ours (trained with tool-grounded supervision)}
    \rowcolor{oursrow} \method-SFT & 4B & \xmark & 0.16 & 0.60 & \best{0.23} & 0.15 & 0.45 & \best{0.58} & 0.36 \gaincell{0.11} \\
    \rowcolor{oursrow} \method-SFT & 8B & \xmark & 0.10 & 0.55 & 0.19 & 0.13 & \second{0.58} & 0.50 & 0.34 \gaincell{0.08} \\
    \bottomrule
  \end{tabular}
\end{table*}

\label{sec:supp:results}

All results use the tool-exact metric of \mcref{eq:reward} of the paper, on the 394 development questions. ``Avg.'' is the
mean over the 394 questions (families are thus weighted by their question counts, 67/67/67/67/66/60). The confidence
intervals (CI) are 95\% percentile bootstrap intervals over the 394 questions (10{,}000 resamples); they treat questions as
independent, which is optimistic because many questions share a design or a layout, and should be read as
lower bounds on the uncertainty. Each row is one trained model or one model run; open models use greedy decoding (temperature 0,
at most 512 tokens) with vLLM at native image resolution, and the frontier models run once per question through the Codex CLI at low reasoning effort (run dates: GPT-6.1-sol 8 November 2026; the other tiers 9 November 2026).

\subsection{Per-family results}
\label{sec:supp:results:family}

\begin{table}[h]
  \centering\small
  \caption{\textbf{Per-family results on the development set.} The \method rows are the runs named as in
  \cref{tab:supp:hparams}. The third style8+D4 epoch is evaluated at its checkpoint at step 434 of 435.}
  \label{tab:supp:perfamily}
  \fittable{\begin{tabular}{@{}lccccccc c@{}}
\toprule
Model & \fdense & \fwire & \fslack & \fpath & \fpairwl & \fpairwns & Avg.\ & 95\% CI\\
\midrule
\multicolumn{9}{@{}l}{\textit{Trivial baselines}}\\
Random answer & .043 & .046 & .075 & .036 & .495 & .486 & .191 & [.171, .212]\\
Constant (center / A) & .055 & .333 & .244 & .152 & .500 & .500 & .293 & [.258, .330]\\
Lit-pixel heuristic & .368 & .736 & .214 & .133 & .515 & .367 & .389 & [.351, .428]\\
\multicolumn{9}{@{}l}{\textit{Proprietary frontier models (low reasoning effort)}}\\
GPT-6.1-sol (image only) & .284 & .677 & .229 & .162 & .439 & .417 & .367 & [.330, .404]\\
GPT-6.1-sol (+ Python) & .398 & .687 & .229 & .171 & .515 & .417 & .402 & [.364, .442]\\
GPT-6-sol (image only) & .214 & .731 & .224 & .140 & .470 & .400 & .362 & [.324, .401]\\
GPT-6.1-terra (image only) & .259 & .751 & .229 & .171 & .485 & .383 & .379 & [.342, .418]\\
GPT-6-luna (image only), strict & .090 & .478 & .154 & .102 & .576 & .483 & .310 & [.273, .349]\\
GPT-6-luna (image only), lenient & .095 & .542 & .184 & .141 & .576 & .533 & .341 & [.304, .380]\\
\multicolumn{9}{@{}l}{\textit{Open models, zero-shot}}\\
Qwen3-VL-4B zero-shot & .065 & .239 & .174 & .097 & .409 & .550 & .250 & [.215, .286]\\
Qwen3-VL-8B zero-shot & .015 & .104 & .184 & .103 & .667 & .500 & .257 & [.219, .295]\\
\multicolumn{9}{@{}l}{\textit{\method, 4B (all models trained on the 8 training designs only)}}\\
SFT, base data, 3 ep. & .080 & .473 & .090 & .135 & .409 & .600 & .292 & [.255, .330]\\
SFT, aes only (1{,}507 rows) & .065 & .303 & .030 & .113 & .485 & .700 & .275 & [.238, .312]\\
SFT, 8 designs (1{,}507 rows) & .080 & .498 & .149 & .129 & .621 & .600 & .341 & [.302, .381]\\
SFT, style8+D4, ep.\ 1 & .124 & .607 & .204 & .157 & .424 & .567 & .343 & [.305, .382]\\
SFT, D4 only, ep.\ 1 & .085 & .567 & .209 & .151 & .470 & .500 & .327 & [.290, .364]\\
SFT, style8+D4, ep.\ 2 & .159 & .597 & .229 & .147 & .455 & .583 & .357 & [.320, .396]\\
SFT, style8+D4, ep.\ 3 & .119 & .607 & .194 & .137 & .455 & .633 & .352 & [.315, .390]\\
GRPO exact, from base SFT & .090 & .463 & .114 & .143 & .409 & .633 & .303 & [.266, .340]\\
GRPO dense, from 8-design SFT & .070 & .507 & .179 & .132 & .606 & .550 & .336 & [.298, .376]\\
GRPO dense, from style8 ep.\ 1 & .114 & .602 & .224 & .164 & .394 & .583 & .343 & [.305, .381]\\
\bottomrule
\end{tabular}
}
\end{table}

\paragraph{Reading.}
Among the frontier tiers, GPT-6.1-sol image-only (0.367) falls between GPT-6-sol and GPT-6.1-terra (0.362 to 0.379; the lenient score of GPT-6-luna is 0.341, see below); \cref{tab:frontier} reports GPT-6.1-sol. Among the trained runs, the second style8+D4 epoch has the highest average (0.357). As stated in
\cref{sec:supp:controls:selection} this value carries selection bias, because all ten trained models were compared on these 394 questions. Runs differ in scale, augmentation and GRPO: the two-epoch style8+D4 SFT model, the 8-design 1{,}507-row SFT model and the GRPO runs from these lie between 0.336 and 0.357, with overlapping intervals. The D4-only model (0.327) is below style8+D4 by 0.016 at equal epochs, which is also within noise. On the pair families, the best
\method runs are above GPT-6.1-sol on \fpairwl (0.62 for the 8-design SFT against 0.44) and on \fpairwns (0.60 against 0.42); on \fdense the frontier model is ahead (0.28 against at most 0.16), and on \fslack and \fpath the best \method runs have similar rounded scores (0.23 against 0.23; 0.16 against 0.16).
\Cref{tab:supp:vsfrontier} gives paired differences with GPT-6.1-sol and GPT-6-luna: no \method run is above GPT-6.1-sol on the average, and the intervals for the best runs include zero.

\paragraph{The GPT-6-luna scores.}
GPT-6-luna printed its answer as its last message without writing the answer file on 62 of the 394 questions (12 of those have no parsable answer). The strict row of \cref{tab:supp:perfamily} applies the verifier as is (no answer file scores 0), and the lenient row scores the last message when there is no answer file, which is applied to every tier and does not change the other tiers' scores.

\begin{table}[h]
  \centering\small
  \caption{\textbf{Paired differences on the 394 development questions} (\method minus frontier model, same questions, percentile bootstrap).}
  \label{tab:supp:vsfrontier}
  \begin{tabular}{@{}lccc@{}}
\toprule
Run & Avg.\ & vs GPT-6.1-sol image only: avg.\ diff.\ [95\% CI] & vs GPT-6-luna lenient: avg.\ diff.\ [95\% CI]\\
\midrule
SFT, base data, 3 ep. & .292 & -0.075 [-0.127, -0.024] & -0.049 [-0.094, -0.004]\\
SFT, aes only (1{,}507 rows) & .275 & -0.092 [-0.143, -0.041] & -0.067 [-0.112, -0.021]\\
SFT, 8 designs (1{,}507 rows) & .341 & -0.026 [-0.080, +0.026] & -0.000 [-0.044, +0.044]\\
SFT, style8+D4, ep.\ 1 & .343 & -0.024 [-0.073, +0.024] & +0.002 [-0.043, +0.047]\\
SFT, D4 only, ep.\ 1 & .327 & -0.040 [-0.090, +0.009] & -0.014 [-0.056, +0.025]\\
SFT, style8+D4, ep.\ 2 & .357 & -0.009 [-0.062, +0.042] & +0.016 [-0.030, +0.061]\\
SFT, style8+D4, ep.\ 3 & .352 & -0.015 [-0.065, +0.035] & +0.011 [-0.032, +0.054]\\
GRPO exact, from base SFT & .303 & -0.064 [-0.116, -0.013] & -0.039 [-0.083, +0.005]\\
GRPO dense, from 8-design SFT & .336 & -0.031 [-0.083, +0.020] & -0.005 [-0.049, +0.040]\\
GRPO dense, from style8 ep.\ 1 & .343 & -0.024 [-0.072, +0.024] & +0.001 [-0.046, +0.048]\\
\bottomrule
\end{tabular}
\end{table}

\begin{figure}[t]
\centering
\includegraphics[width=0.5\linewidth]{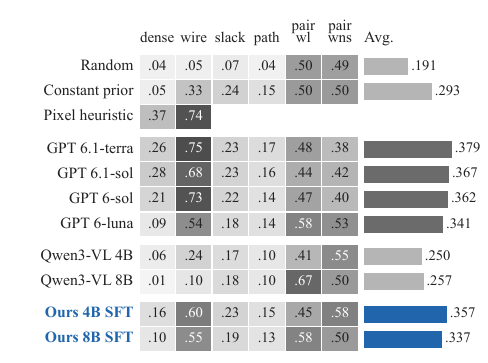}
\caption{Score per question family for the baselines and models of \cref{tab:dev}, with the overall average on the right (gray frontier, blue ours, neutral others); blank cells are not reported.}
\label{fig:exp-heatmap}
\end{figure}

\subsection{Per-design results}
\label{sec:supp:results:design}
\Cref{tab:supp:perdesign} breaks down each model by design and PDK. asap7 jpeg and sky130hd jpeg together provide 78\% of the questions. On the non-jpeg designs, based on 21 to 25 questions each, the frontier models are ahead of the current \method runs on average (0.40 to 0.46 against 0.23 to 0.34), and the gap between runs is within noise for individual designs.

\begin{table}[h]
  \centering\small
  \caption{\textbf{Per-design average scores on the development set}, by (PDK, design); last columns average all jpeg questions and all the others. The number of questions per design is given in the first row.}
  \label{tab:supp:perdesign}
  \fittable{\begin{tabular}{@{}lcccccccc@{}}
\toprule
Model & asap7\_jpeg & sky130hd\_jpeg & nangate45\_jpeg & asap7\_ethmac & asap7\_uart & nangate45\_tinyRocket & jpeg & non-jpeg\\
\midrule
\#questions & 150 & 156 & 18 & 25 & 21 & 24 & 324 & 70\\
Constant (center / A) & .362 & .259 & .313 & .120 & .207 & .326 & .310 & .217\\
Lit-pixel heuristic & .476 & .289 & .338 & .213 & .683 & .458 & .378 & .438\\
GPT-6.1-sol (image only) & .445 & .271 & .199 & .353 & .497 & .525 & .348 & .455\\
GPT-6-sol (image only) & .470 & .252 & .263 & .307 & .457 & .457 & .353 & .403\\
GPT-6.1-terra (image only) & .465 & .280 & .270 & .297 & .498 & .552 & .365 & .445\\
GPT-6-luna (lenient) & .435 & .286 & .262 & .206 & .332 & .322 & .354 & .284\\
Qwen3-VL-4B zero-shot & .322 & .208 & .258 & .085 & .236 & .252 & .264 & .188\\
Qwen3-VL-8B zero-shot & .257 & .302 & .240 & .046 & .319 & .141 & .278 & .161\\
SFT, base data, 3 ep. & .306 & .280 & .198 & .293 & .335 & .315 & .287 & .313\\
SFT, aes only (1{,}507 rows) & .276 & .296 & .245 & .093 & .281 & .332 & .284 & .232\\
SFT, 8 designs (1{,}507 rows) & .415 & .309 & .263 & .173 & .331 & .327 & .356 & .273\\
SFT, style8+D4, ep.\ 1 & .412 & .291 & .314 & .213 & .335 & .417 & .348 & .320\\
SFT, D4 only, ep.\ 1 & .336 & .327 & .194 & .267 & .453 & .326 & .323 & .343\\
SFT, style8+D4, ep.\ 2 & .380 & .375 & .251 & .227 & .375 & .305 & .370 & .298\\
SFT, style8+D4, ep.\ 3 & .386 & .354 & .222 & .187 & .465 & .301 & .362 & .310\\
GRPO exact, from base SFT & .324 & .293 & .207 & .280 & .367 & .274 & .302 & .304\\
GRPO dense, from 8-design SFT & .416 & .303 & .290 & .187 & .273 & .306 & .354 & .254\\
GRPO dense, from style8 ep.\ 1 & .389 & .315 & .335 & .213 & .356 & .362 & .350 & .307\\
\bottomrule
\end{tabular}
}
\end{table}

\section{Additional controls}
\label{sec:supp:controls}

The tables of \cref{sec:supp:results} leave four questions open, and this section answers them in turn: does the model
read the image or answer from a location prior (\cref{sec:supp:controls:blank}), do the duplicated layouts change the
averages (\cref{sec:supp:controls:dups}), how far can a score be trusted when many runs were compared on the same
questions (\cref{sec:supp:controls:selection}), and would questions about drawn timing paths test timing at all
(\cref{sec:supp:controls:pathq})?

\subsection{Blank-image control}
\label{sec:supp:controls:blank}
We ask the same 394 questions with the image replaced by a white 1079$\times$1079 canvas (for pairwise questions both images are the same white canvas). This tests whether the model reads the
layout. The scores in \cref{tab:supp:blank} use the same predictions-per-family definition as above. On a blank image the trained models give a few distinct answers per family (between 1 and 7 distinct answers over the 67 \fdense questions), so the blank score of a model is essentially the score of a learned location prior. Pairwise accuracy on blanks is 0.5 for all models, since the true answer alternates between A and B and every trained model with a blank control answers a single letter on all pairs of a family.

\begin{table}[h]
  \centering\small
  \caption{\textbf{Blank-image control, per family.} The same questions with a layout (first row of each model) and with the image replaced by a blank canvas (second row).}
  \label{tab:supp:blank}
  \fittable{\begin{tabular}{@{}lcccccccc@{}}
\toprule
Run & Input & \fdense & \fwire & \fslack & \fpath & \fpairwl & \fpairwns & Avg.\\
\midrule
\multirow{2}{*}{SFT, base data, 3 ep.} & layout & .080 & .473 & .090 & .135 & .409 & .600 & .292\\
 & blank & .109 & .607 & .070 & .091 & .500 & .500 & .309\\
\multirow{2}{*}{SFT, 8 designs (1{,}507 rows)} & layout & .080 & .498 & .149 & .129 & .621 & .600 & .341\\
 & blank & .104 & .055 & .065 & .094 & .500 & .500 & .214\\
\multirow{2}{*}{SFT, style8+D4, ep.\ 1} & layout & .124 & .607 & .204 & .157 & .424 & .567 & .343\\
 & blank & .050 & .373 & .119 & .125 & .500 & .500 & .273\\
\multirow{2}{*}{SFT, D4 only, ep.\ 1} & layout & .085 & .567 & .209 & .151 & .470 & .500 & .327\\
 & blank & .139 & .413 & .015 & .105 & .500 & .500 & .274\\
\multirow{2}{*}{SFT, style8+D4, ep.\ 2} & layout & .159 & .597 & .229 & .147 & .455 & .583 & .357\\
 & blank & .050 & .100 & .114 & .109 & .500 & .500 & .223\\
\multirow{2}{*}{SFT, style8+D4, ep.\ 3} & layout & .119 & .607 & .194 & .137 & .455 & .633 & .352\\
 & blank & .025 & .174 & .129 & .049 & .500 & .500 & .224\\
\multirow{2}{*}{GRPO dense, from 8-design SFT} & layout & .070 & .507 & .179 & .132 & .606 & .550 & .336\\
 & blank & .104 & .065 & .065 & .080 & .500 & .500 & .213\\
\multirow{2}{*}{GRPO dense, from style8 ep.\ 1} & layout & .114 & .602 & .224 & .164 & .394 & .583 & .343\\
 & blank & .055 & .134 & .119 & .129 & .500 & .500 & .234\\
\bottomrule
\end{tabular}
}
\end{table}

\begin{table}[h]
  \centering\small
  \caption{\textbf{Real versus blank image} on the development questions (paired bootstrap over questions). The last column is the average score on a sample of 402 training questions (questions from the training layouts, evaluated with the same trained model, for models that have this evaluation).}
  \label{tab:supp:blankci}
  \begin{tabular}{@{}lcccc@{}}
\toprule
Run & Layout avg.\ & Blank avg.\ & Layout $-$ blank [95\% CI] & Train-subset avg.\\
\midrule
SFT, base data, 3 ep. & .292 & .309 & -.017 [-.056, .022] & .523\\
SFT, 8 designs (1{,}507 rows) & .341 & .214 & .127 [.075, .179] & .415\\
SFT, style8+D4, ep.\ 1 & .343 & .273 & .070 [.034, .106] & .364\\
SFT, D4 only, ep.\ 1 & .327 & .274 & .053 [.008, .096] & .409\\
SFT, style8+D4, ep.\ 2 & .357 & .223 & .134 [.088, .178] & .397\\
SFT, style8+D4, ep.\ 3 & .352 & .224 & .128 [.087, .169] & .444\\
GRPO dense, from 8-design SFT & .336 & .213 & .123 [.065, .181] & --\\
GRPO dense, from style8 ep.\ 1 & .343 & .234 & .108 [.071, .146] & --\\
\bottomrule
\end{tabular}
\end{table}

The first run in \cref{tab:supp:blankci} is notable because the blank control is not beaten: the 3-epoch SFT on the base data scores 0.309 on a blank image against 0.292 with the layout, and 0.523 on training questions, which is what memorizing location priors of the training designs looks like. The D4 and style8+D4 runs narrow the gap between training and development questions (0.364 against 0.343 after one style8+D4 epoch, 0.409 against 0.327 for D4 only) and raise real-minus-blank. That comparison alone is confounded by the amount of training: the base run has three epochs of 3{,}473 rows (327 steps of 32 sequences), while the augmented runs have one epoch of 10{,}419 rows (435 steps of 24 sequences). The widest real-minus-blank gap of the completed style8+D4 runs is after epoch 2: 0.134 [0.088, 0.178].
The equal-step control resolves this: the unaugmented data trained for three epochs at the same 435 steps of 24 sequences averages \expNoaugAvg on the development questions (blank image \expNoaugBlank, training subset \expNoaugTrain). Against it, D4 alone adds \expDfourMinusNoaug ($[$\expDfourMinusNoaugLo, \expDfourMinusNoaugHi$]$) and D4 with eight styles adds \expStyleMinusNoaug ($[$\expStyleMinusNoaugLo, \expStyleMinusNoaugHi$]$). The 327-step base run discussed above is not this control.

\subsection{Duplicates}
\label{sec:supp:controls:dups}
\Cref{tab:supp:dups} repeats the average over the 362 questions that do not touch one of the 13 extra copies (Sec.~\ref{sec:supp:audit}). The conclusions are unchanged: the differences between the 394-question and 362-question averages are at most 0.011 for all rows, less than the bootstrap
uncertainty and small relative to the gaps between models.

\begin{table}[h]
  \centering\small
  \caption{\textbf{Effect of the duplicates on the average score.} All 394 questions, and the 362 questions that remain when the questions touching an extra copy are removed.}
  \label{tab:supp:dups}
  \begin{tabular}{@{}lcc@{}}
\toprule
Model & Avg.\ over all 394 & Avg.\ over 362 (no extra copy)\\
\midrule
Random answer & .191 & .189\\
Constant (center / A) & .293 & .294\\
Lit-pixel heuristic & .389 & .387\\
GPT-6.1-sol (image only) & .367 & .369\\
GPT-6.1-sol (+ Python) & .402 & .408\\
Qwen3-VL-4B zero-shot & .250 & .247\\
Qwen3-VL-8B zero-shot & .257 & .256\\
SFT, base data, 3 ep. & .292 & .294\\
SFT, aes only (1{,}507 rows) & .275 & .276\\
SFT, 8 designs (1{,}507 rows) & .341 & .336\\
SFT, style8+D4, ep.\ 1 & .343 & .347\\
SFT, D4 only, ep.\ 1 & .327 & .328\\
SFT, style8+D4, ep.\ 2 & .357 & .361\\
SFT, style8+D4, ep.\ 3 & .352 & .348\\
GRPO exact, from base SFT & .303 & .306\\
GRPO dense, from 8-design SFT & .336 & .334\\
GRPO dense, from style8 ep.\ 1 & .343 & .354\\
\bottomrule
\end{tabular}
\end{table}

\subsection{Selection bias on the development set}
\label{sec:supp:controls:selection}
Ten trained models have been compared on the same 394 development questions (\cref{tab:supp:perfamily} and the GRPO runs of \cref{tab:supp:hparams}), and four further partial checkpoints (the GRPO learning-rate and no-SFT runs and the 8B run, \cref{tab:supp:hparams}) were evaluated on them as well, so the best of them reports a development-set score that is optimistically biased as an estimate of the performance of that training recipe on new questions. We therefore treat these numbers as development results.
\paragraph{Fresh test set.}
To reduce this selection bias, we built a fresh test set of \freshNQ questions on 45 layouts of the same four netlists (six designs when counted per PDK), routed with flow settings not used before and with every layout byte-different from the development set. We froze its images and questions, recorded their SHA-256 hashes, and fixed the reported configuration (Qwen3-VL-4B, D4 and eight styles, two epochs) before any model ran on it; other checkpoints appear on it only as ablations and could not change the main row. On this set the 4B model averages \freshOursAvg, with \freshOursMinusZs over zero-shot ($[$\freshOursMinusZsLo, \freshOursMinusZsHi$]$), and it is below GPT-6.1-sol, GPT-6.1-terra and GPT-6-sol, with paired intervals that exclude zero. The qualitative conclusions change from the development set in one respect: the overall standing against the frontier tiers (\cref{sec:supp:fresh6}). The fresh set shares the four designs with the development set, so it tests new layouts and not new designs.

\begin{table}[h]
  \centering\small
  \caption{\textbf{Fresh test set: every checkpoint evaluated on it}, by question family. The main row was fixed before evaluation; the other rows are ablations and did not influence its choice.}
  \label{tab:supp:fresh}
  \fittable{\begin{tabular}{@{}lcccccc c@{}}
\toprule
Condition & \fdense & \fwire & \fslack & \fpath & \fpairwl & \fpairwns & Avg. \\
\midrule
\method-SFT, 4B, 2 epochs (main row) & 0.178 & 0.644 & 0.185 & 0.129 & 0.467 & 0.465 & 0.344 \\
Same, blank image & 0.081 & 0.193 & 0.067 & 0.100 & 0.511 & 0.512 & 0.242 \\
No augmentation & 0.111 & 0.430 & 0.081 & 0.117 & 0.489 & 0.372 & 0.266 \\
D4 flips and rotations & 0.059 & 0.556 & 0.148 & 0.121 & 0.533 & 0.419 & 0.305 \\
D4 + 8 styles, 1 epoch & 0.133 & 0.556 & 0.185 & 0.140 & 0.444 & 0.395 & 0.308 \\
D4 + 8 styles, 3 epochs & 0.185 & 0.637 & 0.170 & 0.134 & 0.444 & 0.442 & 0.335 \\
\method-SFT, 8B & 0.052 & 0.430 & 0.111 & 0.116 & 0.533 & 0.535 & 0.294 \\
Qwen3-VL-4B, zero-shot & 0.067 & 0.200 & 0.133 & 0.080 & 0.533 & 0.512 & 0.252 \\
Qwen3-VL-8B, zero-shot & 0.000 & 0.148 & 0.111 & 0.084 & 0.578 & 0.512 & 0.237 \\
Gemma 3 4B, zero-shot & 0.059 & 0.037 & 0.111 & 0.086 & 0.489 & 0.535 & 0.217 \\
Gemma 3 4B + our SFT & 0.089 & 0.422 & 0.148 & 0.104 & 0.533 & 0.512 & 0.300 \\
GPT-6.1-terra & 0.274 & 0.644 & 0.178 & 0.146 & 0.778 & 0.581 & 0.432 \\
GPT-6.1-sol & 0.281 & 0.667 & 0.237 & 0.164 & 0.711 & 0.558 & 0.435 \\
GPT-6-sol & 0.200 & 0.600 & 0.207 & 0.112 & 0.778 & 0.558 & 0.408 \\
GPT-6-luna & 0.081 & 0.393 & 0.237 & 0.092 & 0.644 & 0.512 & 0.325 \\
\bottomrule
\end{tabular}
}
\end{table}

\subsection{Path-level timing questions reduce to drawn geometry}
\label{sec:supp:controls:pathq}
To test whether a timing quantity becomes readable once the relevant path is shown, we extracted with OpenSTA the worst
setup path to each of the 300 worst endpoints of every checkpoint (routed parasitics) and built questions that draw four
paths on the layout (distinct start and end points, at most 30\% shared cells, a clear winner). \Cref{tab:supp:pathq}
shows that geometric rules on the drawn lines answer them: interconnect delay follows drawn length, total delay follows
the number of stages, and on questions selected so that the longest line is wrong, the second-longest line is right
two times in three. Length-matched questions barely exist once paths are spread over the die (one on the fresh layouts).
We therefore did not train on these questions: a model that answers them would show that it measures length or counts
stages, not that it reads timing. What decides criticality, the required time at the endpoint and the logic cone, is not
in the drawing.

\begin{table}[h]
  \centering\small
  \caption{\textbf{Accuracy of rules on the drawn lines} for four-path questions (chance 0.25), by split.}
  \label{tab:supp:pathq}
  \fittable{%
  \begin{tabular}{@{}llccc@{}}
    \toprule
    Question & Rule & Train & Dev. & Fresh test \\
    \midrule
    Largest interconnect delay & longest line & 0.64 & 0.70 & 0.75 \\
    \quad decoys only (longest is wrong) & second-longest line & 0.72 & 0.65 & 0.67 \\
    \quad decoys only & sum of squared hops & 0.19 & 0.14 & 0.19 \\
    Largest total path delay & most stages & 0.91 & 0.99 & 0.98 \\
    \quad & longest line & 0.64 & 0.81 & 0.72 \\
    \bottomrule
  \end{tabular}}
\end{table}

\section{More qualitative examples}
\label{sec:supp:qualitative}
\begin{figure*}[t]
  \centering
  \includegraphics[width=\linewidth]{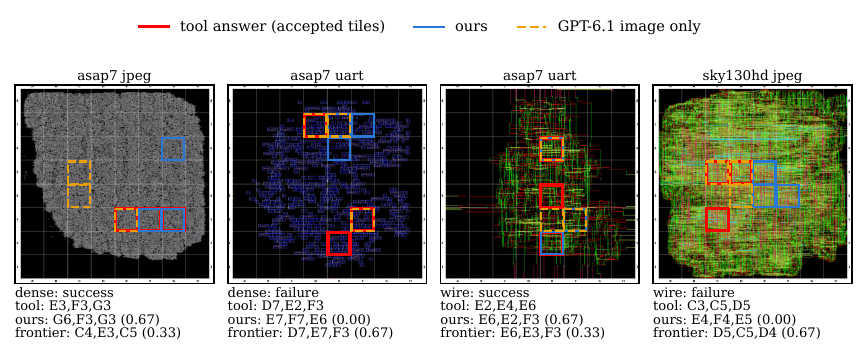}
  \caption{\textbf{Qualitative examples for geometry questions} (\fdense and \fwire), selected by the rule of \cref{sec:supp:qualitative}. Red: accepted tiles of the tool answer; blue: the \method answer; yellow dashed: GPT-6.1 image only. Scores in parentheses are the tool-exact score of the question. The overlay is added for this figure and is not shown to the models.}
  \label{fig:supp:qual:geom}
\end{figure*}

\begin{figure*}[t]
  \centering
  \includegraphics[width=\linewidth]{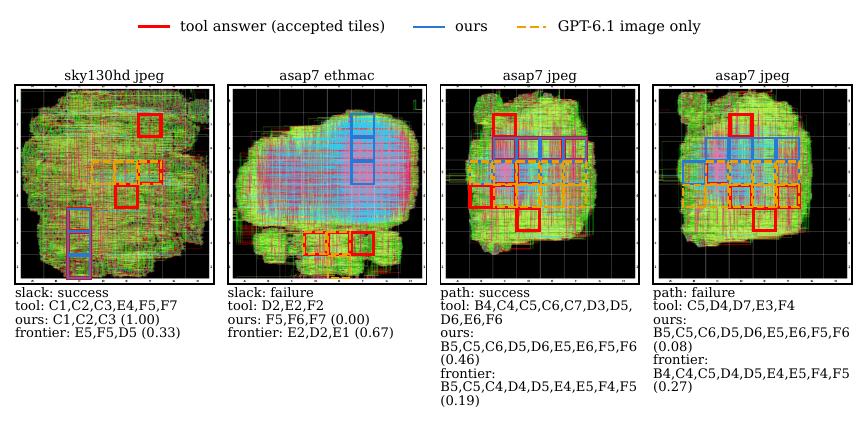}
  \caption{\textbf{Qualitative examples for timing questions} (\fslack and \fpath), same conventions. For \fpath, red tiles are the tiles traversed by the worst path.}
  \label{fig:supp:qual:timing}
\end{figure*}

\begin{figure*}[t]
  \centering
  \includegraphics[width=\linewidth]{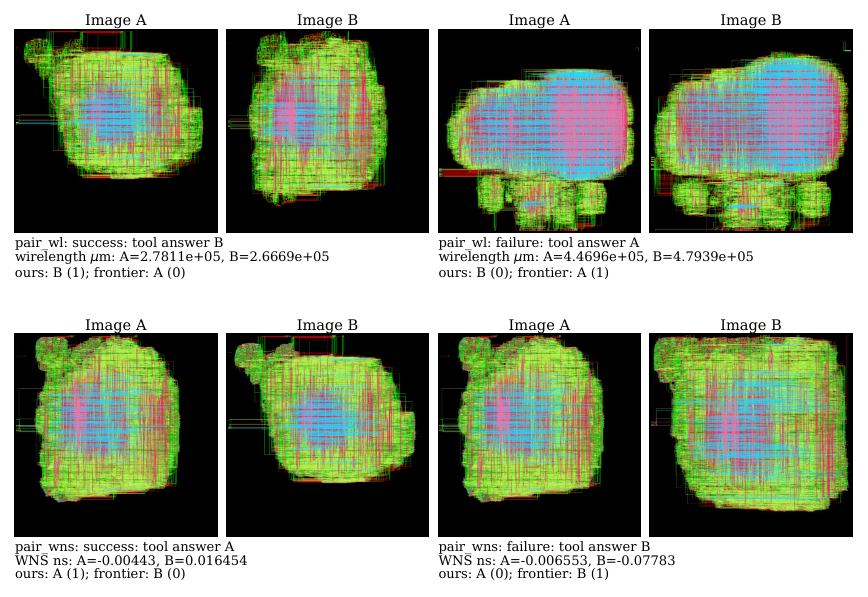}
  \caption{\textbf{Qualitative examples for pairwise questions} (\fpairwl and \fpairwns). The two images of a question are shown side by side; the tool answer gives the flow metric of each image.}
  \label{fig:supp:qual:pairs}
\end{figure*}

The sections above report averages; this section shows what single answers look like.
\Cref{fig:supp:qual:geom,fig:supp:qual:timing,fig:supp:qual:pairs} show one success and one failure per family for the
selected development run (style8+D4, epoch 2, 4B) against the image-only GPT-6.1-sol run. To avoid choosing examples by hand,
they are selected by a fixed rule per family: the question with the largest margin of our score over the frontier model's
score (ties: higher frontier score, then the task identifier) is the success and the one with the smallest
margin the failure. They are therefore extreme, not representative, cases (\mcref{sec:exp} of the paper gives aggregate
numbers). Frontier-model reasoning traces are unavailable at low effort; the logged agent messages are a single
sentence such as ``I'll inspect the layout image and select the three most likely timing-critical tiles.'', after which the model writes an answer file with
no intermediate reasoning text.

\section{Additional figures and the GRPO objective}
\label{sec:supp:moved}
\begin{figure}[t]
  \centering
  \includegraphics[width=0.5\linewidth]{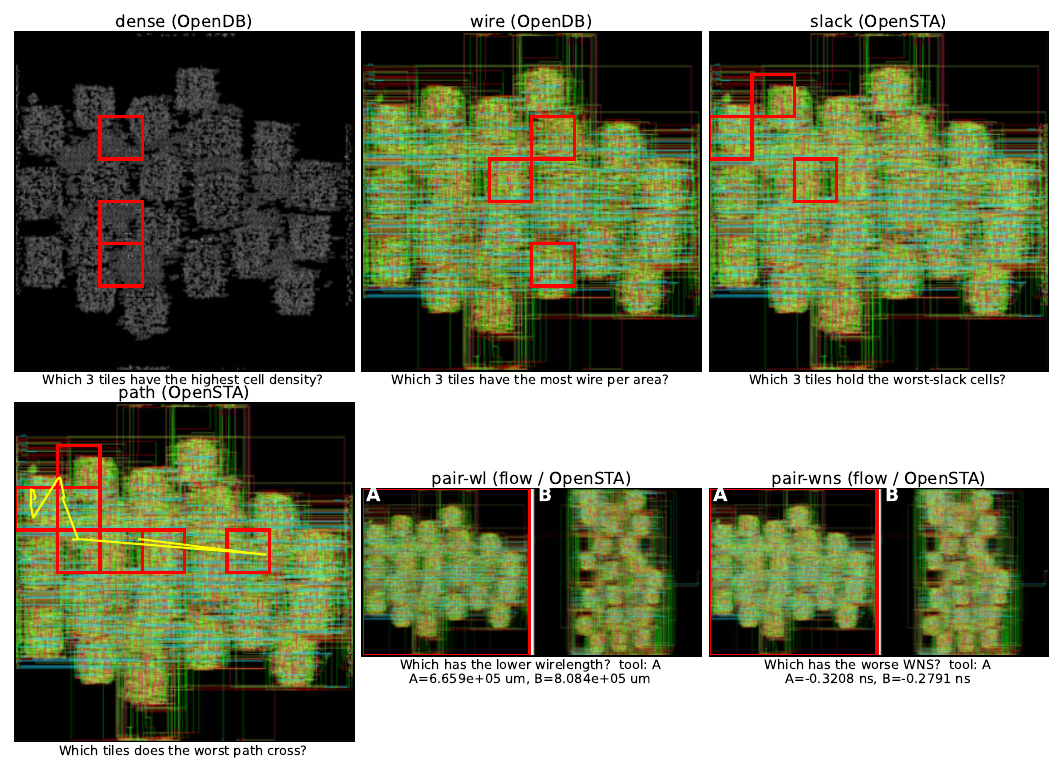}
  \caption{\textbf{The six question families.} Answers are computed by OpenDB, OpenSTA and the flow
  metrics; the overlay shows the tool answer and is not shown to the model.}
  \label{fig:families}
\end{figure}

\begin{figure}[t]
  \centering
  \includegraphics[width=0.5\linewidth]{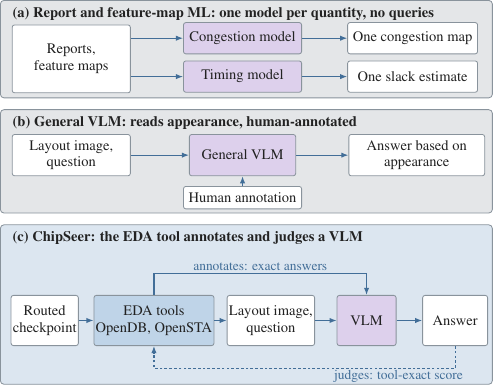}
  \caption{\textbf{Three ways to learn from layouts:} (a) per-quantity predictors, (b) human-annotated general VLMs, and (c) \method, where the EDA tool annotates and judges a VLM.}
  \label{fig:integration}
\end{figure}

\begin{figure}[t]
  \centering
  \includegraphics[width=0.5\linewidth]{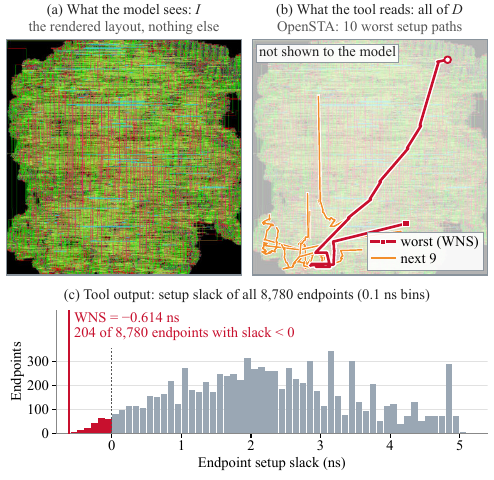}
  \caption{\textbf{The model sees $I$; the tool reads $D$.} One fresh-test checkpoint (jpeg, SKY130HD). (a) The rendered layout, the model's only input. (b) The ten worst setup paths that OpenSTA computes from the full checkpoint (red: worst; orange: next nine), never shown to the model. (c) Slack of all 8{,}780 constrained endpoints; 204 are negative and the worst is $-0.614$\,ns.}
  \label{fig:task}
\end{figure}

This section holds three figures that did not fit in the paper: the six question families (\cref{fig:families}), the
position of \method among earlier ways of learning from layouts (\cref{fig:integration}), and the difference between
what the model sees and what the tool reads (\cref{fig:task}). It ends with the GRPO objective that
\mcref{sec:method:grpo} of the paper refers to.

\subsection{Tool-exact rewards}
\label{sec:supp:grpo}
\emph{EDA property: the tool can score any candidate answer.} The same computation that produces a label is therefore
a verifiable reward, which allows group relative policy optimization (GRPO)~\cite{shao2024deepseekmath}. For each prompt
we sample $G$ answers from $\pi_{\theta_\text{old}}$, score each with $R_i=\tilde{r}_f(\hat{y}_i,y)+\lambda\,
r_{\text{fmt}}(\hat{y}_i)$, and maximize the clipped group-relative objective. The format term
$r_{\text{fmt}}\in\{0,1\}$ checks that the answer is valid. Because the tool ranks \emph{every} tile, the training
reward can also give graded credit to near misses: a predicted tile earns 1 if accepted and otherwise
$\max(0,\,1-(\mathrm{rank}-k)/k)$, with $k$ the number of requested tiles, so the 4th tile earns $2/3$ when $k{=}3$.
Evaluation always uses the exact score (\mcref{eq:reward} of the paper). We treat this stage as optional and study it in the
ablations above.

GRPO uses $G{=}8$, temperature 1.0, $\lambda{=}0.2$, no KL penalty, and learning rates of $10^{-6}$ to $10^{-5}$.
The runs and their results are reported in \cref{sec:supp:hparams}.
\section{Release, licenses, and responsible use}
\label{sec:supp:release}

\paragraph{Data and code availability.}
We plan to release the data engine, training and evaluation scripts, prompts, rendered layouts, labels and evaluation records for the open designs, subject to the licenses of the underlying designs and libraries.

\paragraph{Licenses of the inputs.} The layouts are derived from open-source designs and libraries, each with its own license,
which the released data will keep. The three PDKs are distributed with the flow: asap7 under the BSD 3-Clause license,
sky130 under the Apache License 2.0, and nangate45 (FreePDK45 based) under the Apache License 2.0 (its copyright notes are part of the
flow distribution). The designs carry their upstream licenses: jpeg and aes (ASICs World Services, BSD-style), ethmac (OpenCores header, GNU LGPL 2.1 or later), uart (MIT), riscv32i and swerv (Apache 2.0), ibex (Apache 2.0), and tinyRocket (BSD-style for the Berkeley and SiFive sources); mock-alu, mock-cpu, gcd and dynamic\_node are distributed with the flow under its license and their upstream terms. Of the designs that are new in the test set, bp\_be and bp\_fe are BlackParrot modules distributed with the flow (BSD 3-Clause), picorv32 is PicoRV32 (ISC license) behind a wrapper written for this work, and fir\_filter, mac\_array and sha256\_pipe are small datapath designs written by the authors. Any release of checkpoints, renders and labels is subject to the applicable upstream terms.

\paragraph{Tool provenance.} We used the OpenROAD flow to generate the checkpoints and reference labels in this study.

\paragraph{Responsible use.} The questions in this paper ask a model to read a layout; the labels are the output of one open-source tool. A model trained this way must not be used in place of signoff: the evaluation uses partial credit and does not validate signoff accuracy. Hosted-model results describe the endpoints accessed on the stated dates. We cannot independently verify the underlying model revisions or routing.

\end{document}